\documentclass[11pt]{article}

\usepackage[margin=1in]{geometry}
\usepackage{amsmath,amssymb,amsthm,mathtools,bm}
\usepackage{booktabs}
\usepackage{makecell}
\usepackage{multirow}
\usepackage{graphicx}
\usepackage{enumitem}
\usepackage{microtype}
\usepackage{graphicx}
\usepackage{subcaption}
\usepackage[table]{xcolor}
\usepackage[authoryear,round]{natbib}
\usepackage{authblk}

\usepackage{algorithm}
\usepackage{algorithmic}
\renewcommand{\algorithmicrequire}{\textbf{Input:}}
\renewcommand{\algorithmicensure}{\textbf{Output:}}
\usepackage{hyperref}
\hypersetup{hidelinks}
\usepackage[capitalize,noabbrev]{cleveref}

\newcommand{\E}{\mathbb E}
\newcommand{\Prob}{\mathbb P}
\DeclareMathOperator{\Var}{Var}
\newcommand{\unc}[1]{\textcolor{black!45}{#1}}

\theoremstyle{plain}
\newtheorem{theorem}{Theorem}[section]
\newtheorem{proposition}[theorem]{Proposition}
\newtheorem{lemma}[theorem]{Lemma}
\newtheorem{corollary}[theorem]{Corollary}
\theoremstyle{definition}

\theoremstyle{remark}
\newtheorem{remark}[theorem]{Remark}

\title{Higher-Order Confidence Intervals for Large Language Model Evaluation}

\author[1]{Hongfu Gao}
\author[2]{Yiming Liu}
\author[1,$\ast$]{Wang Zhou}

\affil[1]{Department of Statistics and Data Science, National University of Singapore, Singapore}
\affil[2]{College of Economics, Jinan University, China}

\date{}

\begin{document}
\maketitle
{\renewcommand{\thefootnote}{$\ast$}%
 \footnotetext{Corresponding author: Wang Zhou. Email: \href{mailto:wangzhou@nus.edu.sg}{wangzhou@nus.edu.sg}}}

\abstract{
Large language models (LLMs) are routinely evaluated on fixed benchmarks to understand their capabilities.
Since LLM outputs are stochastic, standard errors across repeated runs of the full benchmark are often reported to quantify this variation, but they are costly and their coverage error is not quantified.
In this paper, we propose Higher-Order Confidence Intervals (HOCI), a principled framework that quantifies how much the mean performance difference between LLMs varies across evaluation runs, at a small fraction of this cost.
Concretely, HOCI repeats the evaluation only on a small random subset of benchmark problems and estimates the within-problem variance and skewness to refine the normal approximation with higher-order corrections, yielding simultaneous confidence intervals for these differences.
We show that only \(O(\sqrt{N})\) additional evaluations per model suffice to achieve an \(O(N^{-1})\) simultaneous coverage deficiency for a fixed confidence level and comparison set, provided that the within-problem variances are bounded away from zero.
Extensive experiments on synthetic data and three real-world applications demonstrate that HOCI attains coverage close to the nominal level with narrower confidence intervals than baselines at a matched evaluation budget.
}

\section{Introduction}
Accurate evaluation of large language models (LLMs) is essential for understanding their capabilities, which in turn underpins model quantization \citep{frantar2023optq}, training \citep{wang2026mapunifiedframeworkreliable}, and selection \citep{pmlr-v267-bowyer25a}.
In practice, LLMs are evaluated on a fixed benchmark under a standardized protocol and ranked by their average performance.
However, LLM outputs are stochastic \citep{blackwell2024towards,madaan2024quantifying,gonzalez2025repetitions}, so evaluation scores vary across runs.
Consequently, a higher empirical mean does not by itself establish that one model outperforms another in expectation \citep{vashurin2025benchmarking,gao2026anytime}.
Moreover, evaluating LLMs is costly and time-consuming, which limits the number of runs that can be afforded.
This underscores the need for an evaluation framework that compares models both efficiently and with statistical guarantees.

Recent work has turned to certifiable LLM evaluation.
One line of work evaluates a single LLM on a subset of the benchmark and constructs confidence intervals for its performance \citep{wang2025cer,hsu2026efficient,wu2026efficient,zhou2026celeus}, but it targets one model at a time and does not account for the variation of model outputs across runs.
A second line accounts for this variation by repeating the evaluation of the entire benchmark.
Within this line, some methods report standard errors across runs \citep{miller2024adding,gonzalez2025repetitions,wang2025measuring}, but the resulting intervals rely on first-order normal approximations whose coverage error is not quantified.
BB-EDGE \citep{gao2026anytime} instead provides finite-sample guarantees through anytime-valid hypothesis tests.
However, it certifies only which model is better, not by how much, and deployment decisions often depend on this magnitude.
Besides, both require repeated full runs of the benchmark, at several times the cost of a single evaluation.
What is still missing is a method that constructs confidence intervals with provably accurate coverage for comparing models across runs at a fraction of this cost.

In this paper, we propose Higher-Order Confidence Intervals (HOCI), a principled framework for efficiently quantifying differences in mean performance between LLMs with second-order accurate simultaneous coverage across all comparisons of interest.
In particular, HOCI reuses a single standard evaluation run and performs additional evaluations on a small number of randomly sampled problems to estimate the average within-problem variance and third cumulant of the paired score differences.
It then smooths the discrete score differences with a uniform perturbation and refines the normal approximation using an Edgeworth correction for skewness and a Satterthwaite-type adjustment for variance estimation uncertainty.
Finally, HOCI applies a Bonferroni correction to construct simultaneous confidence intervals for the pairwise performance differences.
We characterize how the required follow-up budget depends on the benchmark size $N$ and the within-problem variances.
For a fixed confidence level and comparison set, $O(\sqrt{N})$ additional evaluations per model suffice for an $O(N^{-1})$ simultaneous coverage deficiency when these variances are bounded away from zero.

Extensive experiments on both synthetic and real-world benchmarks confirm the statistical validity and efficiency of HOCI.
The simulation results demonstrate that HOCI attains coverage close to the nominal level while producing narrower intervals than all baselines.
For real-world scenarios, we apply HOCI to model quantization, training, and leaderboard comparison, covering five open-weight LLMs together with their quantized and post-trained variants, on five benchmarks.
For example, on model quantization, HOCI reduces the shortfall of the best baseline by about \(45\%\) on GSM8K.
Moreover, HOCI uses far fewer evaluations than reporting standard deviations across repeated runs, whose coverage error is in addition not quantified.

Our contributions are summarized as follows:
\begin{enumerate}
  \item We propose HOCI, an efficient framework for constructing simultaneous confidence intervals for performance differences between LLMs across runs.
  It repeats the evaluation only on a small random subset of problems and refines the normal approximation with higher-order corrections.
\item We establish a higher-order bound on HOCI's simultaneous coverage deficiency, achieving \(O(N^{-1})\) with only \(O(\sqrt{N})\) additional evaluations per model under the conditions above.
We establish the minimax rate for estimating the oracle radius under adaptive sampling and characterize HOCI's asymptotic efficiency relative to pooled-count bounds.
  \item We conduct extensive experiments on synthetic benchmarks and three real-world applications, showing that HOCI attains coverage close to the nominal level with narrower intervals than all baselines.
\end{enumerate}

\section{Problem Formulation}
In this section, we formalize the evaluation setup and state the two inference targets considered in this paper: one-sided and two-sided confidence intervals for pairwise gains under a fixed benchmark and protocol.

\paragraph{Model Comparison.}
We consider $M\ge2$ language models $f_1,\dots,f_M$ evaluated on a fixed benchmark $\mathcal B=\{(\mathbf x_i,\mathbf y_i)\}_{i=1}^N$, where $\mathbf x_i$ is the input of problem $i$ and $\mathbf y_i$ is its reference answer.
All models are evaluated under a fixed, shared protocol $\mathcal P$, which specifies how models are queried and how outputs are scored.
Given $\mathbf x_i$, model $f_j$ generates a random output $\widehat{\mathbf y}_{ji}=f_j(\mathbf x_i)$, which is correct if it matches $\mathbf y_i$ under $\mathcal P$.
Let $b_{ji}$ be the probability that $\widehat{\mathbf y}_{ji}$ is correct.
We define the expected performance of $f_j$ on $\mathcal B$ as $\theta_j=\tfrac1N\sum_{i=1}^N b_{ji}$.
For each ordered pair $(j,l)$ with $j\ne l$, the quantity of interest is the average gain of $f_j$ over $f_l$,
\[
  \theta_{jl}=\theta_j-\theta_l=\frac1N\sum_{i=1}^N(b_{ji}-b_{li}).
\]

In practice, $\theta_{jl}$ is estimated from a single run by $\widehat\theta_{jl}=\tfrac1N\sum_{i=1}^N(Y_{ji}-Y_{li})$, where $Y_{ji}=\mathbf 1\{\widehat{\mathbf y}_{ji}\text{ is correct}\}$.

However, $\widehat\theta_{jl}$ varies across runs because LLM outputs are stochastic.
For example, we find that on AGNews \citep{zhang2015character} the estimate \(\widehat\theta_{jl}\) of Qwen3.5-9B \citep{qwen3.5} over its W4A16 quantized version \citep{redhat2026qwen35w4a16} averages \(0.41\) points across \(14\) independent runs.
Yet the individual runs range from \(-0.92\) to \(1.18\) points, and two of them put the quantized model ahead.
Quantifying this variation by a standard deviation across runs requires repeating the full benchmark, which is expensive and time-consuming.
We therefore ask what can be certified about \(\theta_{jl}\) from one standard evaluation run, together with \(r\) extra evaluations on each of \(T\ll N\) problems.

\paragraph{One-Sided Confidence Intervals.}
Fix an error level $\alpha\in(0,1/2)$ and a set $\mathcal K\subseteq\{(j,l):j\ne l\}$ of comparisons of interest, both chosen in advance.
For example, $\mathcal K=\{(j,1):j\ge2\}$ compares every model with a common baseline $f_1$, and $\mathcal K=\{(j,j-1):j\ge2\}$ compares each stage of a training pipeline with the preceding one.
Our goal is to construct lower confidence bounds $\{L_{jl}\}_{(j,l)\in\mathcal K}$ that meet the following \emph{coverage} target:
\begin{equation}\label{eq:coverage}
  \Prob\bigl(L_{jl}\le\theta_{jl}\ \text{for all }(j,l)\in\mathcal K\bigr)\ge1-\alpha.
\end{equation}
Such bounds certify that the expected performance of $f_j$ exceeds that of $f_l$ by at least $L_{jl}$, simultaneously over $\mathcal K$.
HOCI attains \eqref{eq:coverage} up to an explicit higher-order error (Theorem~\ref{thm:coverage}).
This guarantee concerns the gains themselves and thus does not depend on any particular run.
We measure efficiency by the \emph{expected shortfall}
\begin{equation}\label{eq:shortfall}
  \mathrm{Shortfall}=\frac{1}{|\mathcal K|}\sum_{(j,l)\in\mathcal K}\bigl(\theta_{jl}-\E L_{jl}\bigr),
\end{equation}
which is the average distance by which the bounds fall below the true gains.
We therefore seek a procedure that satisfies \eqref{eq:coverage} with as small a shortfall as possible, using at most $rT$ extra evaluations per model.

\paragraph{Two-Sided Confidence Intervals.}
A lower bound certifies that a gain is at least $L_{jl}$, while an upper bound $U_{jl}$ limits how large it can be.
When both ends are of interest, we seek intervals $[L_{jl},U_{jl}]$ for each $(j,l)\in\mathcal K$ with
\begin{equation}\label{eq:coverage-two}
  \Prob\bigl(L_{jl}\le\theta_{jl}\le U_{jl}\ \text{for all }(j,l)\in\mathcal K\bigr)\ge1-\alpha,
\end{equation}
and measure efficiency by the expected width
\begin{equation}\label{eq:width}
  \mathrm{Width}=\frac{1}{|\mathcal K|}\sum_{(j,l)\in\mathcal K}\E\bigl(U_{jl}-L_{jl}\bigr)
\end{equation}
in place of \eqref{eq:shortfall}.
Within the same budget, the aim is to satisfy \eqref{eq:coverage-two} with the smallest possible width.

\section{Methodology}
In this section, we present Higher-Order Confidence Intervals (HOCI), which constructs simultaneous confidence intervals for the pairwise performance differences $\{\theta_{jl}\}_{(j,l)\in\mathcal K}$.
Throughout, we follow prior work \citep{gao2026anytime,gu2026anytimevalid} in fixing the benchmark, protocol, comparison set, and follow-up design in advance and generating all responses independently (Appendix~\ref{app:setup}).
Under this setup, the construction has three parts: a follow-up design that estimates the within-problem variance and skewness of the paired differences, a one-sided bound whose critical value corrects the normal approximation for both, and a union step that turns these directed bounds into two-sided intervals.

\paragraph{Estimating the Within-Problem Variance and Third Cumulant.}
Our starting point is the single run that standard evaluation already performs, in which every model is evaluated once on each problem.
Fix a pair $(j,l)\in\mathcal K$ and write $D_i=Y_{ji}-Y_{li}$ and $S=\sum_{i=1}^N D_i$, so that $S/N=\widehat\theta_{jl}$ is unbiased for $\theta_{jl}$.
Because LLM outputs are stochastic, $D_i$ may vary across runs even though problem $i$ is fixed.
Its variance $\Var(D_i)=b_{ji}(1-b_{ji})+b_{li}(1-b_{li})$ is the within-problem variability of the gain.
Averaging over problems gives the within-problem variance and third cumulant,
\[
  v=\frac1N\sum_{i=1}^N\Var(D_i),\quad
  \kappa=\frac1N\sum_{i=1}^N\E\bigl[(D_i-\E D_i)^3\bigr].
\]
Then $\widehat\theta_{jl}$ has variance $v/N$ and standardized skewness $\kappa/(\sqrt N\,v^{3/2})$ for $v>0$.
We write $v_{jl}$ and $\kappa_{jl}$ when the pair matters.
The single run observes each $D_i$ once, so we spend the extra budget on repeated evaluations of a few problems to estimate $v$ and $\kappa$.

Thus, we sample $T$ problems and evaluate every model $r\ge3$ more times on
each, with indices $I_1,\dots,I_T$ drawn uniformly with replacement from
$\{1,\dots,N\}$, independently of the single run.
Repeated draws of the same problem receive fresh, independent evaluations.
We set $r=3$ by default and take $T\asymp\sqrt N$, enough to calibrate the
bound yet negligible against $N$ (Remark~\ref{rem:delta}).
Let $\widetilde D_t^{(1)},\dots,\widetilde D_t^{(r)}$ denote the resulting differences on problem $I_t$, and $\bar D_t$ their mean.
We then define
\begin{align}
  H_t&=\frac{1}{r-1}\sum_{u=1}^r\bigl(\widetilde D_t^{(u)}-\bar D_t\bigr)^2,\label{eq:H}\\
  G_t&=\frac{r}{(r-1)(r-2)}\sum_{u=1}^r\bigl(\widetilde D_t^{(u)}-\bar D_t\bigr)^3.\label{eq:G}
\end{align}
These are the unbiased sample variance and third central moment of the $r$ copies, so their averages $\bar H$ and $\bar G$ estimate $v$ and $\kappa$.
Finally, we record
\begin{align}
  \widehat{\tau^2}=\frac{1}{T-1}\sum_{t=1}^T\bigl(H_t-\bar H\bigr)^2, \quad
  \widetilde v=\max\bigl(\bar H,T^{-1}\bigr),\label{eq:vtilde}
\end{align}
where $\widehat{\tau^2}$ estimates $\tau^2=\Var(H_1)$, the quantity that governs the cost of estimating $v$, and the floor $T^{-1}$ in $\widetilde v$ keeps the radius positive even when every $H_t$ vanishes.

\paragraph{The Higher-Order Lower Bound.}
The simplest lower bound for $\theta_{jl}$ inverts a normal approximation, subtracting $z\sqrt{v/N}$ from $\widehat\theta_{jl}$ with $z=\Phi^{-1}(1-\alpha_0)$, where $\alpha_0$ is the error level allotted to a single bound.
For the one-sided bounds we take $\alpha_0=\alpha/|\mathcal K|$, so that Bonferroni's inequality reduces \eqref{eq:coverage} to the coverage of a single bound.
In our setting, three challenges stand between this bound and a negligible coverage error $\Prob(L_{jl}\le\theta_{jl})-(1-\alpha_0)$.
(1) \emph{Skewness}: the standardized sum departs from normality by an amount of order $(Nv)^{-1/2}$ governed by $\kappa$ (Lemma~\ref{lem:edgeworth}).
(2) \emph{Estimated variance}: replacing $v$ by $\widetilde v$ in \eqref{eq:vtilde} costs coverage of order $(Tv)^{-1}$ governed by $\tau^{2}$ (Proposition~\ref{prop:uncorrected}).
(3) \emph{Lattice}: $S$ is integer valued, and its atoms of order $(Nv)^{-1/2}$ limit the accuracy of any continuous approximation.

To address all three, we first smooth $S$ with an independent $J\sim\mathrm{Unif}[-1/2,1/2]$, which removes the leading lattice effect and perturbs the point estimate $S/N$ by at most $1/(2N)$.
We then replace $v$ by $\widetilde v$ and $z$ by a critical value $c$ that cancels the remaining two errors, giving the Edgeworth-corrected bound
\begin{equation}\label{eq:L}
  L_{jl}=\frac{S+J}{N}-c\sqrt{\frac{\widetilde v}{N}}.
\end{equation}
We set $c$ with $\bar G$ and $\widehat{\tau^2}$ replacing the unknown $\kappa$ and $\tau^{2}$:
\begin{equation}\label{eq:critical}
  c=z-\frac{\bar G\,(1-z^2)}{6\sqrt N\,\widetilde v^{3/2}}
      +\frac{z(1+z^2)}{8T}\frac{\widehat{\tau^2}}{\widetilde v^{2}}.
\end{equation}
The second term is the Cornish--Fisher inversion of the Edgeworth expansion in Lemma~\ref{lem:edgeworth}, which is what the bound is named for.
The third term accounts for uncertainty in estimating $v$ through a leading-order Student-$t$ adjustment with Satterthwaite degrees of freedom $2T\widetilde v^{2}/\widehat{\tau^2}$ \citep{satterthwaite,fisher1960percentile}.
This adjustment is nonnegative and increases with the estimated relative variance $\widehat{\tau^2}/\widetilde v^2$ for fixed $T$ and $z$.
Together the two corrections square both exponents, lowering the coverage error to order $(Nv)^{-1}+(Tv)^{-2}$ (Theorem~\ref{thm:coverage}).
Computing $L_{jl}$ needs only the sums in \eqref{eq:H}--\eqref{eq:vtilde}, and no evaluations beyond the single run and the $rT$ per model.

\paragraph{Simultaneous Two-Sided Intervals.}
Two-sided intervals follow from the one-sided construction applied twice.
Since $\theta_{lj}=-\theta_{jl}$, a lower bound $L_{lj}$ for the reversed gain yields the upper bound $-L_{lj}$ for $\theta_{jl}$.
We compute $L_{lj}$ by reversing the paired differences and replacing $J$ with $-J$, and report $[L_{jl},-L_{lj}]$ for each $(j,l)\in\mathcal K$.
Reversal flips the signs of $S$ and $\bar G$ but leaves $\widetilde v$ and $\widehat{\tau^2}$ unchanged.
The skewness correction shifts the interval midpoint to $\frac{S+J}{N}+\frac{\bar G(1-z^2)}{6N\widetilde v},$ while the variance-estimation correction determines the excess width over the normal interval.
The resulting width is
\[
  \Bigl(2z+\frac{z(1+z^2)}{4T}
  \frac{\widehat{\tau^2}}{\widetilde v^{2}}\Bigr)
  \sqrt{\frac{\widetilde v}{N}}>0,
\]
so the interval never inverts.
Both directed bounds use $\alpha_0=\alpha/(2|\mathcal K|)$, so that \eqref{eq:coverage-two} again reduces to the coverage of a single bound.
The follow-up re-evaluates every model, so every pair in $\mathcal K$ draws its $H_t$ and $G_t$ from the same outcomes and the extra cost stays at $rT$ per model however large $\mathcal K$ is.
Sharing makes the bounds dependent across pairs, which Bonferroni's inequality tolerates, so it costs nothing in coverage.
The one-sided and two-sided HOCI procedures are summarized in Algorithms~\ref{alg:hoci-one} and~\ref{alg:hoci-two}, respectively.

\section{Theoretical Analysis}
We analyze HOCI's coverage, establish the minimax rate for estimating the oracle radius, and characterize its asymptotic efficiency relative to pooled-count bounds.
All results are stated under the setup of Section \ref{app:setup}.

\subsection{Coverage Guarantee}

Two errors stand between HOCI and exact coverage, and the independence of the two stages lets us bound them separately.
The first is the normal approximation to the single run: $S$ is a sum of $N$ independent outcomes with total variance $Nv_{jl}$ and third cumulant $N\kappa_{jl}$, and the approximation improves as $Nv_{jl}$ grows.
The second is the follow-up estimate of $v_{jl}$ and $\kappa_{jl}$.
Its precision is governed by $Tv_{jl}$: repeats disagree with probability of order $v_{jl}$, so only about $Tv_{jl}$ of the $T$ draws are informative.
Theorem~\ref{thm:coverage} bounds the simultaneous coverage deficiency by a term of order $(Nv_{jl})^{-1}$ for the first error and $(Tv_{jl})^{-2}$ for the second.

\begin{theorem}\label{thm:coverage}
Compute the bounds with $\alpha_0=\alpha/|\mathcal K|$.
Then, uniformly over benchmarks with $v_{jl}>0$ for every $(j,l)\in\mathcal K$,
\[
  \Prob\bigl(L_{jl}\le\theta_{jl}\ \text{for all }(j,l)\in\mathcal K\bigr)
  \ge 1-\alpha-\Delta\bigl(\alpha/|\mathcal K|\bigr),
\]
where, for each fixed $\alpha_0\in(0,1/2)$,
\[
  \Delta(\alpha_0)=C_{\alpha_0,r}\sum_{(j,l)\in\mathcal K}
  \bigl\{(Nv_{jl})^{-1}+(Tv_{jl})^{-2}\bigr\},
\]
with $C_{\alpha_0,r}<\infty$ depending only on $\alpha_0$ and $r$.
\end{theorem}

\begin{corollary}\label{cor:two-sided}
Suppose $v_{jl}>0$ for every $(j,l)\in\mathcal K$.
Compute $L_{jl}$ and $L_{lj}$ with $\alpha_0=\alpha/(2|\mathcal K|)$ and report $[L_{jl},-L_{lj}]$ for each $(j,l)\in\mathcal K$.
Then $\Prob\bigl(L_{jl}\le\theta_{jl}\le-L_{lj}\ \text{for all }(j,l)\in\mathcal K\bigr)
  \ge 1-\alpha-2\Delta\bigl(\alpha/(2|\mathcal K|)\bigr).$
\end{corollary}

For a single direction, Lemma~\ref{lem:pairwise-coverage} bounds the absolute coverage error.
For simultaneous inference, the union bound controls the coverage deficiency.
The next remark characterizes how the follow-up budget affects this bound.

\begin{remark}\label{rem:delta}
For fixed $\alpha$, $r$, and $\mathcal K$, let $v_{\min}=\min_{(j,l)\in\mathcal K}v_{jl}$ and suppose $Nv_{\min}\to\infty$.
If $Tv_{\min}/(Nv_{\min})^{1/4}\to\infty$, then $\Delta=o((Nv_{\min})^{-1/2})$, improving upon the standard normal approximation rate.
Balancing the two terms in $\Delta$ gives $T\asymp\sqrt{N/v_{\min}}$, yielding $\Delta=O((Nv_{\min})^{-1})$ with $rT=o(N)$ additional evaluations per model.
When $v_{\min}$ is bounded away from zero, this reduces to an $O(\sqrt N)$ follow-up budget and an $O(N^{-1})$ coverage deficiency.
\end{remark}

\subsection{Efficiency Guarantee}
A valid bound is useful only if it is narrow, so we turn to the shortfall \eqref{eq:shortfall} and compare methods at a matched budget of $rT$ extra evaluations per model.
Since \eqref{eq:shortfall} averages $\theta_{jl}-\E L_{jl}$ over $\mathcal K$, we fix a pair $(j,l)\in\mathcal K$ and drop its subscripts.
The next result shows that $\theta-\E L$ matches the oracle margin $R_*=z\sqrt{v/N}$ up to a vanishing relative error, and that the radius $\widehat R_{\mathrm{HOCI}}=c\sqrt{\widetilde v/N}$ subtracted in \eqref{eq:L} estimates $R_*$ with the same precision.
We then establish the minimax rate for estimating $R_*$ even under adaptive allocation and characterize HOCI's asymptotic efficiency relative to pooled-count bounds.

\begin{proposition}\label{prop:shortfall}
Let $Tv\ge1$.
Then
\[
  \theta-\E L=z\sqrt{\frac vN}\,
  \Bigl\{1+O_{\alpha_0,r}\bigl((Nv)^{-1/2}+(Tv)^{-1/2}\bigr)\Bigr\},
\]
and
\[
  \E\left|\frac{\widehat R_{\mathrm{HOCI}}}{R_*}-1\right|
  =O_{\alpha_0,r}\bigl((Nv)^{-1/2}+(Tv)^{-1/2}\bigr).
\]
\end{proposition}

The follow-up budget $T$ affects only the remainder, leaving the leading-order shortfall unchanged.
We next show that the $(Tv)^{-1/2}$ term reflects the minimax rate of relative radius estimation when $Tv\ge1$.
To state this, we allow any procedure that spends the extra budget adaptively.
After the single run, it may choose which of $f_j$ and $f_l$ to evaluate next and on which problem, using all outcomes observed so far and its own randomization, and it may decide when to stop.
For $0<u\le1/16$, let $\mathcal B_N(u)$ be the set of benchmarks with $u/2\le v\le2u$.

\begin{theorem}\label{thm:oracle}
Suppose every evaluation of $f_j$ on problem $i$ is an independent $\operatorname{Bernoulli}(b_{ji})$ draw.
% 原文
Among all procedures that make at most $m$ extra evaluations in expectation, counted over both models and uniformly over $\mathcal B_N(u)$,
\[
  \inf_{\widehat R}\ \sup_{\mathcal B_N(u)}
  \E\left|\frac{\widehat R}{R_*}-1\right|
  \asymp\min\bigl\{1,(mu)^{-1/2}\bigr\},
\]
where the infimum is over the allocation rule, the stopping rule, and the estimator $\widehat R$, the implied constants are absolute, and the right-hand side is read as one at $m=0$.
The same minimax rate holds for estimating $v$ under relative absolute loss.
\end{theorem}

By Proposition~\ref{prop:shortfall}, HOCI attains this minimax rate with $m=2rT$ when $T\le N$ and $Tu\ge2$, up to constants depending on $\alpha_0$ and $r$.
Adaptive allocation therefore cannot improve the worst-case rate of relative radius estimation.
The smallest coverage error attainable at a given budget remains open.

The follow-up must also justify its budget against the obvious alternative: spending the same budget on ordinary evaluations and reading the gain off their pooled count.
Give each model $n=N+rT$ evaluations and let $X$ count the correct answers of $f_j$ together with the incorrect answers of $f_l$, so that $X/n-1$ is unbiased for $\theta$.
Then $X$ is a sum of $2n$ independent Bernoulli outcomes with average success probability $q=(1+\theta)/2$, and the comparator is $L_{\mathrm{pool}}=2\ell_{2n,\alpha_0}(X)-1$, with $\ell_{2n,\alpha_0}$ the optimal monotone lower endpoint of \citet{mattner2014confidence}.
Theorem~\ref{thm:count} shows that the asymptotic shortfall ratio is $\sqrt{v/(2q(1-q))}$ and that $L_{\mathrm{pool}}$ is first-order optimal among uniformly valid deterministic nondecreasing lower bounds based on $X$ alone.

\begin{theorem}\label{thm:count}
Let $\alpha_0<1/4$, $T=o(N)$, $Nv\to\infty$, $Tv\to\infty$, and $\epsilon\le q\le1-\epsilon$ for a fixed $\epsilon>0$.
Then, at the matched budget,
\[
  \frac{\theta-\E L}{\theta-\E L_{\mathrm{pool}}}
  =(1+o(1))\sqrt{\frac{v}{2q(1-q)}}.
\]
Moreover every deterministic nondecreasing lower endpoint based on $X$ alone whose coverage is at least $1-\alpha_0$ uniformly over benchmarks has expected shortfall at least $(1+o(1))\,z\sqrt{2q(1-q)/N}$.
In particular, whenever $v\to0$ the shortfall of any such endpoint is of strictly larger order than that of $L$.
\end{theorem}

\begin{corollary}\label{cor:width}
Let the conditions of Theorem~\ref{thm:count} hold for both directions of the pair, with all bounds computed at $\alpha_0=\alpha/(2|\mathcal K|)$, and report $[L_{jl},-L_{lj}]$ and $[L_{\mathrm{pool},jl},-L_{\mathrm{pool},lj}]$.
Then
\[
  \frac{\E\bigl(-L_{lj}-L_{jl}\bigr)}{\E\bigl(-L_{\mathrm{pool},lj}-L_{\mathrm{pool},jl}\bigr)}
  =(1+o(1))\sqrt{\frac{v}{2q(1-q)}}.
\]
\end{corollary}

Both comparisons turn on the factor $2q(1-q)$.
The next remark says where it comes from and when it leaves the most room for $L$.

\begin{remark}\label{rem:count}
The factor $2q(1-q)$ is the variance of the homogeneous submodel $b_{ji}=q$, $b_{li}=1-q$, on which every bound based on $X$ must also be valid.
At interior $q$ it therefore stays bounded away from zero however small $v$ becomes.
The advantage of $L$ is thus largest when both models are nearly deterministic on most problems.
\end{remark}
The comparison is not one-sided: the pooled-count bound is valid in finite samples, while HOCI attains the nominal level only as $Nv$ and $Tv$ grow.

\section{Experiments}
In this section, we evaluate HOCI on synthetic datasets and on three real-world applications: model quantization, training, and leaderboard comparison.

\subsection{Synthetic Studies}
\paragraph{Data-Generating Process.}
We fix a benchmark of \(N=5000\) problems, each carrying a difficulty level \(\mathrm{lev}(i)\), and \(M\) models.
Each evaluation is scored as correct or incorrect, with the weakest and strongest models succeeding at level \(g\) with probabilities \(\underline b_g\) and \(\overline b_g\).
The \(M\) models are spread evenly between them: $b_{ji}=\underline b_{\mathrm{lev}(i)}+\frac{j-1}{M-1}\bigl(\overline b_{\mathrm{lev}(i)}-\underline b_{\mathrm{lev}(i)}\bigr).$
Table~\ref{tab:settings} gives \(\underline b_g\) and \(\overline b_g\) at each difficulty level for four settings: homogeneous (Setting~1), dense heterogeneous (Setting~2), rare-pass (Setting~3), and nearly deterministic (Setting~4).
Evaluation outcomes are independent \(\operatorname{Bernoulli}(b_{ji})\) draws, so the true gains \(\theta_{jl}=N^{-1}\sum_{i=1}^N(b_{ji}-b_{li})\in[-1,1]\) are known.
Each method uses \(1.043N\) evaluations per model, which our bound splits into a full run \(N\) and three evaluations on each of \(T=\lceil\sqrt N\rceil=71\) randomly drawn problems.
Each setting is independently simulated \(10,000\) times.

\paragraph{Baselines.}
To the best of our knowledge, no existing method exploits within-problem variability to bound the paired gain, so no direct baseline exists.
To establish a comparison, we construct three finite-sample baselines from existing tools and run them at the same budget.
\emph{Pooled} and \emph{Armwise} apply the optimal monotone lower confidence bound \citep{mattner2014confidence,bancal2022simple} to the pooled count and to each model separately.
\emph{VarAdapt} combines a Clopper--Pearson interval for the within-problem variance with a Bennett or Berry--Esseen cutoff.
Each is applied to every pair with the same Bonferroni adjustment, and Section \ref{app:baselines} gives the details.

% To the best of our knowledge, no existing method exploits within-problem variability to bound the paired gain, so no direct baseline exists.
% To establish a comparison, we construct three finite-sample baselines from existing tools and run them at the same budget.
% \emph{Pooled} applies the optimal monotone lower confidence bound
% \citep{mattner2014confidence,bancal2022simple} to the pooled count of
% correct evaluations of model~\(j\) and incorrect evaluations of model~\(l\).
% \emph{Armwise} applies the same bound to each model separately and combines the two by Bonferroni's inequality.
% \emph{VarAdapt} first forms a Clopper--Pearson interval for the within-problem variance from the same evaluations as our bound, then takes the tighter of a Bennett and a Berry--Esseen cutoff at that interval.
% For \(M\) models, each baseline is applied to every pair with the same Bonferroni adjustment as our bound.
% Details of the three baselines are given in Appendix~\ref{app:comparators}.

\paragraph{HOCI attains nominal coverage with the smallest shortfall.}
Table~\ref{tab:sim-two} reports the coverage and shortfall of the lower bounds \(L\) for two models in the four settings.
Only HOCI tracks the nominal level.
The baselines over-cover, reaching \(100.00\%\).
Our bound has the smallest shortfall in every setting, reducing that of the best baseline by \(35.4\%\), \(19.7\%\), \(34.9\%\), and \(68.0\%\) in Settings~1--4.
Against the pooled-count bound, the comparator of Theorem~\ref{thm:count}, the reductions are \(36.3\%\), \(19.7\%\), \(66.7\%\), and \(80.2\%\).
These track the predicted \(1-\sqrt{v/(2q(1-q))}\) of \(37.6\%\), \(21.7\%\), \(68.7\%\), and \(84.7\%\), and follow the same order: the advantage grows as \(v\) shrinks relative to the binomial variance \(2q(1-q)\) that count-based bounds must assume.
At the same evaluation budget, HOCI is the only method with a positive mean lower bound in Setting~4, where the true gain is \(0.39\) percentage points.
Its \(Tv=0.83\) also falls outside the regime of Proposition~\ref{prop:shortfall}, where the floor in \(\widetilde v\) widens the bound and leaves HOCI conservative at \(98.01\%\).
Table~\ref{tab:sim-multi} shows that the same pattern holds for two-sided confidence intervals.

\begin{table*}
    \centering
    \caption{Observed coverage and shortfall of nominal \(95\%\) lower confidence bounds for two models in the four settings.
    Coverage is in percent and should be close to \(95\%\) rather than large.
    Shortfall \(\theta-\E L\) of the lower bound \(L\) and the true gain \(\theta\) are in units of \(10^{-2}\).
    Results are means over \(10{,}000\) resampled replications with Monte Carlo standard errors as subscripts.
    Bold and underlined values mark the smallest and second smallest shortfalls.}
        \resizebox{\textwidth}{!}{%
    \begin{tabular}{cccccccccc}
        \toprule
        & \multicolumn{4}{c}{Coverage (\(95\%\))} & \multicolumn{4}{c}{Shortfall\(\downarrow\)} & \\
        \cmidrule(lr){2-5}\cmidrule(lr){6-9}
        Setting & Pooled & Armwise & VarAdapt & HOCI & Pooled & Armwise & VarAdapt & HOCI & True \(\theta\)\\
        \midrule
        1 & \(99.68_{0.06}\) & \(99.66_{0.06}\) & \(99.38_{0.08}\) & \(94.91_{0.22}\)
          & \(1.60_{0.01}\) & \(\underline{1.58}_{0.01}\) & \(1.59_{0.01}\) & \(\mathbf{1.02}_{0.01}\) & 17.00\\
        2 & \(98.06_{0.14}\) & \(99.83_{0.04}\) & \(98.99_{0.10}\) & \(95.04_{0.22}\)
          & \(\underline{1.52}_{0.01}\) & \(2.14_{0.01}\) & \(1.75_{0.01}\) & \(\mathbf{1.22}_{0.01}\) & 33.50\\
        3 & \(100.00_{0.00}\) & \(99.79_{0.05}\) & \(99.98_{0.01}\) & \(95.15_{0.21}\)
          & \(1.62_{0.00}\) & \(\underline{0.83}_{0.00}\) & \(1.30_{0.00}\) & \(\mathbf{0.54}_{0.00}\) & 3.35\\
        4 & \(100.00_{0.00}\) & \(100.00_{0.00}\) & \(100.00_{0.00}\) & \(98.01_{0.14}\)
          & \(1.62_{0.00}\) & \(2.73_{0.00}\) & \(\underline{1.00}_{0.00}\) & \(\mathbf{0.32}_{0.00}\) & 0.39\\
        \bottomrule
    \end{tabular}}
    \label{tab:sim-two}
\end{table*}

\begin{figure*}[t]
\centering
\includegraphics[width=0.7\textwidth]{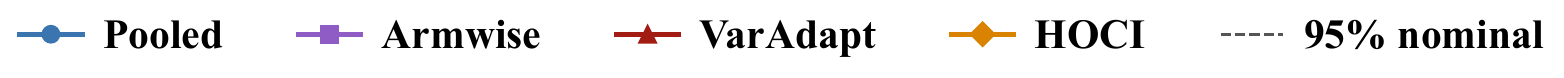}\\[2pt]
\begin{subfigure}{0.23\textwidth}
    \includegraphics[width=\linewidth]{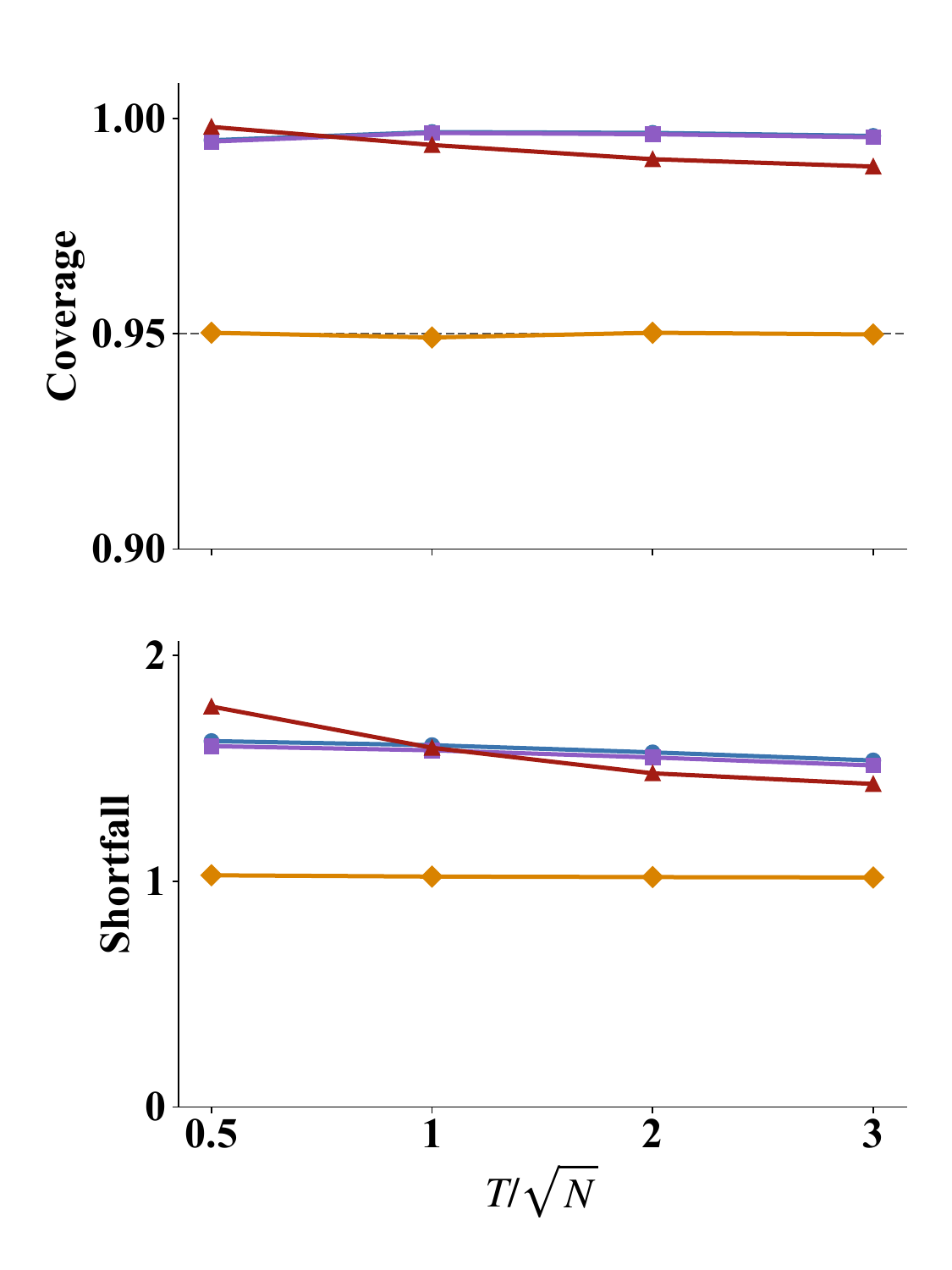}
    \caption{Follow-up size \(T\)}
\end{subfigure}
\hfill
\begin{subfigure}{0.23\textwidth}
    \includegraphics[width=\linewidth]{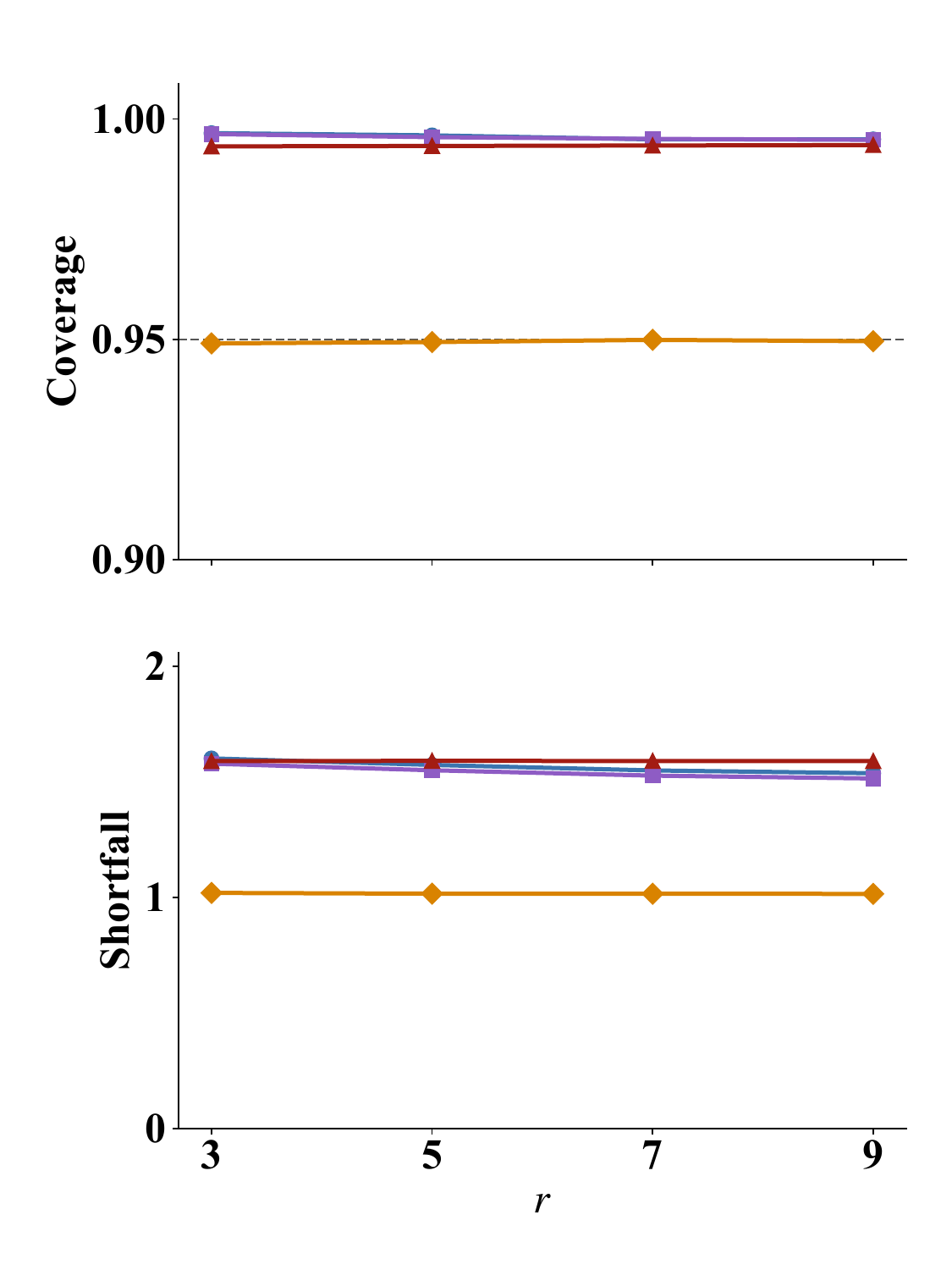}
    \caption{Evaluations per problem \(r\)}
\end{subfigure}
\hfill
\begin{subfigure}{0.23\textwidth}
    \includegraphics[width=\linewidth]{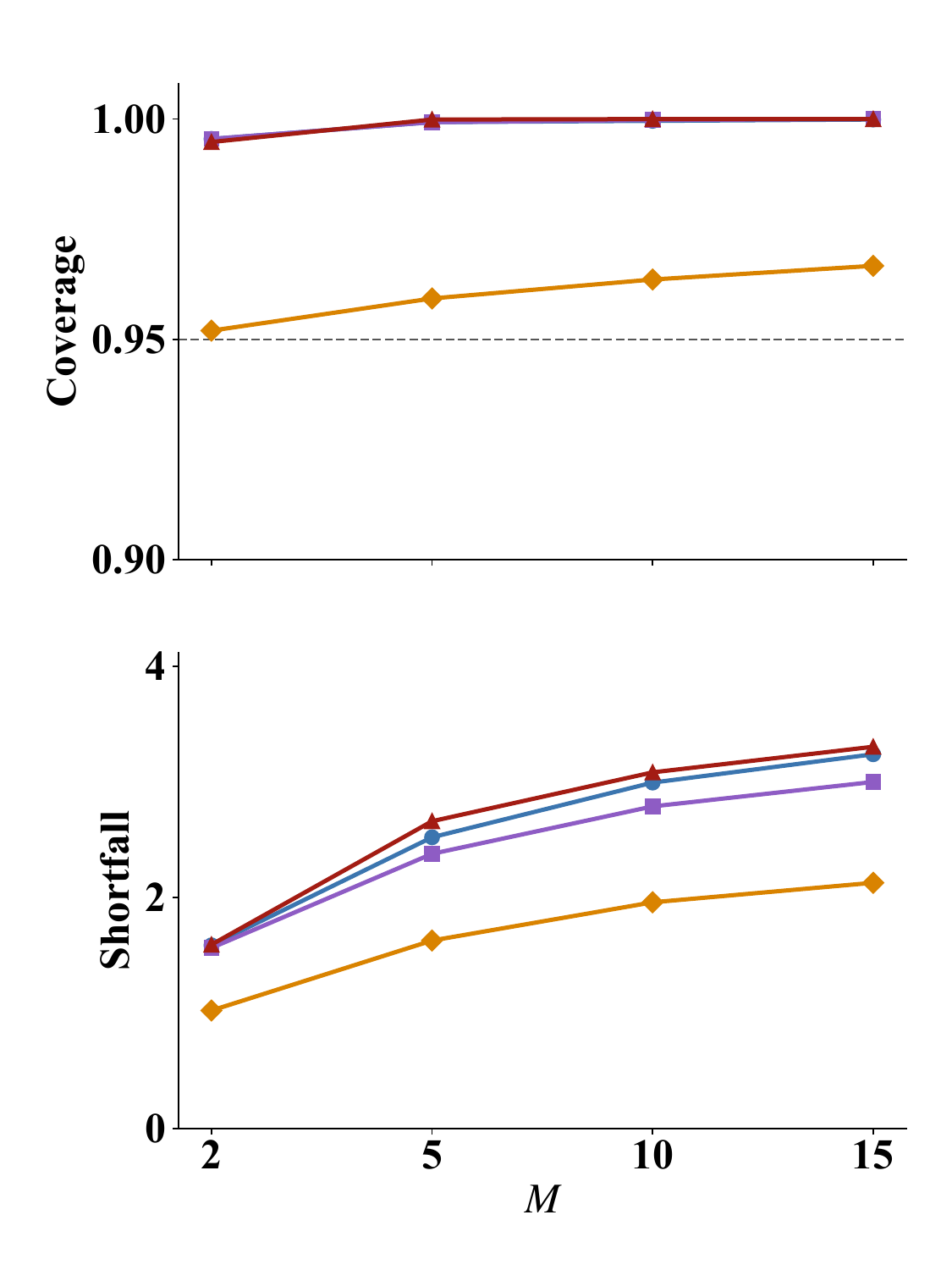}
    \caption{Number of models \(M\)}
\end{subfigure}
\hfill
\begin{subfigure}{0.23\textwidth}
    \includegraphics[width=\linewidth]{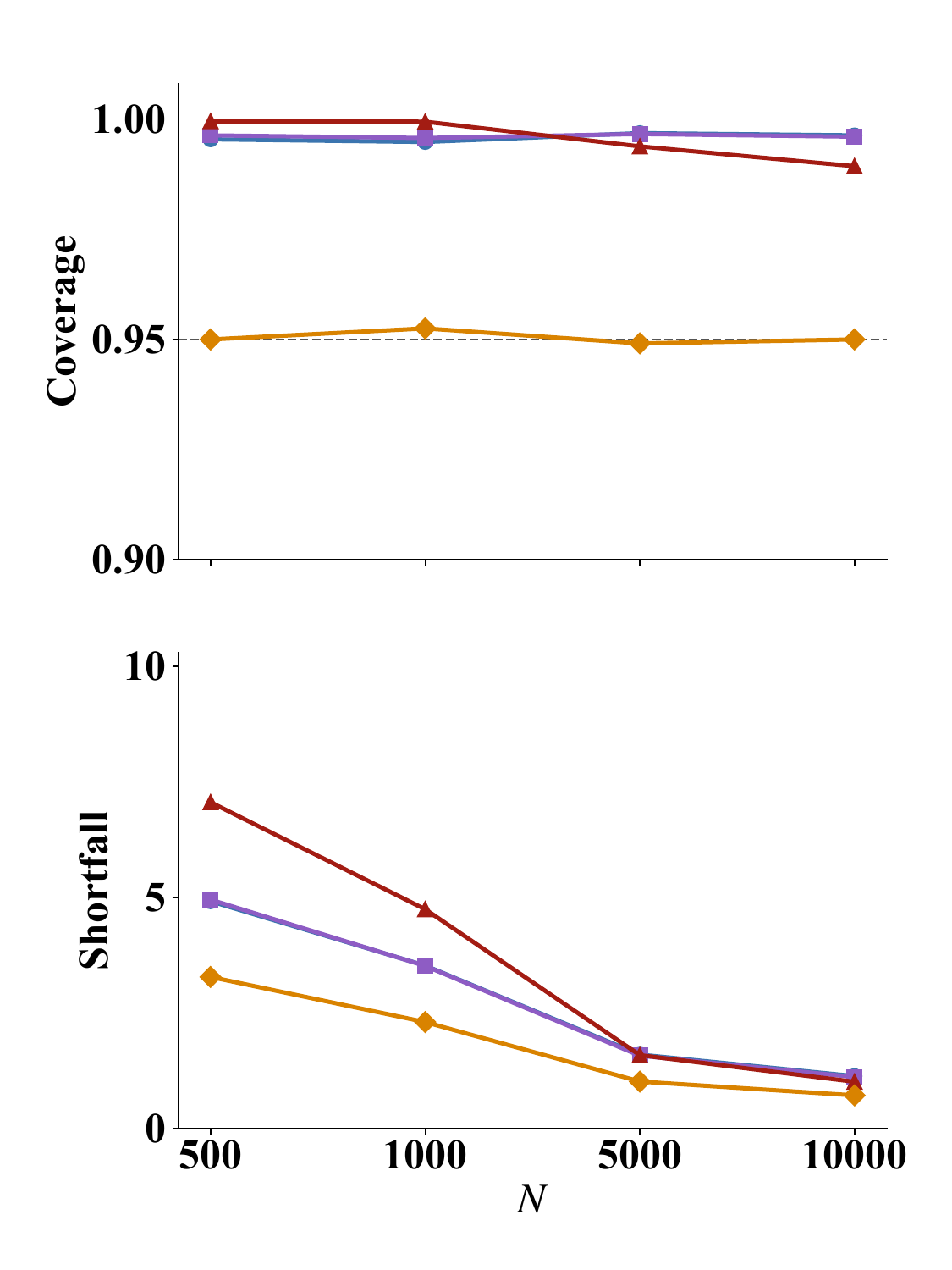}
    \caption{Benchmark size \(N\)}
\end{subfigure}
\caption{Ablations on Setting~1: (a) follow-up size \(T\), (b) evaluations per problem \(r\), (c) number of models \(M\), and (d) benchmark size \(N\).
Each panel shows coverage above shortfall, for one-sided bounds at the nominal \(95\%\) level.
Panels (a), (b) and (d) compare two models; (c) reports simultaneous bounds over all \(\binom{M}{2}\) pairs.}
\label{fig:ablation-a}
\end{figure*}

\paragraph{Ablation Studies.}
We conduct a series of ablation studies under diverse experimental conditions.
First, \Cref{fig:ablation-a}~(a) reports the coverage and shortfall as the follow-up size varies over \(T/\sqrt N\in\{0.5,1,2,3\}\), an extra budget of \(0.02N\) to \(0.13N\) evaluations per model.
Our shortfall is the smallest at every budget and barely moves across the range: the follow-up calibrates the bound rather than narrowing it (Proposition~\ref{prop:shortfall}).
Second, we vary the evaluations per follow-up problem over \(r\in\{3,5,7,9\}\), raising the budget from \(1.043N\) to \(1.128N\).
Figure~\ref{fig:ablation-a} (b) shows the shortfall is flat in \(r\), so we keep the smallest value that \eqref{eq:G} admits.
Third, we vary the number of models over \(M\in\{2,5,10,15\}\), growing \(|\mathcal K|\) from \(1\) to \(105\).
Figure~\ref{fig:ablation-a} (c) shows the coverage at or above the nominal level throughout, with our bound the narrowest at every \(M\).
Finally, we vary the benchmark size over \(N\in\{500,1000,5000,10000\}\) with \(T=\lceil\sqrt N\rceil\).
Figure~\ref{fig:ablation-a} (d) shows the shortfall decaying at the \(N^{-1/2}\) rate of Proposition~\ref{prop:shortfall}, with coverage at the nominal level.
Overall, we recommend using \(T=\lceil\sqrt{N}\rceil\) with \(r=3\) as the default configuration in practice.

\paragraph{Higher-order Corrections and Convergence Rates.}
Lemma~\ref{lem:pairwise-coverage} identifies two distinct sources of first-order coverage error: skewness and variance-estimation uncertainty.
When $T\asymp\sqrt N$ and $v$ is bounded away from zero, both generally contribute errors of order $N^{-1/2}$, whereas correcting both reduces the error to $O(N^{-1})$.
To verify this prediction, we compare four variants under the same evaluation design across seven synthetic settings: the uncorrected Gaussian bound (Naive), each correction alone (+Skew and +Var), and both together (HOCI).
Figure~\ref{fig:ablation-correct} shows that the variance-estimation correction increases coverage, while the skewness correction can shift it in either direction.
For example, in the near-ceiling setting (Figure~\ref{fig:ablation-correct}(f)), the two corrections shift coverage by $-0.20$ and $+0.99$ percentage points, respectively, for skewness and variance estimation at $T=\lceil\sqrt N\rceil$, jointly bringing coverage close to the nominal level.
We further examine the absolute one-sided coverage error as $N$ increases with $T=\lceil\sqrt N\rceil$ and $r=3$.
Figure~\ref{fig:convergence-rates} shows that neither correction alone consistently achieves second-order accuracy across settings, whereas HOCI exhibits an empirical convergence rate close to $N^{-1}$, confirming the complementary roles of the two corrections.

\subsection{Real Data Application}
We evaluate HOCI in three practical scenarios: model quantization, model training, and leaderboard comparisons, with $T=\lceil\sqrt N\rceil$ and $r=3$ by default.
Since the true gains are unknown, we assess coverage over $10{,}000$ Monte Carlo replications using problem-level success probabilities estimated from 10 of the 14 runs per model, with the remaining four held out for the reported intervals (Appendix~\ref{app:setup}).

\paragraph{Application to LLM Quantization.}
Post-training quantization maps pretrained weights to low-bit formats without retraining, making LLMs cheaper to deploy at a possible loss of accuracy \citep{cha2026coreq,gim2026signrot}.
Deployment requires only ruling out a large loss, so a one-sided upper bound on it suffices.
Formally, with $f_j$ the quantized model and $f_l$ its full-precision counterpart, we seek the coverage guarantee \eqref{eq:coverage} for $\mathcal K=\{(j,l)\}$, so that $-L_{jl}$ bounds the accuracy loss $\theta_{lj}$ from above.
We evaluate Qwen3.5-9B \citep{qwen3.5} and its W4A16 quantized version \citep{redhat2026qwen35w4a16} on three tasks: topic classification on AGNews \citep{zhang2015character}, knowledge reasoning on MMLU-Pro \citep{wang2024mmlupro}, and mathematical reasoning on GSM8K \citep{cobbe2021gsm8k}.

Table~\ref{tab:quant-bounds} presents the coverage and shortfall of the upper bounds on the accuracy loss of W4A16 quantization on the three benchmarks.
Our bound has the smallest mean shortfall on all three benchmarks, with observed coverage of the gain under the fitted profiles ranging from \(94.89\%\) to \(95.40\%\).
For example, for AGNews (\(N=7{,}600\)), we set \(T=\lceil\sqrt{N}\rceil=88\) and \(r=3\).
HOCI uses one full run plus \(264\) follow-up evaluations per model, about \(65.5\%\) fewer evaluations than the \(3\) full runs used to compute the seed-to-seed standard deviations in Table~\ref{tab:quant-accuracy}.
At the same evaluation budget, HOCI achieves a mean shortfall of \(0.80\) percentage points, compared with \(1.17\) for the best baseline.
On MMLU-Pro and GSM8K, the corresponding shortfalls are \(0.67\) and \(1.73\) percentage points for our bound, compared with \(0.83\) and \(3.12\) for the best baselines.

\begin{table*}
\centering 
\caption{Observed coverage and shortfall of nominal \(95\%\) one-sided upper bounds on the accuracy loss of W4A16 quantization for Qwen3.5-9B.
Coverage is in percent and should be close to \(95\%\) rather than large.
The expected shortfall \(\E U-\theta_{lj}\), where \(U\) denotes the upper bound, and the true loss \(\theta_{lj}\) are in units of \(10^{-2}\).
Results are means over \(10{,}000\) resampled replications with Monte Carlo standard errors as subscripts.
Bold and underlined values mark the smallest and second smallest shortfalls.}
    \resizebox{\textwidth}{!}{%
    \begin{tabular}{cccccccccc}
        \toprule
         & \multicolumn{4}{c}{Coverage (\(95\%\))} & \multicolumn{4}{c}{Shortfall \(\downarrow\)} & \\
        \cmidrule(lr){2-5}\cmidrule(lr){6-9}
        Benchmark & Pooled & Armwise & VarAdapt & HOCI & Pooled & Armwise & VarAdapt & HOCI & True \(\theta\)\\
        \midrule
        AGNews  & \(100.00_{0.00}\) & \(100.00_{0.00}\) & \(99.90_{0.03}\) & \(95.40_{0.21}\) & \(\underline{1.17}_{0.01}\) & \(1.25_{0.01}\) & \(1.53_{0.01}\)& \(\mathbf{0.80}_{0.01}\)& 0.41\\
        MMLU-Pro & \(98.40_{0.13}\) & \(100.00_{0.00}\) & \(97.00_{0.16}\) & \(95.40_{0.21}\) & \(0.93_{0.01}\) & \(1.50_{0.01}\) & \(\underline{0.83}_{0.01}\) & \(\mathbf{0.67}_{0.01}\) & 0.22\\
        GSM8K & \(99.86_{0.04}\) & \(99.99_{0.01}\) & \(99.97_{0.02}\) & \(94.89_{0.22}\) & \(\underline{3.12}_{0.01}\) & \(3.89_{0.01}\) & \(3.80_{0.01}\) & \(\mathbf{1.73}_{0.01}\) & 4.39\\
        \bottomrule
    \end{tabular}}
    \label{tab:quant-bounds}
\end{table*}

\paragraph{Application to LLM Training.}
Post-training improves an LLM on downstream tasks in stages, and each stage has to earn its place in the pipeline.
For example, GrepSeek \citep{salemi2026grepseek} post-trains Qwen3.5-9B \citep{qwen3.5} into a search agent, first by supervised fine-tuning (SFT) and then by group relative policy optimization (GRPO).
The natural comparison set is therefore \(\mathcal K=\{(\mathrm{SFT},\mathrm{Base}),(\mathrm{GRPO},\mathrm{SFT})\}\), and \eqref{eq:coverage} certifies both stages simultaneously at level \(\alpha\).
We evaluate the three checkpoints on the multi-hop benchmark MuSiQue \citep{trivedi2022musique} and the single-hop benchmark TriviaQA \citep{joshi2017triviaqa}, and score answers by exact match (EM).

\Cref{tab:post-accuracy} summarizes the exact-match accuracy of the three GrepSeek checkpoints on MuSiQue and TriviaQA.
Tables~\ref{tab:post-musique} and~\ref{tab:post-triviaqa} report the coverage and shortfall of the lower bounds \(L\) for the two post-training stages on MuSiQue and TriviaQA.
Our bound also attains the nominal coverage at every stage and has the smallest shortfall throughout.
The results indicate that the two benchmarks differ in where the gain comes from: GRPO contributes more than twice the cold-start stage on MuSiQue, whereas the two stages contribute about equally on TriviaQA.
Multi-hop questions appear to benefit most from the search policy that GRPO refines, while single-hop retrieval is largely learned during the cold start.
Thus, our bound gives a finer picture of where a training pipeline earns its gains.

\begin{table*}[t]
    \centering
    \small
\caption{
Observed coverage and shortfall of nominal \(97.5\%\) one-sided lower bounds on the exact-match gain for the two post-training stages of GrepSeek on MuSiQue.
Coverage is in percent and should be close to \(97.5\%=1-\alpha/|\mathcal K|\) rather than large.
Shortfall \(\theta_{jl}-\E L_{jl}\) and the true gain \(\theta_{jl}\) are in units of \(10^{-2}\).
Results are means over \(10{,}000\) resampled replications with Monte Carlo standard errors as subscripts.
Bold and underlined values mark the smallest and second smallest shortfalls.}
    \resizebox{\textwidth}{!}{%
    \begin{tabular}{cccccccccc}
        \toprule
         & \multicolumn{4}{c}{Coverage (\(97.5\%\))} & \multicolumn{4}{c}{Shortfall \(\downarrow\)} & \\
        \cmidrule(lr){2-5}\cmidrule(lr){6-9}
        Stage & Pooled & Armwise & VarAdapt & HOCI & Pooled & Armwise & VarAdapt & HOCI & True \(\theta\)\\
        \midrule
        Base\(\to\)SFT  & \(100.00_{0.00}\) & \(100.00_{0.00}\) & \(99.99_{0.01}\) & \(97.36_{0.16}\) & \(2.76_{0.01}\) & \(2.82_{0.01}\) & \(\underline{2.60}_{0.01}\) & \(\mathbf{1.18}_{0.01}\) & 3.76\\
        SFT\(\to\)GRPO  & \(100.00_{0.00}\) & \(100.00_{0.00}\) & \(100.00_{0.00}\) & \(97.49_{0.16}\) & \(2.75_{0.01}\) & \(3.36_{0.01}\) & \(\underline{2.71}_{0.01}\) & \(\mathbf{1.27}_{0.01}\) & 8.62\\
        \bottomrule
    \end{tabular}}
    \label{tab:post-musique}
\end{table*}

\begin{table*}[t]
\centering
\caption{Simultaneous \(95\%\) confidence intervals for the row model's gain over the column model on AGNews, in units of \(10^{-2}\), from one evaluation run and a follow-up on \(T=\lceil\sqrt N\rceil=88\) problems.}
\label{tab:lb-agnews-matrix}
\begin{tabular}{lccccc}
\toprule
 & Qwen3.5-9B & Llama-3.1-8B & MiMo-7B-RL & Gemma-4-E4B & Granite-4.2-8B\\
\midrule
Qwen3.5-9B & \textemdash & \([-0.32,\ 2.45]\) & \([2.68,\ 5.49]\) & \([6.84, 9.36]\) & \([9.56, 11.96]\)\\
\addlinespace[2pt]
Llama-3.1-8B &  & \textemdash & \([1.60, 4.43]\) & \([5.76, 8.42]\) & \([8.57, 10.84]\)\\
\addlinespace[2pt]
MiMo-7B-RL &  &  & \textemdash & \([2.60, 5.56]\) & \([5.50,\ 7.74]\)\\
\addlinespace[2pt]
Gemma-4-E4B &  &  &  & \textemdash & \([1.52,\ 3.68]\)\\
\addlinespace[2pt]
Granite-4.2-8B &  &  &  &  & \textemdash\\
\bottomrule
\end{tabular}
\end{table*}

\paragraph{Application to LLM leaderboard.}
LLM leaderboards have become the dominant means of comparing model capabilities.
A rank says nothing about how much one model leads another, and both ends of the gain matter.
We compare five open-weight LLMs---Gemma-4-E4B \citep{team2026gemma}, Granite-4.2-8B \citep{granite2026granite42}, Llama-3.1-8B \citep{grattafiori2024llama}, MiMo-7B-RL \citep{xiaomi2025mimo} and Qwen3.5-9B \citep{qwen3.5}---on AGNews \citep{zhang2015character}, MMLU-Pro \citep{wang2024mmlupro}, and GSM8K \citep{cobbe2021gsm8k}.
We take \(\mathcal K\) to be all \(10\) pairs and report the two-sided intervals \([L_{jl},-L_{lj}]\).

\Cref{tab:lb-intervals} reports coverage and mean width for the simultaneous \(95\%\) intervals on the three benchmarks.
HOCI has the smallest mean width on all three, with observed simultaneous coverage between \(95.95\%\) and \(96.17\%\).
On AGNews (\Cref{tab:lb-agnews-matrix}), nine of the ten intervals exclude zero: Qwen and Llama both lead MiMo, Gemma, and Granite, which are in turn fully ordered, and only the Qwen--Llama order remains open.
On MMLU-Pro (\Cref{tab:lb-mmlu-matrix}), all ten signs are certified.
GSM8K (\Cref{tab:lb-gsm8k-matrix}), the smallest benchmark, is the hardest to resolve.
Six of its ten intervals exclude zero: Granite leads each of the other four models, and Gemma leads Llama and MiMo.
The remaining four contain zero, so the order of Qwen relative to Gemma, Llama, and MiMo, and of Llama relative to MiMo, is unresolved at this budget, and the certificate yields a partial order rather than a full ranking.
The standard deviations in \Cref{tab:lb-accuracy} take \(14\) full runs per model and come with no coverage statement for the gains.
Each of our certificates instead rests on a follow-up of at most \(110\) problems, that is, at most \(1.08\) runs per model and roughly \(13\) times fewer evaluations.

\section{Conclusion}
This paper proposes HOCI, an efficient method for constructing simultaneous confidence intervals for differences in expected performance between LLMs on a fixed benchmark.
Our approach repeats the evaluation only on a small random subset of problems to estimate the within-problem variance and skewness.
It then refines the normal approximation with higher-order corrections and applies a Bonferroni correction to construct the simultaneous confidence intervals.
Under the conditions of Remark~\ref{rem:delta}, with within-problem variances bounded away from zero, HOCI achieves an $O(N^{-1})$ simultaneous coverage deficiency with only $O(\sqrt{N})$ additional evaluations per model.
Extensive experiments on both synthetic and real-world benchmarks demonstrate that HOCI attains coverage close to the nominal level while producing narrower intervals than existing baselines at the same evaluation budget.

\paragraph{Limitation.}
The coverage guarantees of HOCI are conditional on the fixed benchmark and evaluation protocol and do not extend to out-of-distribution tasks.

% Large language models (LLMs) often perform better when they generate long chain-of-thought reasoning than when they answer directly without thinking.
% We apply our method to give a lower confidence bound on this gain in pass@$k$.

\clearpage

\bibliography{example_paper}

@article{mattner2014confidence,
  title={Confidence intervals for average success probabilities},
  author={Mattner, Lutz and Tasto, Christoph},
  journal={arXiv preprint arXiv:1403.0229},
  year={2014}
}

@misc{qwen3.5,
    title  = {{Qwen3.5}: Towards Native Multimodal Agents},
    author = {{Qwen Team}},
    month  = {February},
    year   = {2026},
    url    = {https://qwen.ai/blog?id=qwen3.5}
}

@article{bancal2022simple,
  title={Simple Buehler-optimal confidence intervals on the average success probability of independent Bernoulli trials},
  author={Bancal, Jean-Daniel and Sekatski, Pavel},
  journal={arXiv preprint arXiv:2212.12558},
  year={2022}
}

@article{trivedi2022musique,
  title   = {{MuSiQue}: Multihop Questions via Single-hop Question Composition},
  author  = {Trivedi, Harsh and Balasubramanian, Niranjan and Khot, Tushar and Sabharwal, Ashish},
  journal = {Transactions of the Association for Computational Linguistics},
  volume  = {10},
  pages   = {539--554},
  year    = {2022}
}

@article{salemi2026grepseek,
  title={GrepSeek: Training Search Agents for Direct Corpus Interaction},
  author={Salemi, Alireza and Zeng, Chang and Nijasure, Atharva and Chung, Jui-Hui and Rahimi, Razieh and Diaz, Fernando and Zamani, Hamed},
  journal={arXiv preprint arXiv:2605.29307},
  year={2026}
}

@article{gao2026anytime,
  title   = {Anytime-Valid {LLM} Leaderboards via Benchmark-weighted and
             Block-Factorized $e$-Processes},
  author  = {Gao, Hongfu and Zhang, Songxin and Xie, Zejian and Jing, Bingyi and
             Zhou, Wang and Liu, Yiming},
  journal = {arXiv preprint arXiv:2609.32248},
  year    = {2026},
  doi     = {10.48550/arXiv.2609.32248}
}

@article{satterthwaite,
  title   = {An approximate distribution of estimates of variance components},
  author  = {Satterthwaite, F. E.},
  journal = {Biometrics Bulletin},
  volume  = {2},
  number  = {6},
  pages   = {110--114},
  year    = {1946},
  doi     = {10.2307/3002019}
}

@article{fisher1960percentile,
  title   = {The percentile points of distributions having known cumulants},
  author  = {Fisher, R. A. and Cornish, E. A.},
  journal = {Technometrics},
  volume  = {2},
  number  = {2},
  pages   = {209--225},
  year    = {1960},
}

@inproceedings{
cha2026coreq,
title={CoreQ: Mismatch-Corrected Successive Rounding for {LLM} Quantization},
author={Seohyeon Cha and Huancheng Chen and Dongjun Kim and Haoran Zhang and Kevin S Chan and Gustavo De Veciana and Haris Vikalo},
booktitle={Advances in Neural Information Processing Systems},
year={2026},
}

@inproceedings{
gim2026signrot,
title={SignRot: {LLM} Quantization with Massive Outlier-Aware Sign-Adjusted Rotation},
author={Jaehun Gim and Jaewoo Kim and Gyuwan Kim and Seo Yeon Park},
booktitle={Annual Conference on Neural Information Processing Systems},
year={2026},
}

@misc{redhat2026qwen35w4a16,
  author       = {{RedHatAI}},
  title        = {{Qwen3.5-9B-quantized.w4a16}},
  year         = {2026},
  howpublished = {\url{https://huggingface.co/RedHatAI/Qwen3.5-9B-quantized.w4a16}}
}

@inproceedings{wang2024mmlupro,
  title     = {{MMLU-Pro}: A More Robust and Challenging Multi-Task Language Understanding Benchmark},
  author    = {Wang, Yubo and Ma, Xueguang and Zhang, Ge and others},
  booktitle = {Advances in Neural Information Processing Systems},
  year      = {2024}
}

@article{cobbe2021gsm8k,
  title   = {Training Verifiers to Solve Math Word Problems},
  author  = {Cobbe, Karl and Kosaraju, Vineet and Bavarian, Mohammad and others},
  journal = {arXiv preprint arXiv:2110.14168},
  year    = {2021}
}

@inproceedings{joshi2017triviaqa,
  title     = {{TriviaQA}: A Large Scale Distantly Supervised Challenge Dataset for Reading Comprehension},
  author    = {Joshi, Mandar and Choi, Eunsol and Weld, Daniel S. and Zettlemoyer, Luke},
  booktitle = {Annual Meeting of the Association for Computational Linguistics},
  pages     = {1601--1611},
  year      = {2017}
}

@inproceedings{
gu2026anytimevalid,
title={Anytime-Valid Inference for Online Ranking of Large Language Models},
author={Runzhe Gu and Wenguang Sun and Bowen Gang and Xintao Xia},
booktitle={International Conference on Machine Learning},
year={2026},
}

@inproceedings{pmlr-v267-bowyer25a,
  title = 	 {Position: Don’t Use the {CLT} in {LLM} Evals With Fewer Than a Few Hundred Datapoints},
  author =       {Bowyer, Sam and Aitchison, Laurence and Ivanova, Desi R.},
  booktitle = 	 {International Conference on Machine Learning},
  pages = 	 {81143--81184},
  year = 	 {2025},
}

@article{xiaomi2025mimo,
  title={MiMo: Unlocking the Reasoning Potential of Language Model--From Pretraining to Posttraining},
  author={Xiaomi, LLM and Xia, Bingquan and Shen, Bowen and Zhu, Dawei and Zhang, Di and Wang, Gang and Zhang, Hailin and Liu, Huaqiu and Xiao, Jiebao and Dong, Jinhao and others},
  journal={arXiv preprint arXiv:2505.07608},
  year={2025}
}

@article{team2026gemma,
  title={Gemma 4 technical report},
  author={Gemma, Team and Abd, Sherif El and Aggarwal, Vaibhav and Algayres, Robin and Andreev, Alek and Bachem, Olivier and Ballantyne, Ian and Brick, Cormac and C{\u{a}}rbune, Victor and Casbon, Michelle and others},
  journal={arXiv preprint arXiv:2607.02770},
  year={2026}
}

@article{grattafiori2024llama,
  title={The llama 3 herd of models},
  author={Grattafiori, Aaron and Dubey, Abhimanyu and Jauhri, Abhinav and Pandey, Abhinav and Kadian, Abhishek and Al-Dahle, Ahmad and Letman, Aiesha and Mathur, Akhil and Schelten, Alan and Vaughan, Alex and others},
  journal={arXiv preprint arXiv:2407.21783},
  year={2024}
}

@misc{granite2026granite42,
  author       = {{Granite Team}},
  title        = {Granite 4.2 {LLMs}: How They're Built},
  year         = {2026},
  howpublished = {Hugging Face blog},
  note         = {Published 25 August 2026},
  url          = {https://huggingface.co/blog/ibm-granite/granite-4-2}
}

@inproceedings{
frantar2023optq,
title={{OPTQ}: Accurate Quantization for Generative Pre-trained Transformers},
author={Elias Frantar and Saleh Ashkboos and Torsten Hoefler and Dan Alistarh},
booktitle={International Conference on Learning Representations },
year={2023},
}

@misc{wang2026mapunifiedframeworkreliable,
      title={MaP: A Unified Framework for Reliable Evaluation of Pre-training Dynamics}, 
      author={Jiapeng Wang and Changxin Tian and Kunlong Chen and Ziqi Liu and Jiaxin Mao and Wayne Xin Zhao and Zhiqiang Zhang and Jun Zhou},
      year={2026},
      eprint={2510.09295},
      archivePrefix={arXiv},
      primaryClass={cs.CL},
      url={https://arxiv.org/abs/2510.09295}, 
}

@article{madaan2024quantifying,
  title={Quantifying variance in evaluation benchmarks},
  author={Madaan, Lovish and Singh, Aaditya K and Schaeffer, Rylan and Poulton, Andrew and Koyejo, Sanmi and Stenetorp, Pontus and Narang, Sharan and Hupkes, Dieuwke},
  journal={arXiv preprint arXiv:2406.10229},
  year={2024}
}

@article{gonzalez2025repetitions,
  title={Do repetitions matter? Strengthening reliability in LLM evaluations},
  author={Gonzalez, Miguel Angel Alvarado and Hernandez, Michelle Bruno and Perez, Miguel Angel Pe{\~n}aloza and Orozco, Bruno Lopez and Soto, Jesus Tadeo Cruz and Malagon, Sandra},
  journal={arXiv preprint arXiv:2509.24086},
  year={2025}
}

@article{vashurin2025benchmarking,
  title={Benchmarking uncertainty quantification methods for large language models with lm-polygraph},
  author={Vashurin, Roman and Fadeeva, Ekaterina and Vazhentsev, Artem and Rvanova, Lyudmila and Vasilev, Daniil and Tsvigun, Akim and Petrakov, Sergey and Xing, Rui and Sadallah, Abdelrahman and Grishchenkov, Kirill and others},
  journal={Transactions of the Association for Computational Linguistics},
  volume={13},
  pages={220--248},
  year={2025},
}

@article{wang2024confidence,
  title={Confidence Diagram of Nonparametric Ranking for Uncertainty Assessment in Large Language Models Evaluation},
  author={Wang, Zebin and Han, Yi and Fang, Ethan X and Wang, Lan and Lu, Junwei},
  journal={arXiv preprint arXiv:2412.05506},
  year={2024}
}

@article{wang2025measuring,
  title={Measuring all the noises of LLM evals},
  author={Wang, Sida I},
  journal={arXiv preprint arXiv:2512.21326},
  year={2025}
}

@inproceedings{
zhou2026celeus,
title={{CELEUS}: Certifiable and Efficient {LLM} Evaluation via E-Processes},
author={Zhijian Zhou and Zesheng Ye and Zhaorun Chen and Bo Li and Feng Liu},
booktitle={The ICML 2026 Workshop on Hypothesis Testing},
year={2026},
}

@article{wang2025cer,
  title={Cer-eval: Certifiable and cost-efficient evaluation framework for llms},
  author={Wang, Ganghua and Chen, Zhaorun and Li, Bo and Xu, Haifeng},
  journal={arXiv preprint arXiv:2505.03814},
  year={2025}
}

@article{wu2026efficient,
  title={Efficient evaluation of llm performance with statistical guarantees},
  author={Wu, Skyler and Nair, Yash and Cand{\`e}s, Emmanuel J},
  journal={arXiv preprint arXiv:2601.20251},
  year={2026}
}

@article{hsu2026efficient,
  title={Efficient Sequential Evaluation of Large Language Models},
  author={Hsu, Chia-Yu and Shekhar, Shubhanshu},
  journal={Advances in Neural Information Processing Systems},
  year={2026}
}

@article{miller2024adding,
  title={Adding error bars to evals: A statistical approach to language model evaluations},
  author={Miller, Evan},
  journal={arXiv preprint arXiv:2411.00640},
  year={2024}
}

@inproceedings{
tian2026beyond,
title={Beyond Benchmarks: Toward Causally Faithful Evaluation of Large Language Models},
author={Zhengshuyuan Tian and Wanling Gao and Chuanxin Lan and Chenxi Wang and Lei Wang and Guoxin Kang and Zhengxin Yang and Yunyou Huang and Xuehai Hong and Jianfeng Zhan},
booktitle={International Conference on Machine Learning},
year={2026},
}

@inproceedings{agashe2025llm,
  title={Llm-coordination: evaluating and analyzing multi-agent coordination abilities in large language models},
  author={Agashe, Saaket and Fan, Yue and Reyna, Anthony and Wang, Xin Eric},
  booktitle={Findings of the Association for Computational Linguistics: NAACL 2025},
  pages={8053--8072},
  year={2025}
}

@article{smith2026evaluating,
  title={Evaluating generalization capabilities of LLM-based agents in mixed-motive scenarios using concordia},
  author={Smith, Chandler and Abdulhai, Marwa and Diaz, Manfred and Tesic, Marko and Trivedi, Rakshit and Vezhnevets, Sasha and Hammond, Lewis and Clifton, Jesse and Chang, Minsuk and Duenez-Guzman, Edgar and others},
  journal={Advances in Neural Information Processing Systems},
  volume={38},
  year={2026}
}

@inproceedings{froger2026gaia2,
  title={Gaia2: Benchmarking LLM agents on dynamic and asynchronous environments},
  author={Froger, Romain and Andrews, Pierre and Bettini, Matteo and Budhiraja, Amar and Cabral, Ricardo and Do, Virginie and Garreau, Emilien and Gaya, Jean-Baptiste and Lauren{\c{c}}on, Hugo and Lecanu, Maxime and others},
  booktitle={International Conference on Learning Representations},
  volume={2026},
  pages={119758--119789},
  year={2026}
}

@article{zhang2026towards,
  title={Towards Reliable LLM Evaluation: Correcting the Winner's Curse in Adaptive Benchmarking},
  author={Zhang, Jiefu and Xu, Yang and Sun, Haixiang and Zhou, Zihan and Cao, Tianyu and Aggarwal, Vaneet},
  journal={Advances in Neural Information Processing Systems},
  year={2026}
}

@inproceedings{balkir2026confident,
  title={Confident rankings with fewer items: Adaptive LLM evaluation with continuous scores},
  author={Balkir, Esma and Pernthaller, Alice and Basaldella, Marco and Hern{\'a}ndez-Orallo, Jos{\'e} and Collier, Nigel},
  booktitle={Empirical Methods in Natural Language Processing},
  pages={47092--47108},
  year={2026}
}

@article{blackwell2024towards,
  title={Towards reproducible llm evaluation: Quantifying uncertainty in llm benchmark scores},
  author={Blackwell, Robert E and Barry, Jon and Cohn, Anthony G},
  journal={arXiv preprint arXiv:2410.03492},
  year={2024}
}

@inproceedings{
chen2026efficient,
title={Efficient Inference for Noisy {LLM}-as-a-Judge Evaluation},
author={Yiqun T. Chen and Sizhu Lu and Sijia Li and Moran Guo and Shengyi Li},
booktitle={International Conference on Machine Learning},
year={2026},
url={https://openreview.net/forum?id=tPcL3fgkjc}
}

@article{zhang2015character,
  title={Character-level convolutional networks for text classification},
  author={Zhang, Xiang and Zhao, Junbo and LeCun, Yann},
  journal={Advances in Neural Information Processing Systems},
  volume={28},
  year={2015}
}

@article{khosravi2026rank,
  title={Rank confidence sequences: Anytime-valid leaderboards},
  author={Khosravi, Hamed and Huo, Xiaoming},
  journal={arXiv preprint arXiv:2609.32211},
  year={2026}
}

@article{kuang2026anytime,
  title={Anytime-Valid Model Evaluation with Selective Queries: Top-K Identification and Target Qualification},
  author={Kuang, Qi and Xia, Yin},
  journal={arXiv preprint arXiv:2611.37108},
  year={2026}
}

@article{singh2026leaderboard,
  title={The leaderboard illusion},
  author={Singh, Shivalika and Nan, Yiyang and Wang, Alex and Dsouza, Daniel and Kapoor, Sayash and {\"U}st{\"u}n, Ahmet and Koyejo, Sanmi and Deng, Yuntian and Longpre, Shayne and Smith, Noah and others},
  journal={Advances in Neural Information Processing Systems},
  volume={38},
  year={2026}
}

@article{neuhof2026rank,
  title={Rank Intervals for Leaderboards: A Hierarchical Framework for Model Evaluation},
  author={Neuhof, Bitya and Benjamini, Yuval},
  journal={arXiv preprint arXiv:2606.08679},
  year={2026}
}

@article{sargent2026prediction,
  title={Prediction-Powered LLM Ranking with Adaptively Collected Human Feedback},
  author={Sargent, Gabriel and Sun, Will Wei and Zhang, Zhengwu and Liu, Yufeng},
  journal={arXiv preprint arXiv:2611.13186},
  year={2026}
}

@article{huang2026prompt,
  title={Prompt Perturbation for Reliable LLM Evaluation over Comparison Graphs},
  author={Huang, Dong and Sun, Jianbo and Yang, Pengkun},
  journal={arXiv preprint arXiv:2606.17634},
  year={2026}
}

@article{polo2024tinybenchmarks,
  title={tinyBenchmarks: evaluating LLMs with fewer examples},
  author={Polo, Felipe Maia and Weber, Lucas and Choshen, Leshem and Sun, Yuekai and Xu, Gongjun and Yurochkin, Mikhail},
  journal={arXiv preprint arXiv:2402.14992},
  year={2024}
}

@article{bean2026measuring,
  title={Measuring what matters: Construct validity in large language model benchmarks},
  author={Bean, Andrew M and Kearns, Ryan Othniel and Romanou, Angelika and Hafner, Franziska Sofia and Mayne, Harry and Batzner, Jan and Foroutan Eghlidi, Negar and Schmitz, Chris and Korgul, Karolina and Batra, Hunar and others},
  journal={Advances in Neural Information Processing Systems},
  volume={38},
  year={2026}
}

@inproceedings{zhou2026lost,
  title={Lost in benchmarks? rethinking large language model benchmarking with item response theory},
  author={Zhou, Hongli and Huang, Hui and Zhao, Ziqing and Han, Lvyuan and Wang, Huicheng and Chen, Kehai and Yang, Muyun and Bao, Wei and Dong, Jian and Xu, Bing and others},
  booktitle={Proceedings of the AAAI Conference on Artificial Intelligence},
  volume={40},
  number={41},
  pages={35085--35093},
  year={2026}
}

@article{hofmann2025fluid,
  title={Fluid language model benchmarking},
  author={Hofmann, Valentin and Heineman, David and Magnusson, Ian and Lo, Kyle and Dodge, Jesse and Sap, Maarten and Koh, Pang Wei and Wang, Chun and Hajishirzi, Hannaneh and Smith, Noah A},
  journal={arXiv preprint arXiv:2509.11106},
  year={2025}
}

@article{zouhar2025select,
  title={How to Select Datapoints for Efficient Human Evaluation of NLG Models?},
  author={Zouhar, Vil{\'e}m and Cui, Peng and Sachan, Mrinmaya},
  journal={Transactions of the Association for Computational Linguistics},
  volume={13},
  pages={1789--1811},
  year={2025},
  publisher={MIT Press, 255 Main Street, 9th Floor, Cambridge, Massachusetts 02142, USA~…}
}

@article{truong2025reliable,
  title={Reliable and efficient amortized model-based evaluation},
  author={Truong, Sang and Tu, Yuheng and Liang, Percy and Li, Bo and Koyejo, Sanmi},
  journal={arXiv preprint arXiv:2503.13335},
  year={2025}
}

@inproceedings{zouhar2026dynamically,
  title={Dynamically allocating evaluation effort for model ranking},
  author={Zouhar, Vil{\'e}m and Kreutzer, Julia and Lavie, Alon and Kocmi, Tom and Post, Matt and Bojar, Ond{\v{r}}ej and Sachan, Mrinmaya},
  booktitle={Findings of the Association for Computational Linguistics: EMNLP 2026},
  pages={7533--7556},
  year={2026}
}

@article{edgeworth1908probable,
  title={On the probable errors of frequency-constants},
  author={Edgeworth, Francis Ysidro},
  journal={Journal of the Royal Statistical Society},
  volume={71},
  number={2},
  pages={381--397},
  year={1908},
  publisher={JSTOR}
}

@misc{cramer1928composition,
  title={On the composition of elementary errors, Second Paper: Statistical Applications, Skand},
  author={Cram{\'e}r, H},
  year={1928},
  publisher={Akt}
}

@article{esseen1945fourier,
  title={Fourier analysis of distribution functions. A mathematical study of the Laplace-Gaussian law},
  author={Esseen, Carl-Gustav},
  year={1945}
}

@book{bhattacharya2010normal,
  title={Normal approximation and asymptotic expansions},
  author={Bhattacharya, Rabi N and Rao, R Ranga},
  year={2010},
  publisher={SIAM}
}

@book{hall2013bootstrap,
  title={The bootstrap and Edgeworth expansion},
  author={Hall, Peter},
  year={2013},
  publisher={Springer Science \& Business Media}
}

@article{daniels1954saddlepoint,
  title={Saddlepoint approximations in statistics},
  author={Daniels, Henry E},
  journal={The Annals of Mathematical Statistics},
  pages={631--650},
  year={1954},
  publisher={JSTOR}
}

@article{diciccio1991empirical,
  title={Empirical likelihood is Bartlett-correctable},
  author={DiCiccio, Thomas and Hall, Peter and Romano, Joseph},
  journal={the Annals of Statistics},
  pages={1053--1061},
  year={1991},
  publisher={JSTOR}
}

@misc{eval-harness,
  author       = {Gao, Leo and Tow, Jonathan and Abbasi, Baber and Biderman, Stella and Black, Sid and DiPofi, Anthony and Foster, Charles and Golding, Laurence and Hsu, Jeffrey and Le Noac'h, Alain and Li, Haonan and McDonell, Kyle and Muennighoff, Niklas and Ociepa, Chris and Phang, Jason and Reynolds, Laria and Schoelkopf, Hailey and Skowron, Aviya and Sutawika, Lintang and Tang, Eric and Thite, Anish and Wang, Ben and Wang, Kevin and Zou, Andy},
  title        = {The Language Model Evaluation Harness},
  month        = 07,
  year         = 2024,
  publisher    = {Zenodo},
  version      = {v0.4.3},
  doi          = {10.5281/zenodo.12608602},
  url          = {https://zenodo.org/records/12608602}
}

@inproceedings{FlashRAG,
  author       = {Jiajie Jin and
                  Yutao Zhu and
                  Zhicheng Dou and
                  Guanting Dong and
                  Xinyu Yang and
                  Chenghao Zhang and
                  Tong Zhao and
                  Zhao Yang and
                  Ji{-}Rong Wen},
  title        = {FlashRAG: {A} Modular Toolkit for Efficient Retrieval-Augmented Generation Research},
  booktitle    = {Companion Proceedings of the {ACM} on Web Conference},
  pages        = {737--740},
  year         = {2025},
  url          = {https://doi.org/10.1145/3701716.3715313},
  doi          = {10.1145/3701716.3715313}
}
\bibliographystyle{icml2027}

%%%%%%%%%%%%%%%%%%%%%%%%%%%%%%%%%%%%%%%%%%%%%%%%%%%%%%%%%%%%%%%%%%%%%%%%%%%%%%%
%%%%%%%%%%%%%%%%%%%%%%%%%%%%%%%%%%%%%%%%%%%%%%%%%%%%%%%%%%%%%%%%%%%%%%%%%%%%%%%
% APPENDIX
%%%%%%%%%%%%%%%%%%%%%%%%%%%%%%%%%%%%%%%%%%%%%%%%%%%%%%%%%%%%%%%%%%%%%%%%%%%%%%%
%%%%%%%%%%%%%%%%%%%%%%%%%%%%%%%%%%%%%%%%%%%%%%%%%%%%%%%%%%%%%%%%%%%%%%%%%%%%%%%
\newpage
\appendix
\onecolumn

\section{Related Works}
Our work intersects with three areas: certifiable and efficient LLM evaluation, and higher-order asymptotic inference.

\paragraph{Certifiable LLM Evaluation.}
Existing work on LLM evaluation has focused on two questions: which capabilities to measure and how to build benchmarks that probe them \citep{agashe2025llm,bean2026measuring,froger2026gaia2,smith2026evaluating}, and how to query models and score their outputs under a standardized protocol \citep{balkir2026confident,chen2026efficient,tian2026beyond,singh2026leaderboard,zhang2026towards}.
Whatever the benchmark and the protocol, the reported number is the same: a single average score over the test set.
Such an average carries no statement of its own uncertainty, and a recent line of work therefore attaches statistical guarantees to it.
For example, some studies cast the leaderboard as a graph and certify its edges with hypothesis tests \citep{gu2026anytimevalid,huang2026prompt,khosravi2026rank}, while others certify the top-\(k\) models \citep{wang2024confidence,kuang2026anytime,sargent2026prediction}.
Other works instead report confidence intervals for a model's rank \citep{neuhof2026rank}.
Most of these works treat the score of a single run as fixed given the benchmark, and so leave the randomness of model outputs unaccounted for.
Yet that randomness alone can reverse the ranking a single run reports \citep{madaan2024quantifying,gao2026anytime}, so what they certify is a run-specific quantity rather than the expected gain.
A second line therefore accounts for it by repeating the evaluation of the entire benchmark.
Within this line, most methods summarize the repetitions by a standard deviation \citep{miller2024adding,gonzalez2025repetitions,wang2025measuring}, but the resulting intervals rely on first-order normal approximations and their coverage error is not quantified.
BB-EDGE \citep{gao2026anytime} instead tests which of two models is better by anytime-valid inference.
However, it certifies only the direction of a gain and not its size, which is what deployment decisions turn on.

\paragraph{Efficient LLM Evaluation.}
Accounting for run-to-run variation in the way above is expensive: it takes several full runs of a benchmark that already holds thousands of problems \citep{cobbe2021gsm8k,wang2024mmlupro}.
A separate line of work reduces cost in the opposite direction, evaluating on a subset and inferring performance on the full benchmark \citep{hofmann2025fluid,truong2025reliable,zouhar2025select,polo2024tinybenchmarks,zhou2026lost,zouhar2026dynamically}.
For example, CELEUS \citep{zhou2026celeus} constructs a confidence interval for a single model from a small subset of the benchmark.
Because each problem is still scored once, the randomness these methods quantify is over problems rather than over runs, and they target one model at a time.
Our question is different: how to quantify the randomness of model outputs from a small number of problems.
These methods subsample to estimate a score more cheaply, whereas we repeat on a subsample to estimate the variance that a single score hides.
Only the repeats make the within-problem variance identifiable, and it is that variance which calibrates our intervals.

\paragraph{Higher-Order Asymptotic Inference.}
Higher-order asymptotic inference goes back to \citet{edgeworth1908probable} and \citet{cramer1928composition}, who sharpened the central limit theorem by expanding the distribution of a standardized sum in powers of \(n^{-1/2}\) \citep{esseen1945fourier,bhattacharya2010normal}.
Such expansions now underpin small-sample inference throughout statistics, including the accuracy of the bootstrap \citep{hall2013bootstrap}, saddlepoint approximations \citep{daniels1954saddlepoint} and Bartlett corrections for empirical likelihood \citep{diciccio1991empirical}.
A standing assumption in this literature is that the variance is estimated from the same observations as the mean, so that a single expansion absorbs both errors.
Our setting breaks it: the single run observes each problem once, so the within-problem variance is not identified from it, and its precision is set by a separate follow-up budget instead.
The two errors then enter at different orders, which is what our critical value is built to correct.

\section{Proof}
\subsection{Proof of Lemma \ref{lem:edgeworth}}

\begin{lemma}\label{lem:edgeworth}
Fix a comparison $(j,l)$ with $v>0$ and suppress the pair subscripts.
Let $s=\sqrt{Nv}$ and $\rho=\kappa/(6vs)$.
Then, uniformly over benchmarks and $x\in\mathbb R$,
\begin{equation}\label{eq:edgeworth}
  \Prob\!\left(\frac{S-N\theta+J}{s}\le x\right)
  =\Phi(x)+\rho(1-x^2)\phi(x)+O(s^{-2}),
\end{equation}
where $\phi$ is the standard normal density.
\end{lemma}

\begin{proof}
Write $S+N=\sum_{i=1}^N\{Y_{ji}+(1-Y_{li})\}$ as a sum of independent Bernoulli variables with success probabilities $p_1,\ldots,p_{2N}$.
Then
\[
  s^2=\sum_{\ell=1}^{2N}p_\ell(1-p_\ell),
  \qquad
  |N\kappa|
  =\left|\sum_{\ell=1}^{2N}p_\ell(1-p_\ell)(1-2p_\ell)\right|
  \le s^2,
  \qquad
  |\rho|\le\frac{1}{6s}.
\]
It suffices to consider large $s$, since the error is bounded by $1+C/s$ for bounded $s>0$.

Define
\[
  \chi(t)=\E e^{\mathrm i t(S-N\theta)/s},
  \qquad
  \psi(t)=\chi(t)\operatorname{sinc}\!\left(\frac{t}{2s}\right),
  \qquad
  \psi_0(t)=e^{-t^2/2}\{1+\rho(\mathrm i t)^3\},
\]
where $\operatorname{sinc}(u)=\sin(u)/u$ with $\operatorname{sinc}(0)=1$.
For $g_p(u)=\log(1-p+pe^{\mathrm i u})$, take the branch with $g_p(0)=0$.
Uniformly over $p\in[0,1]$ and $|u|\le1/2$,
\[
  g_p''(u)
  =-\frac{p(1-p)e^{\mathrm i u}}{(1-p+pe^{\mathrm i u})^2},
  \qquad
  |1-p+pe^{\mathrm i u}|\ge\cos(1/4),
  \qquad
  |g_p^{(4)}(u)|\le Cp(1-p).
\]
Summing the Taylor expansions gives, for $|t|\le s/2$,
\[
  \log\chi(t)
  =-\frac{t^2}{2}+\rho(\mathrm i t)^3
   +O\!\left(\frac{t^4}{s^4}\sum_{\ell=1}^{2N}p_\ell(1-p_\ell)\right)
  =-\frac{t^2}{2}+\rho(\mathrm i t)^3+O(t^4/s^2).
\]
Expanding the exponential and the sinc factor on $|t|\le s^{1/8}$ gives
\[
  |\psi(t)-\psi_0(t)|
  \le \frac{C}{s^2}e^{-t^2/2}\bigl(t^2+t^4+|t|^6\bigr),
  \qquad
  \int_{|t|\le s^{1/8}}\frac{|\psi(t)-\psi_0(t)|}{|t|}\,\mathrm dt
  =O(s^{-2}).
\]

For the remaining frequencies, use
\[
  |1-p+pe^{\mathrm i u}|^2=1-4p(1-p)\sin^2(u/2),
  \qquad
  |\chi(t)|\le
  \exp\!\left\{-2s^2\sin^2\!\left(\frac{t}{2s}\right)\right\}.
\]
In particular, $|\chi(t)|\le e^{-2t^2/\pi^2}$ for $|t|\le\pi s$, so
\[
  \int_{s^{1/8}<|t|\le\pi s}
    \frac{|\psi(t)-\psi_0(t)|}{|t|}\,\mathrm dt
  =o(s^{-2}).
\]
On the band $B_h=\{2\pi hs+u:|u|\le\pi s\}$, with
$h\in\mathbb Z\setminus\{0\}$, write $t=2\pi hs+u$.
Then
\[
  |\chi(t)|\le e^{-2u^2/\pi^2},
  \qquad
  \left|\operatorname{sinc}\!\left(\frac{t}{2s}\right)\right|
  \le\frac{|u|}{|t|},
  \qquad
  |t|\ge\pi s|h|.
\]
Consequently,
\[
  \int_{B_h}\frac{|\psi(t)|}{|t|}\,\mathrm dt
  \le\frac{1}{\pi^2s^2h^2}
     \int_{\mathbb R}|u|e^{-2u^2/\pi^2}\,\mathrm du
  \le\frac{C}{s^2h^2}.
\]
Summing over $h\ne0$ and using the Gaussian tail of $\psi_0$ gives
\[
  \int_{|t|>\pi s}\frac{|\psi(t)-\psi_0(t)|}{|t|}\,\mathrm dt
  =O(s^{-2}).
\]

The signed distribution function $\Phi(x)+\rho(1-x^2)\phi(x)$ has Fourier transform $\psi_0$ for its associated signed measure.
Fourier inversion therefore gives
\[
  \sup_{x\in\mathbb R}
  \left|
    \Prob\!\left(\frac{S-N\theta+J}{s}\le x\right)
    -\Phi(x)-\rho(1-x^2)\phi(x)
  \right|
  \le\frac{1}{2\pi}\int_{\mathbb R}
       \frac{|\psi(t)-\psi_0(t)|}{|t|}\,\mathrm dt
  =O(s^{-2}).
\]
\end{proof}

\subsection{Proof of Lemma \ref{lem:followup-moments}}

\begin{lemma}\label{lem:followup-moments}
Fix a comparison with $v>0$.
The pairs $(H_t,G_t)$ are i.i.d.\ and independent of $(S,J)$, with $\E H_t=v$ and $\E G_t=\kappa$.
They satisfy
\begin{equation}\label{eq:followup-range}
  0\le H_t\le\tfrac32,\qquad
  |G_t|\le 6H_t,\qquad
  c_rv\le\tau^2\le\tfrac32v,
\end{equation}
where $c_r>0$ depends only on $r$.
Let $e=(\bar H-v)/v$ and $\mathcal E=\{|e|\le1/2\}$.
There is an absolute constant $c_0>0$ such that 
\begin{equation}\label{eq:followup-concentration}
  \Prob(\mathcal E^c)\le 2\exp(-c_0Tv).
\end{equation}
If $Tv\ge1$, then
\begin{equation}\label{eq:followup-relative-moments}
  \E e=0,\qquad
  \E e^2=\frac{\tau^2}{Tv^2},\qquad
  |\E e^3|=O\bigl((Tv)^{-2}\bigr),\qquad
  \E e^{2k}=O\bigl((Tv)^{-k}\bigr)\quad(k=2,3).
\end{equation}
If $Tv\ge2$, then $\widetilde v=\bar H$ on $\mathcal E$.
\end{lemma}

\begin{proof}
Conditional on $I_t=i$, the $r$ differences are i.i.d.\ copies of $D_i$, so
\[
  \E(H_t\mid I_t=i)=\Var(D_i),
  \qquad
  \E(G_t\mid I_t=i)=\E[(D_i-\E D_i)^3].
\]
Averaging over the uniform index gives $\E H_t=v$ and $\E G_t=\kappa$.
Independent index draws and fresh evaluations make $(H_t,G_t)_{t=1}^T$ i.i.d.\ and independent of $(S,J)$.

Since $\widetilde D_t^{(u)}\in\{-1,0,1\}$ and
$|\widetilde D_t^{(u)}-\bar D_t|\le2$,
\[
  0\le H_t
  =\frac{\sum_{u=1}^r(\widetilde D_t^{(u)})^2-r\bar D_t^2}{r-1}
  \le\frac{r}{r-1}\le\frac32,
  \qquad
  |G_t|\le\frac{2r}{r-2}H_t\le6H_t.
\]
Hence, for $k\ge1$,
\[
  \E H_t^k\le(3/2)^{k-1}v,
  \qquad
  \tau^2\le \E H_t^2\le \frac32v.
\]

For the lower variance bound, write $H_t=\frac{1}{r(r-1)}\sum_{u<u'}\bigl(\widetilde D_t^{(u)}-\widetilde D_t^{(u')}\bigr)^2.$
On $\{H_t>0\}$, at least $r-1$ pairs have distinct integer values, so $H_t\ge1/r$.
Therefore
\[
  \tau^2=\E H_t^2-v^2\ge \frac vr-v^2
  \ge\frac{v}{2r}
  \qquad\text{if }v\le\frac{1}{2r}.
\]
Writing $p_{ix}=\Prob(D_i=x)$, we also have
\[
  \Prob(H_t=0\mid I_t=i)
  =\sum_{x\in\{-1,0,1\}}p_{ix}^{\,r}\ge3^{1-r}.
\]
By Cauchy--Schwarz,
\[
  v^2\le \E H_t^2\,\Prob(H_t>0)
  \le (1-3^{1-r})\E H_t^2,
  \qquad
  \tau^2\ge\frac{3^{1-r}}{1-3^{1-r}}v^2.
\]
Together the two lower bounds give $\tau^2\ge c_r v$.

Let $X_t=H_t-v$, so $e=(Tv)^{-1}\sum_{t=1}^T X_t$.
Since $|X_t|\le3/2$ and $\E X_t^2=\tau^2\le3v/2$, Bernstein's inequality gives
\[
  \Prob(\mathcal E^c)
  =\Prob\!\left(\left|\sum_{t=1}^T X_t\right|>\frac{Tv}{2}\right)
  \le 2\exp(-cTv).
\]
On $\mathcal E$, $\bar H\ge v/2\ge T^{-1}$ whenever $Tv\ge2$, so $\widetilde v=\bar H$.

For every fixed integer $\ell\ge2$, $\E|X_t|^\ell=O_\ell(v)$ by the bounds on $H_t$.
Independence and $\E X_t=0$ give
\[
  \E e=0,\qquad
  \E e^2=\frac{\tau^2}{Tv^2},\qquad
  |\E e^3|=\frac{|\E X_1^3|}{T^2v^3}
  =O\bigl((Tv)^{-2}\bigr).
\]
In the expansion of $\E e^{2k}$, each contributing index appears at least twice, so for $k=2,3$ and $Tv\ge1$,
\[
  \E e^{2k}
  \le \frac{C_k}{(Tv)^{2k}}\bigl\{Tv+\dots+(Tv)^k\bigr\}
  =O\bigl((Tv)^{-k}\bigr),
\]
since a term with $\ell\le k$ distinct indices contributes at most a constant times $(Tv)^\ell$.
\end{proof}

\subsection{Proof of Lemma \ref{lem:pairwise-coverage}}

\begin{lemma}\label{lem:pairwise-coverage}
Fix a comparison with $v>0$ and a per-direction level $\alpha_0\in(0,1/2)$.
Let $z=\Phi^{-1}(1-\alpha_0)$ and define $s=\sqrt{Nv},$ $\rho=\frac{\kappa}{6vs},$ $h(x)=(1-x^2)\phi(x),$ $\beta_z=\frac{z(1+z^2)}{8},$ $B=\frac{\beta_z\tau^2}{Tv^2}.$
For $a,b\in\{0,1\}$, let $L_{a,b}$ be the bound in \eqref{eq:L} with critical value $c_{a,b} =z-a\frac{(1-z^2)\bar G}{6\sqrt N\,\widetilde v^{3/2}} +b\frac{\beta_z\widehat{\tau^2}}{T\widetilde v^2},$ so that $L_{0,0}=L^{\mathrm{norm}}$, $L_{1,0}=L^{\mathrm{skew}}$, and $L_{1,1}=L$.
Then, uniformly over benchmarks with $v>0$,
\begin{equation}\label{eq:pairwise-coverage-expansion}
  \Prob(L_{a,b}\le\theta) =1-\alpha_0+(1-a)\rho h(z)-(1-b)B\phi(z)  +O_{\alpha_0,r}\bigl((Nv)^{-1}+(Tv)^{-2}\bigr).
\end{equation}
\end{lemma}

\begin{proof}
Write $w=Tv$, $R=\widetilde v/v$, and $\mathcal E=\{|\bar H/v-1|\le1/2\}$.
Since $|\rho|\le 1/(6s)$ and $B=O_{\alpha_0}(w^{-1})$, it suffices to consider sufficiently large $s$ and $w$ after enlarging the remainder constant for the bounded cases.
By independence of the primary and follow-up stages, Lemma~\ref{lem:edgeworth} gives
\begin{equation}\label{eq:coverage-conditional}
  \Prob(L_{a,b}\le\theta)
  =\E\bigl[\Phi(c_{a,b}\sqrt R)+\rho h(c_{a,b}\sqrt R)\bigr]
   +O(s^{-2}).
\end{equation}

We first expand $\E\Phi(z\sqrt R)$ to isolate the effect of estimating $v$.
On $\mathcal E$, write $R=1+e$ with $e=(\bar H-v)/v$.
For $f(e)=\Phi(z\sqrt{1+e})$,
\[
  f(0)=\Phi(z),\qquad
  f''(0)=-\frac{z(1+z^2)}4\phi(z).
\]
By Lemma~\ref{lem:followup-moments} and Cauchy--Schwarz, restricting the moments of $e$ through order three to $\mathcal E$ changes them by $O(w^{-2})$.
A third-order Taylor expansion on $\mathcal E$ therefore gives
\begin{align}
  \E\Phi(z\sqrt R)
  &=\Phi(z)+\frac12 f''(0)\E e^2
    +O\bigl(|\E e^3|+\E e^4+w^{-2}\bigr) \notag\\
  &=\Phi(z)-B\phi(z)+O(w^{-2}).
  \label{eq:coverage-random-scale}
\end{align}

To evaluate the critical value corrections, define
\[
 \Lambda=\left(\frac{\bar H}{v},\frac{\overline{H^2}}{v},\frac{\bar G}{v}\right),
  \qquad
  \lambda_0=\E\Lambda=\left(1,\frac{\E H_1^2}{v},\frac{\kappa}{v}\right),
  \qquad
  \overline{H^2}=\frac1T\sum_{t=1}^T H_t^2.
\]
The bounds in \eqref{eq:followup-range} imply $\E\|\Lambda-\lambda_0\|^2=O(w^{-1})$.
On $\mathcal E$, both $\Lambda$ and $\lambda_0$ lie in a fixed box with first coordinate in $[1/2,3/2]$.
For any bounded function $g$ with uniformly bounded first and second derivatives on this box, Taylor expansion about $\lambda_0$ gives
\begin{equation}\label{eq:coverage-smooth-average}
  \E\bigl[g(\Lambda)\mathbf 1_{\mathcal E}\bigr] =g(\lambda_0)+O(w^{-1}).
\end{equation}
The unrestricted linear term has mean zero, its contribution on $\mathcal E^c$ is exponentially small by Cauchy--Schwarz, and the quadratic remainder has expectation $O(w^{-1})$.

On $\mathcal E$, the shift $\delta=(c_{a,b}-z)\sqrt R$ equals
\[
  \delta
  =-a\frac{1-z^2}{6s}\frac{\Lambda_3}{\Lambda_1}
   +b\frac{\beta_z}{w}\frac{T}{T-1}
      \frac{\Lambda_2-v\Lambda_1^2}{\Lambda_1^{3/2}}
  =O(s^{-1}+w^{-1}).
\]
Expanding $\Phi(z\sqrt R+\delta)$ to first order in $\delta$ and applying \eqref{eq:coverage-smooth-average} to the linear term gives
\begin{equation}\label{eq:coverage-critical-shift}
  \E\Phi(c_{a,b}\sqrt R)
  =\E\Phi(z\sqrt R)-a\rho h(z)+bB\phi(z)
    +O\bigl(s^{-2}+w^{-2}+(sw)^{-1}\bigr).
\end{equation}
The quadratic remainder is $O((s^{-1}+w^{-1})^2)$, and replacing $T/(T-1)$ by one contributes $O(w^{-2})$ because $v$ is bounded.
The contribution from $\mathcal E^c$ is exponentially small by boundedness of $\Phi$ and \eqref{eq:followup-concentration}.

Similarly, boundedness of $h$ and $h'$ and \eqref{eq:coverage-smooth-average} with $g(\Lambda)=h(z\sqrt{\Lambda_1})$ give
\[
  \rho\,\E h(c_{a,b}\sqrt R)
  =\rho h(z)+O\bigl(s^{-2}+(sw)^{-1}\bigr).
\]
Substituting this identity and \eqref{eq:coverage-random-scale}--\eqref{eq:coverage-critical-shift} into \eqref{eq:coverage-conditional}, and using $2/(sw)\le s^{-2}+w^{-2}$, proves \eqref{eq:pairwise-coverage-expansion}.
\end{proof}

\subsection{Proof of Proposition~\ref{prop:uncorrected}}

\begin{proposition}\label{prop:uncorrected}
Let $L^{\mathrm{norm}}$ use $c=z$ in \eqref{eq:L}, and let $L^{\mathrm{skew}}$ omit only the variance-estimation term of \eqref{eq:critical}.
Write $\mathcal R=O_{\alpha_0,r}\bigl((Nv)^{-1}+(Tv)^{-2}\bigr)$.
Then
\begin{align}
 \Prob(L^{\mathrm{norm}}\le\theta)&=1-\alpha_0+\frac{\kappa(1-z^2)\phi(z)}{6v\sqrt{Nv}}-\frac{z(1+z^2)\phi(z)}{8T}\frac{\tau^2}{v^2}+\mathcal R,\nonumber\\
 \Prob(L^{\mathrm{skew}}\le\theta)&=1-\alpha_0-\frac{z(1+z^2)\phi(z)}{8T}\frac{\tau^2}{v^2}+\mathcal R.\nonumber
\end{align}
Moreover $\tau^2\asymp_r v$ by \eqref{eq:followup-range}, so if $Tv\to\infty$ and $T=o(N)$ the undercoverage of $L^{\mathrm{skew}}$ is of order exactly $(Tv)^{-1}$.
\end{proposition}

\begin{proof}
The stated expansions follow from \eqref{eq:pairwise-coverage-expansion} with $(a,b)=(0,0)$ for $L^{\mathrm{norm}}$ and $(a,b)=(1,0)$ for $L^{\mathrm{skew}}$.
Lemma~\ref{lem:followup-moments} gives $\tau^2\asymp_r v$, so $B\phi(z)\asymp_{\alpha_0,r}(Tv)^{-1}$.
If $Tv\to\infty$ and $T=o(N)$, then
\[
  (Nv)^{-1}+(Tv)^{-2}
  =(Tv)^{-1}\!\left\{\frac{T}{N}+\frac{1}{Tv}\right\}
  =o\bigl((Tv)^{-1}\bigr).
\]
Thus the undercoverage of $L^{\mathrm{skew}}$ is of order $(Tv)^{-1}$.
\end{proof}

\subsection{Proof of Theorem~\ref{thm:coverage}}

\begin{proof}
Set $(a,b)=(1,1)$ and $\alpha_0=\alpha/|\mathcal K|$ in Lemma~\ref{lem:pairwise-coverage}.
By the union bound,
\begin{align*}
  \Prob\bigl(\exists (j,l)\in\mathcal K:L_{jl}>\theta_{jl}\bigr)
  &\le \sum_{(j,l)\in\mathcal K}\Prob(L_{jl}>\theta_{jl})\\
  &\le |\mathcal K|\alpha_0+\Delta(\alpha_0)
   =\alpha+\Delta(\alpha_0).
\end{align*}
Taking complements gives the result.
\end{proof}

\subsection{Proof of Corollary~\ref{cor:two-sided}}
\begin{proof}
Set $\alpha_0=\alpha/(2|\mathcal K|)$.
For each $(j,l)\in\mathcal K$, the interval fails to cover if either $L_{jl}>\theta_{jl}$ or $L_{lj}>\theta_{lj}$, since $\theta_{lj}=-\theta_{jl}$.
The reversed bound uses $-J$, which has the same distribution and independence properties as $J$, and $v_{lj}=v_{jl}$.
Applying Lemma~\ref{lem:pairwise-coverage} with $(a,b)=(1,1)$ in each direction and summing by the union bound gives a total noncoverage probability of at most
\[
  2|\mathcal K|\alpha_0+2\Delta(\alpha_0)
  =\alpha+2\Delta(\alpha_0).
\]
Taking complements completes the proof.
\end{proof}

\subsection{Proof of Proposition~\ref{prop:shortfall}}
\begin{proof}
Since $(S+J)/N$ is unbiased for $\theta$, \eqref{eq:L} and \eqref{eq:critical} give
\[
  \theta-\E L
  =z\,\E\sqrt{\frac{\widetilde v}{N}}
   -\frac{1-z^2}{6N}\E\!\left[\frac{\bar G}{\widetilde v}\right]
   +\frac{z(1+z^2)}{8T\sqrt N}
      \E\!\left[\frac{\widehat{\tau^2}}{\widetilde v^{3/2}}\right].
\]
Using $|\sqrt{x}-1|\le|x-1|$ for $x\ge0$ and
$0\le\widetilde v-\bar H\le T^{-1}$, we have
\begin{align*}
  \left|\E\sqrt{\frac{\widetilde v}{v}}-1\right|
  &\le \E\left|\frac{\widetilde v}{v}-1\right|\\
  &\le \sqrt{\frac{\tau^2}{Tv^2}}+\frac{1}{Tv}
   =O\bigl((Tv)^{-1/2}\bigr),
\end{align*}
where the last step uses $\tau^2\le3v/2$ and $Tv\ge1$.

By \eqref{eq:followup-range}, $|\bar G|\le6\bar H$, and
\[
  \widehat{\tau^2}
  =\frac{T}{T-1}\bigl(\overline{H^2}-\bar H^2\bigr)
  \le 3\bar H.
\]
Together with $\widetilde v\ge\bar H$ and $\widetilde v\ge T^{-1}$, these bounds give
\[
  \E\left|\frac{\bar G}{\widetilde v}\right|\le6,
  \qquad
  \E\left[\frac{\widehat{\tau^2}}{\widetilde v^{3/2}}\right]
  \le 3\sqrt T.
\]
Thus the skewness and variance corrections contribute
$O_{\alpha_0}(N^{-1})$ and $O_{\alpha_0}((TN)^{-1/2})$, respectively.
Dividing by the oracle margin $z\sqrt{v/N}$ gives
\[
  \frac{\theta-\E L}{z\sqrt{v/N}}
  =1+O_{\alpha_0,r}\bigl((Nv)^{-1/2}+(Tv)^{-1/2}\bigr).
\]
For the radius, write
\[
  \frac{\widehat R_{\mathrm{HOCI}}}{R_*}-1
  =\Bigl(\sqrt{\frac{\widetilde v}{v}}-1\Bigr)
   +\frac{(c-z)\sqrt{\widetilde v/N}}{z\sqrt{v/N}}.
\]
The three bounds above control the expected absolute value of each term, since $\widehat{\tau^2}\ge0$, which gives the second claim.
\end{proof}

\subsection{Proof of Theorem~\ref{thm:oracle}}
\begin{proof}
Since $R_*=z\sqrt{v/N}$, an estimate $\widehat v\ge0$ of $v$ gives $\widehat R=z\sqrt{\widehat v/N}$ with
\[
  \left|\frac{\widehat R}{R_*}-1\right|
  =\left|\sqrt{\frac{\widehat v}{v}}-1\right|
  \le\left|\frac{\widehat v}{v}-1\right| .
\]

We first prove the upper bound.
If $mu<1$, take $\widehat v=0$, so that $|\widehat v/v-1|=1$.
If $mu\ge1$, then $m\ge1/u\ge16$ and
\[
T_0=\Bigl\lfloor\frac m4\Bigr\rfloor\ge\frac m4-1\ge\frac m8 .
\]
Draw $I_1,\dots,I_{T_0}$ independently and uniformly from $\{1,\dots,N\}$, evaluate both models twice on each $I_t$ to obtain paired differences $D_t,D_t'$, and set
\[
  H_t'=\tfrac12\bigl(D_t-D_t'\bigr)^2\in\{0,\tfrac12,2\},
  \qquad
  \widehat v=\bar H'=\frac1{T_0}\sum_{t=1}^{T_0} H_t' .
\]
The cost is $4T_0\le m$ evaluations.
As in Lemma~\ref{lem:followup-moments},
\[
  \E H_t'=v,
  \qquad
  \Var(H_t')\le\E H_t'^2\le2\,\E H_t'=2v .
\]
By Cauchy--Schwarz and $v\ge u/2$,
\[
  \E\left|\frac{\bar H'}{v}-1\right|
  \le\frac{\sqrt{\Var(\bar H')}}{v}
  \le\sqrt{\frac{2}{T_0v}}
  \le\sqrt{\frac{32}{mu}} .
\]

We now turn to the lower bound.
For $p\in(0,1/8]$, let $\Pi_p$ be the prior on benchmarks with
\[
  b_{li}=0,
  \qquad
  b_{ji}\overset{\text{i.i.d.}}{\sim}\tfrac12\delta_p+\tfrac12\delta_{1-p},
  \qquad i=1,\dots,N,
\]
and let $\Prob_p$ and $\E_p$ refer to the law of the complete transcript when the benchmark is drawn from $\Pi_p$.
Every benchmark in the support of $\Pi_p$ has
\[
  v=\frac1N\sum_{i=1}^N b_{ji}(1-b_{ji})=p(1-p).
\]
Fix $\gamma\in(0,1]$ and put $u'=u(1+\gamma)$, so that $u\le u'\le2u\le1/8$.
For $p\in\{u,u'\}$,
\[
  \frac u2\le\frac78\,u\le p(1-p)\le p\le2u,
\]
so both priors are supported on $\mathcal B_N(u)$.

We first compute the conditional law of a single extra evaluation.
Outcomes of $f_l$ are identically zero under both priors.
For $f_j$ on problem $i$, suppose $k_1$ correct and $k_0$ incorrect outcomes have been observed, and let $k=|k_1-k_0|$.
With $\omega_p=p/(1-p)$,
\[
  \frac{\Prob_p(b_{ji}=p\mid\text{history})}{\Prob_p(b_{ji}=1-p\mid\text{history})}
  =\frac{p^{k_1}(1-p)^{k_0}}{(1-p)^{k_1}p^{k_0}}
  =\omega_p^{\,k_1-k_0} .
\]
Hence the next outcome differs from the majority outcome with probability
\[
  \eta_p(k)
  =p\cdot\frac{1}{1+\omega_p^k}+(1-p)\cdot\frac{\omega_p^k}{1+\omega_p^k}
  =p+(1-2p)\frac{\omega_p^k}{1+\omega_p^k},
\]
and $\eta_p(0)=1/2$ for every $p$.
In particular the single-run outcomes of $f_j$ are i.i.d.\ $\operatorname{Bernoulli}(1/2)$ under both priors.
For $k\ge1$ and $p\le1/8$ we have $\omega_p\le1/7$, so
\[
  p\le\eta_p(k)\le p+(1-2p)\,\omega_p\le2p,
\]
and, since $\partial_p\omega_p=(1-p)^{-2}$ and $k\omega_p^{k-1}\le1$,
\[
  0\le\partial_p\eta_p(k)
  =\frac{1-\omega_p^k}{1+\omega_p^k}
   +\frac{1-2p}{(1-p)^2}\cdot\frac{k\omega_p^{k-1}}{(1+\omega_p^k)^2}
  \le2 .
\]

We next bound the relative entropy between the two transcript laws.
For $k\ge1$, the mean value theorem on $[u,u']$ gives
\[
  |\eta_u(k)-\eta_{u'}(k)|\le2(u'-u)=2u\gamma,
  \qquad
  \eta_{u'}(k)\{1-\eta_{u'}(k)\}\ge u'(1-2u')\ge\tfrac34u .
\]
Bounding the relative entropy of two Bernoulli laws by their chi-square divergence,
\[
  \mathrm{KL}\bigl(\operatorname{Bernoulli}(\eta_u(k))\,\big\|\,\operatorname{Bernoulli}(\eta_{u'}(k))\bigr)
  \le\frac{|\eta_u(k)-\eta_{u'}(k)|^2}{\eta_{u'}(k)\{1-\eta_{u'}(k)\}}
  \le\frac{4u^2\gamma^2}{3u/4}
  =\frac{16}{3}\,u\gamma^2 .
\]
Evaluations of $f_l$ and evaluations with $k=0$ contribute zero, and given the history the allocation and stopping decisions have the same conditional law under both priors.
Let $\nu$ be the number of extra evaluations, so that $\E_u\nu\le m$ because $\Pi_u$ is supported on $\mathcal B_N(u)$.
By the chain rule,
\[
  \mathrm{KL}\bigl(\Prob_u\,\big\|\,\Prob_{u'}\bigr)
  \le\frac{16}{3}\,u\gamma^2\,\E_u\nu
  \le\frac{16}{3}\,mu\gamma^2 .
\]
For a random $\nu$, apply the chain rule to the transcript stopped at $\min(\nu,\bar\nu)$ and let $\bar\nu\to\infty$.
Now take
\[
  \gamma=\tfrac18\min\bigl\{1,(mu)^{-1/2}\bigr\},
  \qquad\text{so that}\qquad
  mu\gamma^2\le\tfrac1{64} .
\]
Pinsker's inequality gives
\[
  \mathrm{TV}\bigl(\Prob_u,\Prob_{u'}\bigr)
  \le\sqrt{\tfrac12\,\mathrm{KL}\bigl(\Prob_u\,\big\|\,\Prob_{u'}\bigr)}
  \le\sqrt{\tfrac83\,mu\gamma^2}
  <\tfrac13 .
\]

It remains to show that the two priors are well separated.
Write $v_0=u(1-u)$ and $v_1=u'(1-u')$.
Since $u+u'\le3u\le3/16$ and $v_0\le u$,
\[
  v_1-v_0=(u'-u)(1-u-u')\ge\tfrac{13}{16}\,u\gamma,
  \qquad
  \frac{v_1}{v_0}\ge1+\tfrac{13}{16}\gamma .
\]
Moreover $v_1/v_0\le2u/(7u/8)<4$, so
\[
  \sqrt{\frac{v_1}{v_0}}-1
  =\frac{v_1/v_0-1}{1+\sqrt{v_1/v_0}}
  \ge\frac{13\gamma}{48}
  \ge\frac\gamma4 .
\]
Given any estimator $\widehat R$, put $\widehat w=\widehat R\sqrt N/z$ and
\[
  A_0=\Bigl\{\Bigl|\frac{\widehat w}{\sqrt{v_0}}-1\Bigr|<\frac{\gamma}{10}\Bigr\},
  \qquad
  A_1=\Bigl\{\Bigl|\frac{\widehat w}{\sqrt{v_1}}-1\Bigr|<\frac{\gamma}{10}\Bigr\}.
\]
On $A_1$,
\[
  \widehat w>\sqrt{v_1}\Bigl(1-\frac\gamma{10}\Bigr)
  \ge\sqrt{v_0}\Bigl(1+\frac\gamma4\Bigr)\Bigl(1-\frac\gamma{10}\Bigr)
  \ge\sqrt{v_0}\Bigl(1+\frac\gamma8\Bigr),
\]
so $A_0\cap A_1=\emptyset$ and
\[
  \Prob_u(A_0^c)+\Prob_{u'}(A_1^c)
  \ge1-\mathrm{TV}\bigl(\Prob_u,\Prob_{u'}\bigr)
  >\tfrac23 .
\]
Hence $\Prob_u(A_0^c)\ge1/3$ or $\Prob_{u'}(A_1^c)\ge1/3$.
Under $\Pi_p$ the oracle radius $R_*=z\sqrt{p(1-p)/N}$ is the same for every benchmark in the support, so for the corresponding $p\in\{u,u'\}$,
\[
  \sup_{\mathcal B_N(u)}\E\left|\frac{\widehat R}{R_*}-1\right|
  \ge\E_p\left|\frac{\widehat R}{R_*}-1\right|
  \ge\frac{\gamma}{10}\cdot\frac13
  =\frac{1}{240}\min\bigl\{1,(mu)^{-1/2}\bigr\}.
\]
The same argument with $\widehat v/v_0$ and $\widehat v/v_1$ in place of $\widehat w/\sqrt{v_0}$ and $\widehat w/\sqrt{v_1}$ gives the lower bound for estimates of $v$.
\end{proof}

\subsection{Proof of Theorem~\ref{thm:count}}
\begin{proof}
Let $n=N+rT$ and $d=2n$.
For the pooled-count design, each model is evaluated once on every problem, and each of its remaining evaluations uses an independently and uniformly sampled problem.
After averaging over these additional indices, $X$ is a sum of $d$ independent Bernoulli variables with $\E X=dq$, so $2X/d-1$ is unbiased for $\theta$.

Let $\mathrm{cp}_{d,\alpha_0}(x)$ denote the one-sided Clopper--Pearson lower endpoint at count $x$, with $\mathrm{cp}_{d,\alpha_0}(0)=0$.
For $x\ge1$, it satisfies
\[
  \Prob\bigl(\operatorname{Bin}(d,\mathrm{cp}_{d,\alpha_0}(x))\ge x\bigr)=\alpha_0.
\]
At the levels considered here, the endpoint $\ell_{d,\alpha_0}$ of
\citet{mattner2014confidence} agrees with $\mathrm{cp}_{d,\alpha_0}$ for $x\ge2$.
Writing $p_x=x/d$, the binomial normal approximation gives, uniformly for $p_x$ in a compact subinterval of $(0,1)$,
\[
  \Prob\!\left(\operatorname{Bin}\!\left(d,p_x-\frac{t}{\sqrt d}\right)\ge x\right)
  =1-\Phi\!\left(\frac{t}{\sqrt{p_x(1-p_x)}}\right)+O(d^{-1/2})
\]
for bounded $t$.
Inverting this approximation yields
\begin{equation}\label{eq:pooled-endpoint-expansion}
  p_x-\mathrm{cp}_{d,\alpha_0}(x)
  =\frac{z}{\sqrt d}\sqrt{p_x(1-p_x)}+o(d^{-1/2})
\end{equation}
uniformly on that subinterval.

Since $q\in[\epsilon,1-\epsilon]$, Hoeffding's inequality gives
\[
  \Prob\!\left(\frac Xd\notin[\epsilon/2,1-\epsilon/2]\right)
  \le 2e^{-c_\epsilon d}.
\]
Also, $X/d-q\to0$ in probability, so
$\E\sqrt{(X/d)(1-X/d)}=\sqrt{q(1-q)}+o(1)$.
The endpoints are bounded, so the contribution from outside the compact interval is exponentially small.
Taking expectations in \eqref{eq:pooled-endpoint-expansion} gives
\[
  \theta-\E L_{\mathrm{pool}}
  =2\E\!\left[\frac Xd-\ell_{d,\alpha_0}(X)\right]
  =(1+o(1))\,2z\sqrt{\frac{q(1-q)}{d}}
  =(1+o(1))\,z\sqrt{\frac{2q(1-q)}{N}},
\]
where the last equality uses $rT=o(N)$.
Proposition~\ref{prop:shortfall} gives
$\theta-\E L=(1+o(1))z\sqrt{v/N}$, which proves the ratio.

Now let $A(X)$ be any deterministic nondecreasing lower endpoint based on $X$ with uniform coverage at least $1-\alpha_0$.
In the homogeneous submodel $b_{ji}=p$ and $b_{li}=1-p$ for every $i$, we have $X\sim\operatorname{Bin}(d,p)$ and $\theta=2p-1$.
If $A(x)>2\mathrm{cp}_{d,\alpha_0}(x)-1$ for some $x\ge1$, choose $p>\mathrm{cp}_{d,\alpha_0}(x)$ such that $2p-1<A(x)$.
Monotonicity then gives
\[
  \Prob_p(A(X)>2p-1)\ge\Prob_p(X\ge x)>\alpha_0,
\]
contradicting uniform coverage.
At $x=0$, the submodel $p=0$ requires $A(0)\le-1$.
Consequently, $A(x)\le 2\mathrm{cp}_{d,\alpha_0}(x)-1$ for every $x$.
By \eqref{eq:pooled-endpoint-expansion}, the latter endpoint has the same leading expected shortfall as $L_{\mathrm{pool}}$, so
\[
  \theta-\E A(X)
  \ge (1+o(1))\,z\sqrt{\frac{2q(1-q)}{N}}.
\]
If $v\to0$, this lower bound is of larger order than $z\sqrt{v/N}$.
\end{proof}

\subsection{Proof of Corollary~\ref{cor:width}}
\begin{proof}
For a fixed pair $(j,l)$, $\theta_{lj}=-\theta_{jl}$ gives
\[
  \E[-L_{lj}-L_{jl}]
  =(\theta_{jl}-\E L_{jl})+(\theta_{lj}-\E L_{lj}),
\]
and the same identity holds for the pooled-count endpoints.
Reversing the comparison leaves $v$ unchanged and replaces $q$ by $1-q$.
Applying the two shortfall expansions in the proof of Theorem~\ref{thm:count} at $\alpha_0=\alpha/(2|\mathcal K|)$ gives
\[
  \E[-L_{lj}-L_{jl}]
  =(1+o(1))\,2z\sqrt{\frac vN},
  \qquad
  \E[-L_{\mathrm{pool},lj}-L_{\mathrm{pool},jl}]
  =(1+o(1))\,2z\sqrt{\frac{2q(1-q)}N}.
\]
Taking the ratio proves the result.
\end{proof}

\section{Additional Experimental Details}

\subsection{Algorithm}
\begin{algorithm}[htbp]
\caption{HOCI for One-Sided Confidence Intervals}
\label{alg:hoci-one}
\begin{algorithmic}[1]
\REQUIRE Benchmark $\mathcal B$ of size $N$;
models $f_1,\ldots,f_M$;
evaluation protocol $\mathcal P$;
comparison set $\mathcal K$;
error level $\alpha$;
follow-up size $T$;
repetitions $r\ge3$.
\STATE Set $\alpha_0=\alpha/|\mathcal K|$ and
$z=\Phi^{-1}(1-\alpha_0)$.
\STATE Draw $I_1,\ldots,I_T$ independently and uniformly
with replacement from $\{1,\ldots,N\}$.
\STATE Evaluate each model once on every problem to obtain
$Y_{ji}$.
\FOR{$t=1,\ldots,T$}
    \STATE Evaluate each model $r$ additional times on
    problem $I_t$ to obtain $\widetilde Y_{jt}^{(u)}$,
    $u=1,\ldots,r$.
\ENDFOR
\FOR{each $(j,l)\in\mathcal K$}
    \STATE Compute $D_i=Y_{ji}-Y_{li}$ and
    $S=\sum_{i=1}^N D_i$.
    \STATE Form paired differences
    $\widetilde D_t^{(u)}
    =\widetilde Y_{jt}^{(u)}-\widetilde Y_{lt}^{(u)}$.
    \STATE Compute $H_t$ and $G_t$ by
    \eqref{eq:H} and \eqref{eq:G}.
    \STATE Compute $\bar H$, $\bar G$,
    $\widetilde v$, and $\widehat{\tau^2}$
    by \eqref{eq:vtilde} and the preceding definitions.
    \STATE Draw $J\sim\mathrm{Unif}[-1/2,1/2]$
    independently.
    \STATE Compute the corrected critical value $c$
    by \eqref{eq:critical}.
    \STATE Compute
    $L_{jl}=(S+J)/N-c\sqrt{\widetilde v/N}$.
\ENDFOR
\ENSURE Simultaneous lower confidence bounds
$\{L_{jl}\}_{(j,l)\in\mathcal K}$.
\end{algorithmic}
\end{algorithm}

\begin{algorithm}[htbp]
\caption{HOCI for Two-Sided Confidence Intervals}
\label{alg:hoci-two}
\begin{algorithmic}[1]
\REQUIRE Same inputs as Algorithm~\ref{alg:hoci-one}.
\STATE Define
$\mathcal K^{\pm}
=\mathcal K\cup\{(l,j):(j,l)\in\mathcal K\}$.
\STATE Apply Algorithm~\ref{alg:hoci-one} to
$\mathcal K^{\pm}$ with error level
$\alpha'=\alpha|\mathcal K^{\pm}|/(2|\mathcal K|)$,
setting $J_{lj}=-J_{jl}$.
\FOR{each $(j,l)\in\mathcal K$}
    \STATE Set $U_{jl}=-L_{lj}$.
\ENDFOR
\ENSURE Simultaneous two-sided confidence intervals
$\{[L_{jl},U_{jl}]\}_{(j,l)\in\mathcal K}$.
\end{algorithmic}
\end{algorithm}

\subsection{Baselines}
\label{app:baselines}

All baselines are run at the matched budget of \(n=N+rT\) evaluations per model: one evaluation of every problem, with the remaining \(rT\) evaluations on problems drawn uniformly with replacement.
Each is applied to every pair in \(\mathcal K\) at the same per-bound level \(\alpha_0\) as HOCI.
We write \(\ell_{d,\gamma}\) for the optimal monotone lower endpoint of \citet{mattner2014confidence} and \citet{bancal2022simple}, which coincides with the Clopper--Pearson lower endpoint for \(x\ge2\) and equals \(\gamma/d\) at \(x=1\) and \(0\) at \(x=0\).

\paragraph{Pooled.}
Let \(X\) count the correct outcomes of \(f_j\) together with the incorrect outcomes of \(f_l\), a sum of \(2n\) independent Bernoulli variables.
Pooled reports \(L_{\mathrm{pool}}=2\ell_{2n,\alpha_0}(X)-1\).

\paragraph{Armwise.}
Let \(X_j\) and \(X_l\) be the correct outcomes of \(f_j\) and the incorrect outcomes of \(f_l\), each out of \(n\).
Armwise reports \(\ell_{n,\alpha_0/2}(X_j)+\ell_{n,\alpha_0/2}(X_l)-1\), the two directions combined by Bonferroni's inequality.

\paragraph{VarAdapt.}
For each follow-up draw \(t\), let \(Q_t\in\{0,1,2\}\) be the number of the two models whose first three repeats on problem \(I_t\) are not all equal, so that \(\E Q_t=3v\) and \(\E Q_t=\Prob(Q_t\ge1)+\Prob(Q_t=2)\).
Clopper--Pearson intervals at level \(\eta/4\) for each of the two probabilities give an interval \([v_L,v_U]\) for \(v\) with error at most \(\eta=0.2\alpha_0\).
VarAdapt subtracts from \(S\) the smaller of a Bennett cutoff \(\xi\) solving \(Nv_U\,h_{\mathrm B}(\xi/Nv_U)=\log\{1/(\alpha_0-\eta)\}\) with \(h_{\mathrm B}(x)=(1+x)\log(1+x)-x\), and a Berry--Esseen-corrected normal cutoff \(\sqrt{Nv_U}\,\Phi^{-1}(1-\beta)\) with \(\beta=\alpha_0-\eta-0.56(Nv_L)^{-1/2}\), the latter used only when \(\beta>0\).
The bound is vacuous if the interval for \(v\) is empty.

\subsection{Implementation Details for Synthetic Studies}

\begin{table}[htbp]
\centering
\small
\caption{Simulation settings. All settings use \(N=5000\) problems, split equally between the levels, and a follow-up sample of \(T=\lceil\sqrt N\rceil=71\) problems. \((\underline b_g,\overline b_g)\) are the success probabilities of the weakest and strongest models at level \(g\).}
\label{tab:settings}
\begin{tabular}{cccc}
\toprule
Setting & Benchmark & Level 1 \((\underline b_1,\overline b_1)\) & Level 2 \((\underline b_2,\overline b_2)\)\\
\midrule
1 & Homogeneous & \((0.03,\,0.20)\) & \textemdash\\
2 & Dense heterogeneous & \((0.03,\,0.20)\) & \((0.15,\,0.65)\)\\
3 & Rare passes & \((0.003,\,0.02)\) & \((0.015,\,0.065)\)\\
4 & Nearly deterministic & \((1/256,\,2/256)\) & \((1-2/256,\,1-1/256)\)\\
\bottomrule
\end{tabular}
\end{table}

\begin{figure*}[htbp]
\centering
\includegraphics[width=0.7\textwidth]{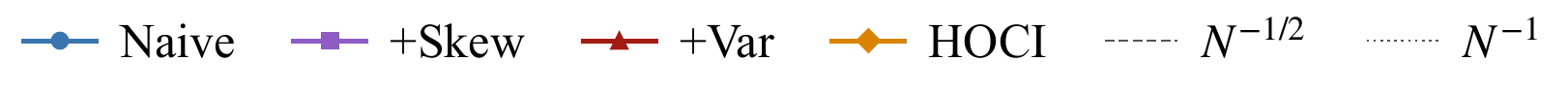}\\[4pt]
\begin{subfigure}[t]{0.24\textwidth}
    \includegraphics[width=\linewidth]{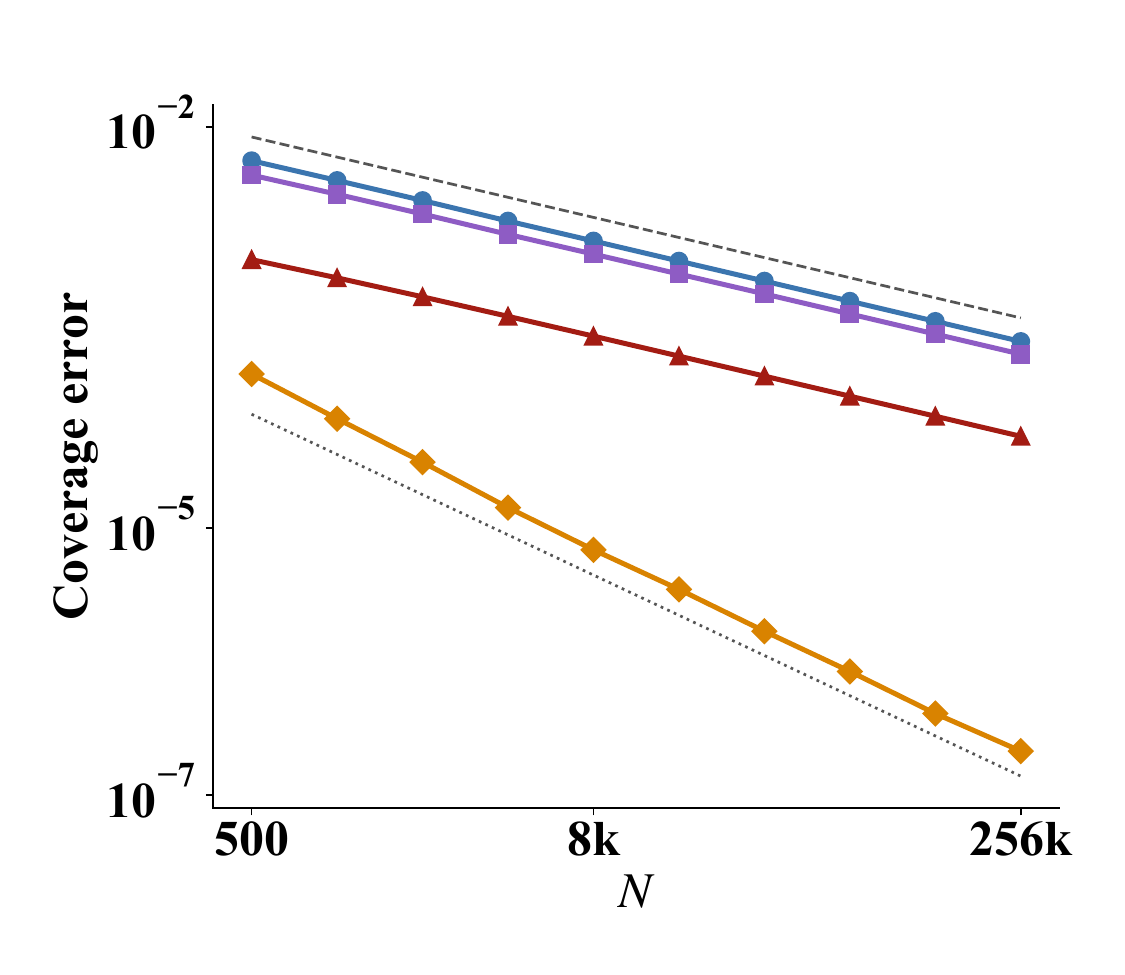}
    \caption{Homogeneous}
\end{subfigure}
\hfill
\begin{subfigure}[t]{0.24\textwidth}
    \includegraphics[width=\linewidth]{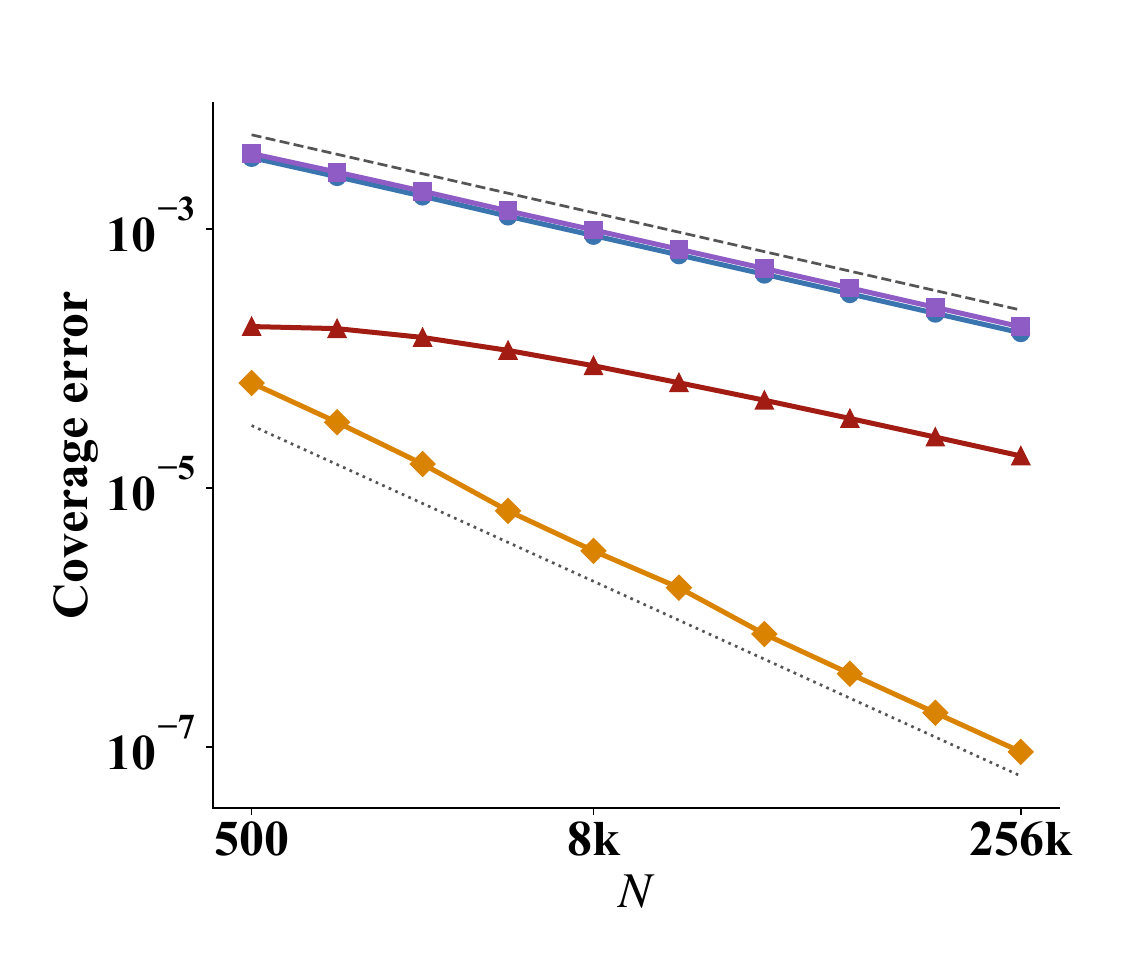}
    \caption{Dense Heterogeneous}
\end{subfigure}
\hfill
\begin{subfigure}[t]{0.24\textwidth}
    \includegraphics[width=\linewidth]{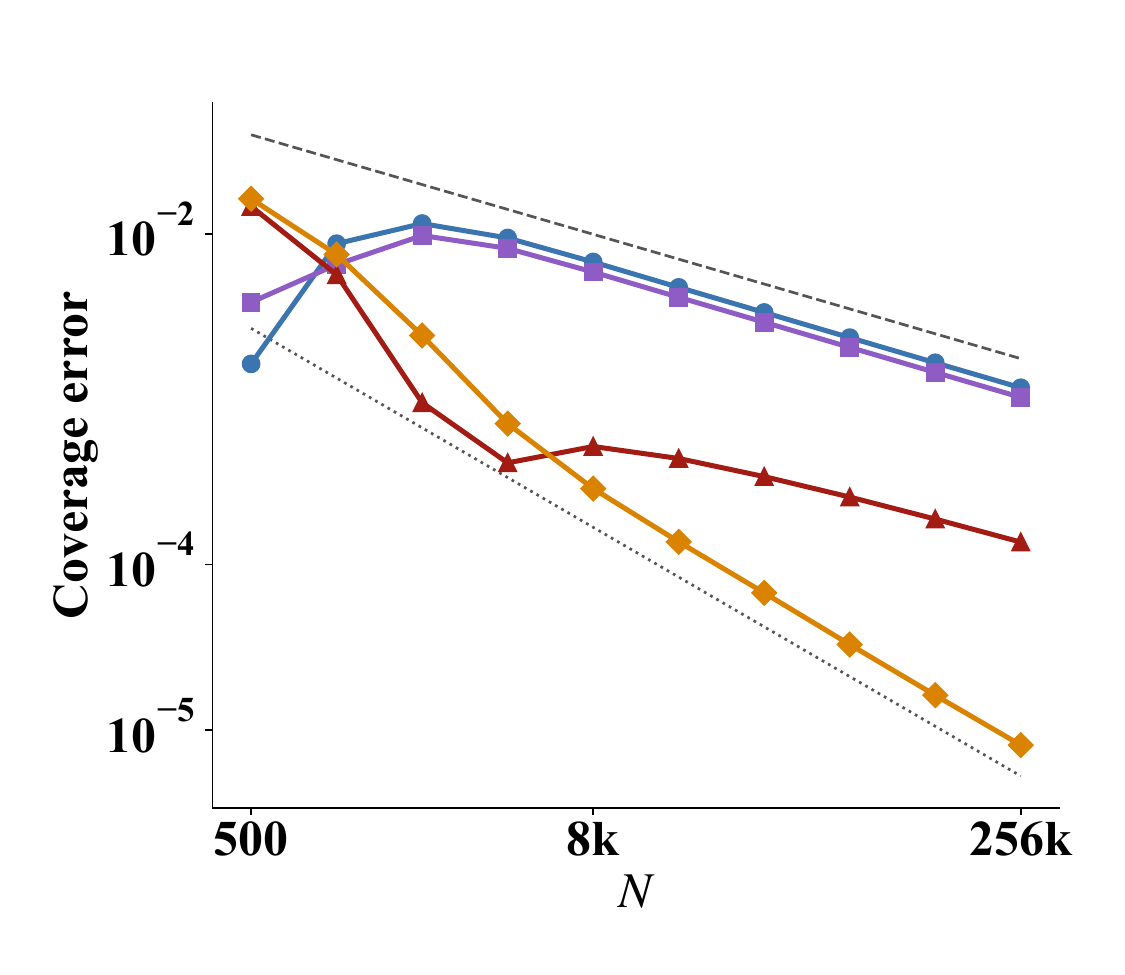}
    \caption{Rare Passes}
\end{subfigure}
\hfill
\begin{subfigure}[t]{0.24\textwidth}
    \includegraphics[width=\linewidth]{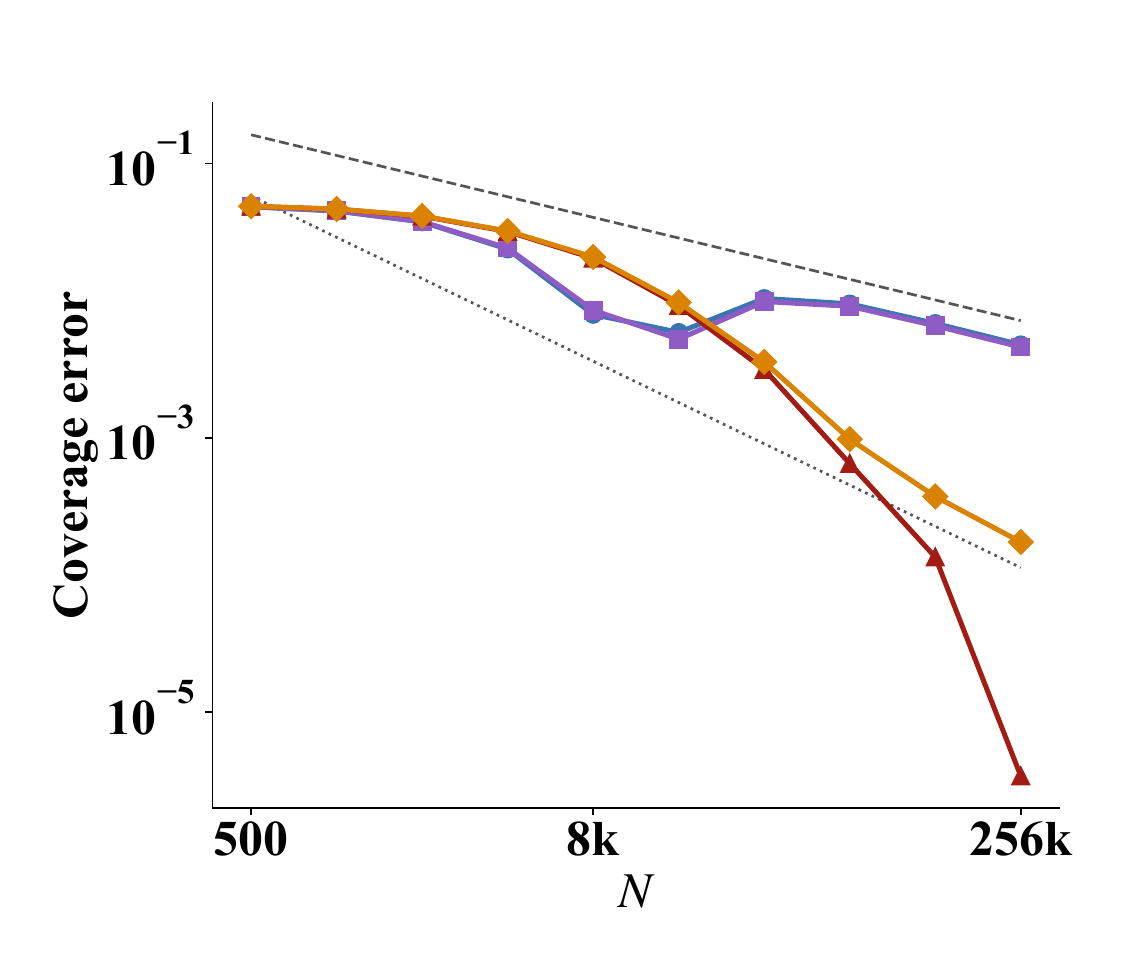}
    \caption{Nearly Deterministic}
\end{subfigure}\\[4pt]
\begin{subfigure}[t]{0.24\textwidth}
    \includegraphics[width=\linewidth]{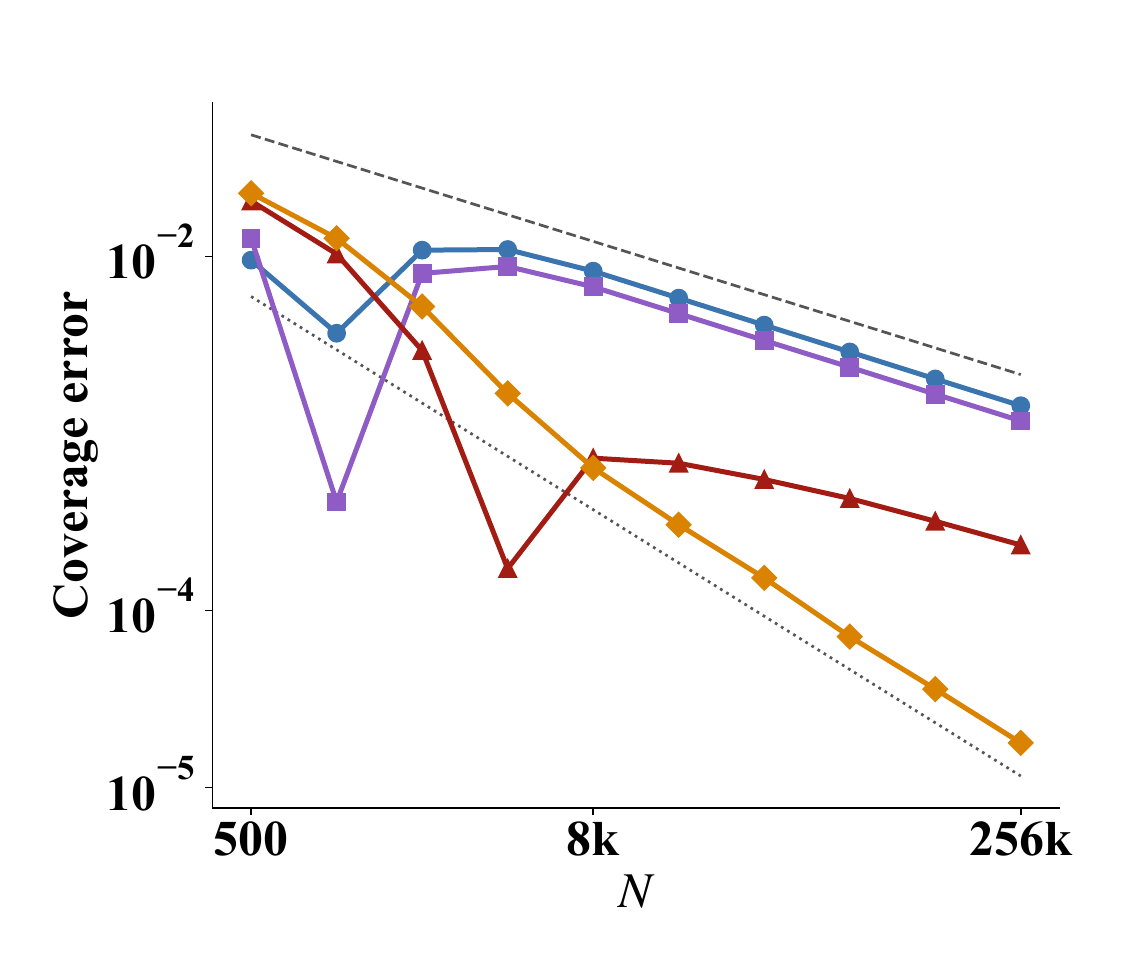}
    \caption{Near-floor}
\end{subfigure}
\hspace{0.013\textwidth}
\begin{subfigure}[t]{0.24\textwidth}
    \includegraphics[width=\linewidth]{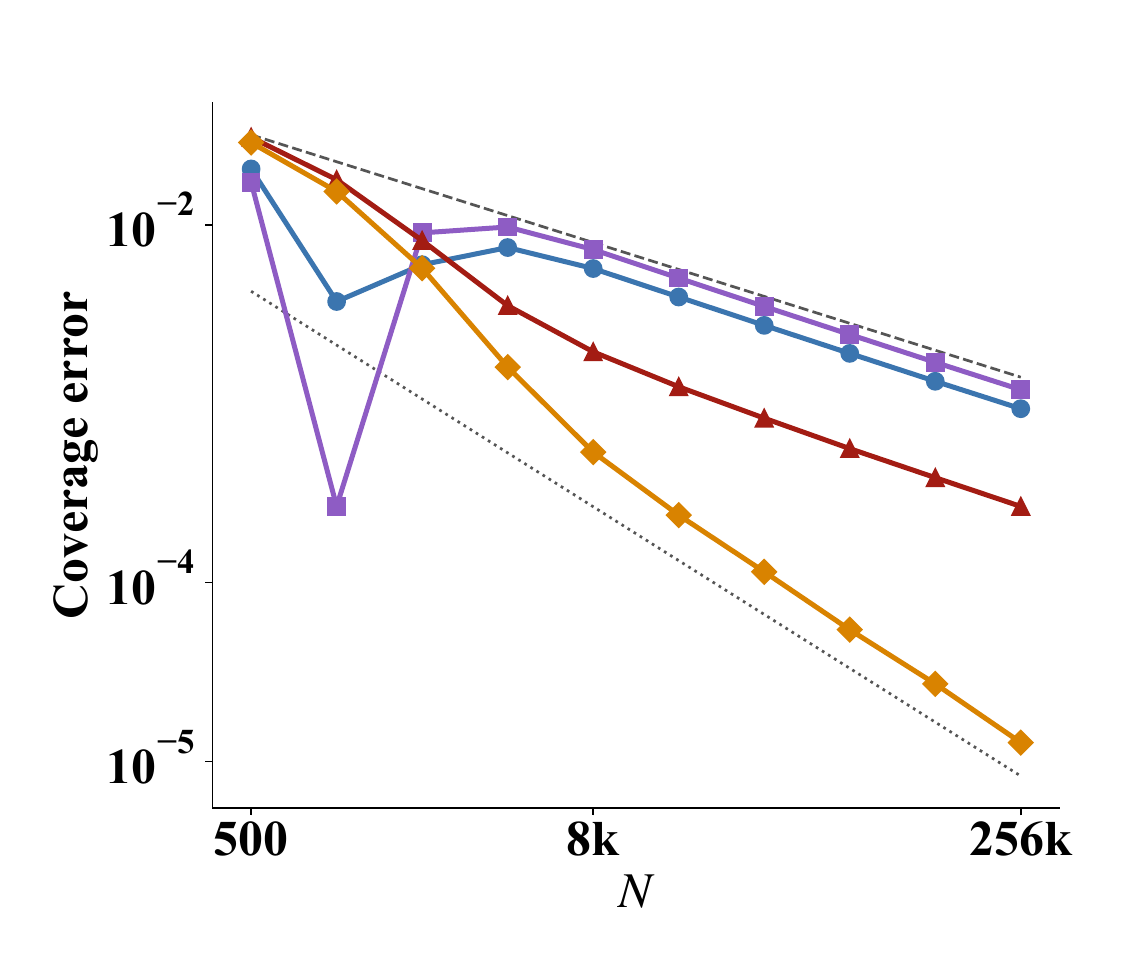}
    \caption{Near-ceiling}
\end{subfigure}
\hspace{0.013\textwidth}
\begin{subfigure}[t]{0.24\textwidth}
    \includegraphics[width=\linewidth]{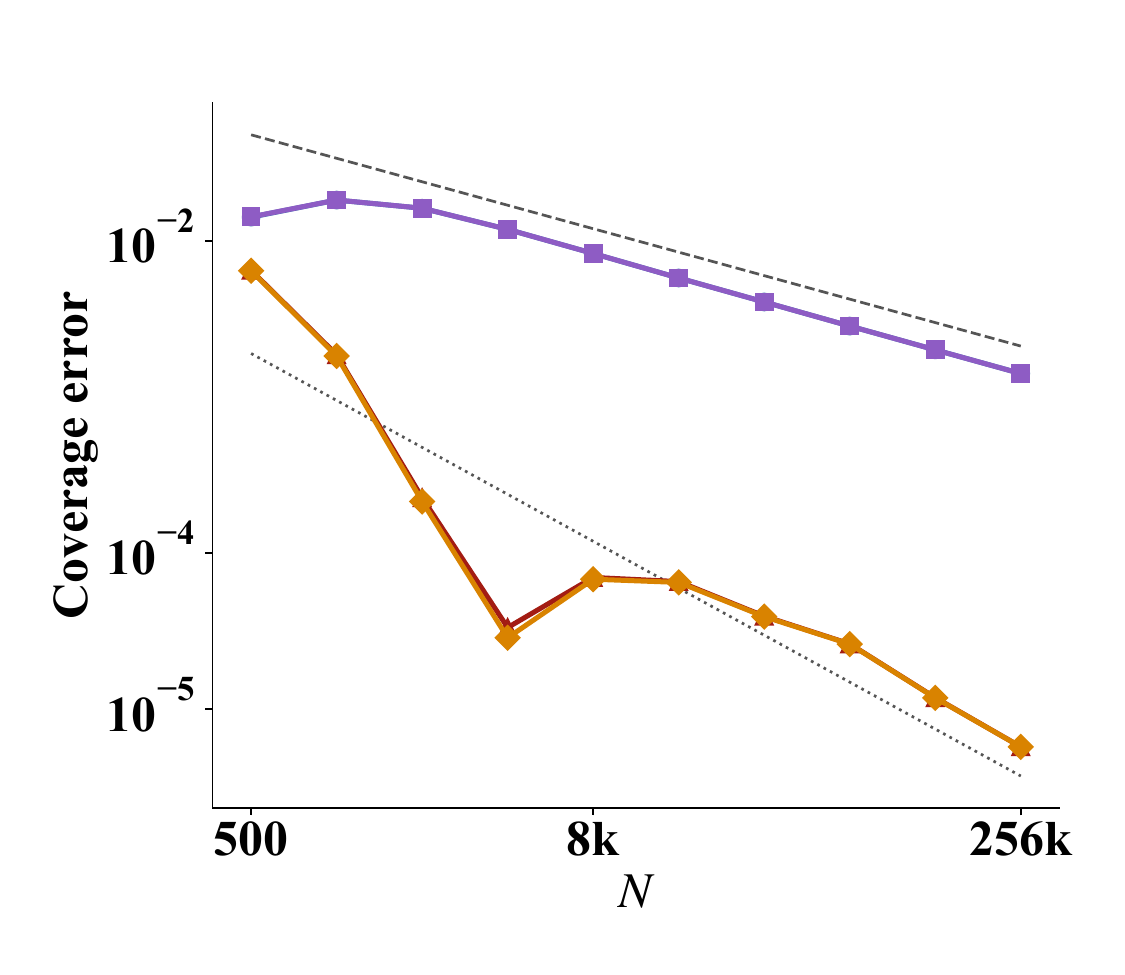}
    \caption{Heavy-tailed variance}
\end{subfigure}
\caption{
    Empirical convergence rates of coverage error.
    Absolute coverage error at the nominal $95\%$ confidence level as a function of benchmark size $N$ across seven synthetic settings, with $T=\lceil\sqrt{N}\rceil$ and $r=3$.
    We compare the uncorrected Gaussian approximation (Naive), the skewness correction alone (+Skew), the variance correction alone (+Var), and their combination (HOCI).
    Both axes are logarithmic, with gray dashed and dotted lines indicating reference rates of $N^{-1/2}$ and $N^{-1}$, respectively.
}
\label{fig:convergence-rates}
\end{figure*}

To resolve coverage errors substantially below the noise level of ordinary Monte Carlo simulation, we evaluate Figure~\ref{fig:convergence-rates} using conditional Monte Carlo with polynomial control variates.
We first compute the probability mass function of $S+N$ by FFT-based convolution of independent binomial distributions.
Conditional on the follow-up statistics $\mathcal F$, we analytically integrate out both the primary evaluation and the independent smoothing variable $J$, obtaining
\[
\Pr(L\leq\theta\mid\mathcal F)=F_{S+J}\left(N\theta+c\sqrt{N\widetilde v}\right).
\]
To further reduce variance, let $W_t=(H_t,G_t,H_t^2)^\top$.
We construct 19 zero-mean control variates from all monomials of degrees one through three in the standardized sample mean of $W_t$, centering each monomial by its analytically computed expectation.
The control variate coefficients are estimated by least squares using an independent pilot sample of 40,000 replications.
We then estimate coverage using 300,000 independent evaluation replications, shared across all four methods.
Monte Carlo standard errors are computed from the control-variate-adjusted observations.

\subsection{Implementation Details for Real Data Application}
\label{app:setup}
We describe the setup under which all results are derived, and how it is implemented in the real-data experiments.

The benchmark $\mathcal B$, evaluation protocol $\mathcal P$, comparison set $\mathcal K$, number of follow-up draws $T\ge2$, and number of evaluations per draw $r\ge3$ are specified before any evaluation outcomes are observed.
The follow-up indices $I_1,\dots,I_T$ are sampled independently and uniformly with replacement from $\{1,\dots,N\}$, independently of the primary outcomes, and the perturbation $J$ is drawn independently of all follow-up indices and evaluation outcomes.
In the real-data experiments, the indices are drawn by a separate generator before the primary run.

Every response is generated independently under the fixed protocol, including repeated draws of the same problem.
Hence, conditional on $\mathcal B$, $\mathcal P$, and the follow-up indices, all primary and follow-up outcomes are mutually independent across models, problems, and repeated evaluations, and in both stages each outcome for $f_j$ on problem $i$ is $\operatorname{Bernoulli}(b_{ji})$.
In the real-data experiments, each generation call draws its own sampling seed, derived as a hash of the run index, model index, problem index, and repetition index and passed through \texttt{SamplingParams(seed=\(\cdot\))}.
The $r$ follow-up evaluations at each draw are fresh generations, independent of the primary run and all other draws.
The small residual correlations in Table~\ref{tab:independence} support this independence empirically.

\begin{table}[htbp]
    \centering
    \caption{
        Ranges of cross-model and cross-run residual correlations across benchmarks.
    }
    \begin{tabular}{lcc}
        \toprule
        Benchmark & Cross-model & Cross-run \\
        \midrule
        AGNews   & $[-0.0064, 0.0059]$ & $[-0.0052, 0.0073]$ \\
        MMLU-Pro   & $[-0.0017, 0.0022]$ & $[-0.0012, 0.0043]$ \\
        GSM8K    & $[-0.0159, 0.0188]$ & $[-0.0132, 0.0304]$ \\
        TriviaQA & $[-0.0031, 0.0038]$ & $[ 0.0014, 0.0065]$ \\
        MuSiQue  & $[-0.0128, 0.0136]$ & $[ 0.0139, 0.0432]$ \\
        \bottomrule
    \end{tabular}
    \label{tab:independence}
\end{table}

All models are served locally with vLLM on NVIDIA A100 GPUs.
Each benchmark item is submitted as a separate stateless request with \texttt{batch\_size=1} and automatic prefix caching disabled (\texttt{enable\_prefix\_caching=False}), so exactly one sequence is in flight at any time and no state is carried across items.
Each (model, run) pair is served under one engine instance, with the vLLM version, tensor-parallel degree, dtype, and \texttt{max\_num\_batched\_tokens} fixed across models, runs, and both evaluation stages.
We decode with temperature \(0.7\), top-\(p\) \(0.95\), and a maximum generation length of \(8000\) tokens.
Table~\ref{tab:task-config} gives the protocol, number of few-shot examples, and answer-extraction rule for each benchmark; prompts are the defaults of the corresponding protocol.
Scoring is a deterministic function of the generated text, so the only randomness in an outcome is that of generation.
\begin{table}[htbp]
\centering
\caption{Evaluation configuration for each benchmark.}
\label{tab:task-config}
\begin{tabular}{lcccc}
\toprule
Benchmark & \(N\) & Protocol & \texttt{num\_fewshot} & Answer extraction\\
\midrule
AGNews& \(7{,}600\)  & \citet{wang2024mmlupro} & $5$& exact match\\
MMLU-Pro  & \(12{,}032\) & \citet{wang2024mmlupro} & $5$& exact match\\
GSM8K     & \(1{,}319\)  & \citep{eval-harness} & $5$& flexible-extract\\
MuSiQue   & \(2{,}417\)& \citep{FlashRAG}& -& exact match\\
TriviaQA  & \(11{,}313\)& \citep{FlashRAG}& -& exact match\\
\bottomrule
\end{tabular}
\end{table}

Since the true per-problem success probabilities are unknown, we split the 14 independent runs of each model into two disjoint sets.
Ten runs are used to construct empirical benchmark profiles, with each $b_{ji}$ estimated by the fraction of the ten runs in which $f_j$ answers problem $i$ correctly.
The remaining four runs are held out and used only for the interval matrices: one supplies the primary run and the other three supply the $r=3$ follow-up evaluations on the sampled problems.
Conditional on these profiles, we evaluate coverage and shortfall over 10,000 Monte Carlo replications, independently generating the primary and follow-up outcomes from the fitted Bernoulli distributions.
The corresponding gain is computed exactly from the fitted probabilities.
This design evaluates calibration under realistic patterns of problem-level heterogeneity while providing a known target for each replication.

\section{Additional Experimental Results}

\subsection{Additional Results on Synthetic Data}

\begin{table}[htbp]
    \centering
\caption{Observed coverage and width of nominal \(95\%\) two-sided confidence intervals for two models in the four settings.
All methods use \(1.043N\) evaluations per model, with \(T=\lceil\sqrt N\rceil=71\).
Coverage is in percent and should be close to the nominal \(95\%\) rather than large; the width \(\E(U-L)\) of the interval \([L,U]\) is in units of \(10^{-2}\), and smaller is better.
Results are means over \(10{,}000\) resampled replications with Monte Carlo standard errors as subscripts.
Bold and underlined values mark the smallest and second smallest widths.}
    \begin{tabular}{ccccccccc}
        \toprule
         & \multicolumn{4}{c}{Coverage (\(95\%\))} & \multicolumn{4}{c}{Width\(\downarrow\)} \\
        \cmidrule(lr){2-5}\cmidrule(lr){6-9}
        Setting & Pooled & Armwise & VarAdapt & HOCI & Pooled & Armwise & VarAdapt & HOCI\\
        \midrule
        1 & \(99.79_{0.05}\) & \(99.65_{0.06}\) & \(99.91_{0.03}\) & \(94.91_{0.22}\) & \(3.80_{0.00}\) & \(\underline{3.58}_{0.00}\) & \(4.30_{0.00}\) & \(\mathbf{2.43}_{0.00}\)\\
        2 & \(98.88_{0.11}\) & \(99.94_{0.02}\) & \(99.89_{0.03}\) & \(95.13_{0.22}\) & \(\underline{3.64}_{0.00}\) & \(4.88_{0.00}\) & \(4.89_{0.00}\) & \(\mathbf{2.91}_{0.00}\)\\
        3 & \(100.00_{0.00}\) & \(99.78_{0.05}\) & \(100.00_{0.00}\) & \(95.03_{0.22}\) & \(3.86_{0.00}\) & \(\underline{1.88}_{0.00}\) & \(2.94_{0.00}\) & \(\mathbf{1.28}_{0.00}\)\\
        4 & \(100.00_{0.00}\) & \(100.00_{0.00}\) & \(100.00_{0.00}\) & \(98.82_{0.11}\) & \(3.86_{0.00}\) & \(6.25_{0.00}\) & \(\underline{2.30}_{0.00}\) & \(\mathbf{0.78}_{0.00}\)\\
        \bottomrule
    \end{tabular}
    \label{tab:sim-multi}
\end{table}

\begin{figure*}[htbp]
\centering
\includegraphics[width=0.7\textwidth]{Figure/a_ablation_legend.pdf}\\[2pt]
\begin{subfigure}{0.23\textwidth}
    \includegraphics[width=\linewidth]{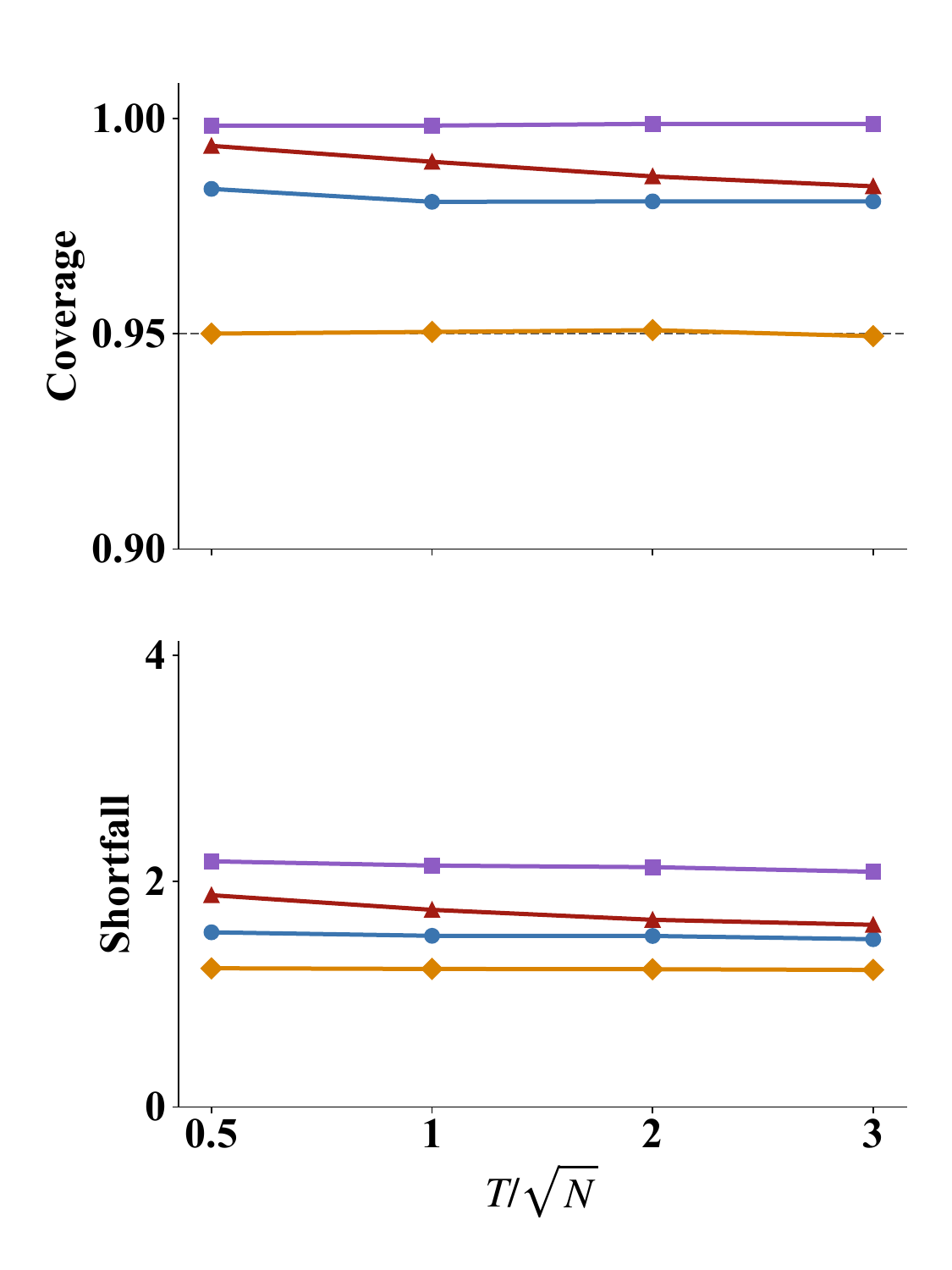}
    \caption{Follow-up size \(T\)}
\end{subfigure}
\hfill
\begin{subfigure}{0.23\textwidth}
    \includegraphics[width=\linewidth]{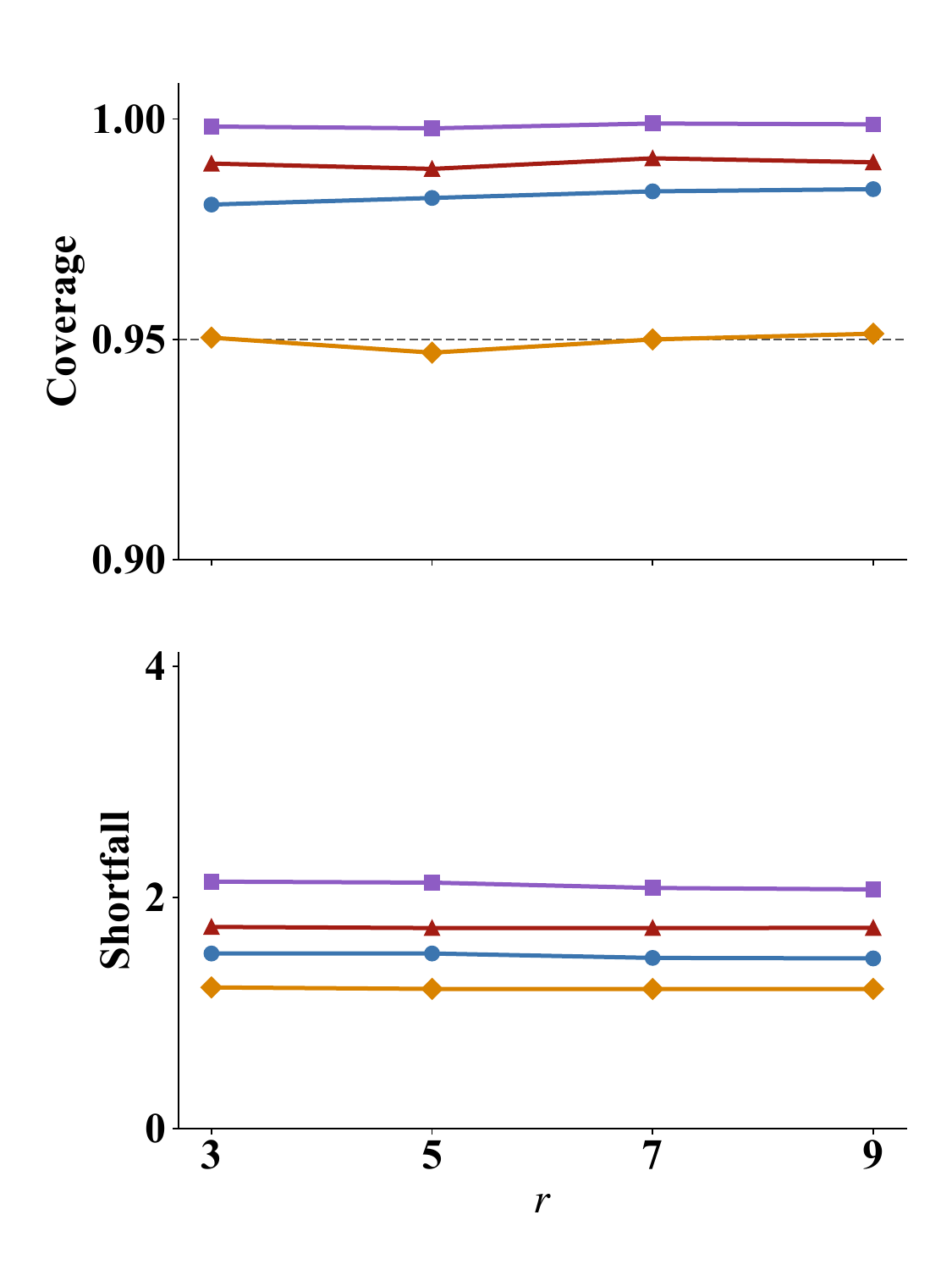}
    \caption{Evaluations per problem \(r\)}
\end{subfigure}
\hfill
\begin{subfigure}{0.23\textwidth}
    \includegraphics[width=\linewidth]{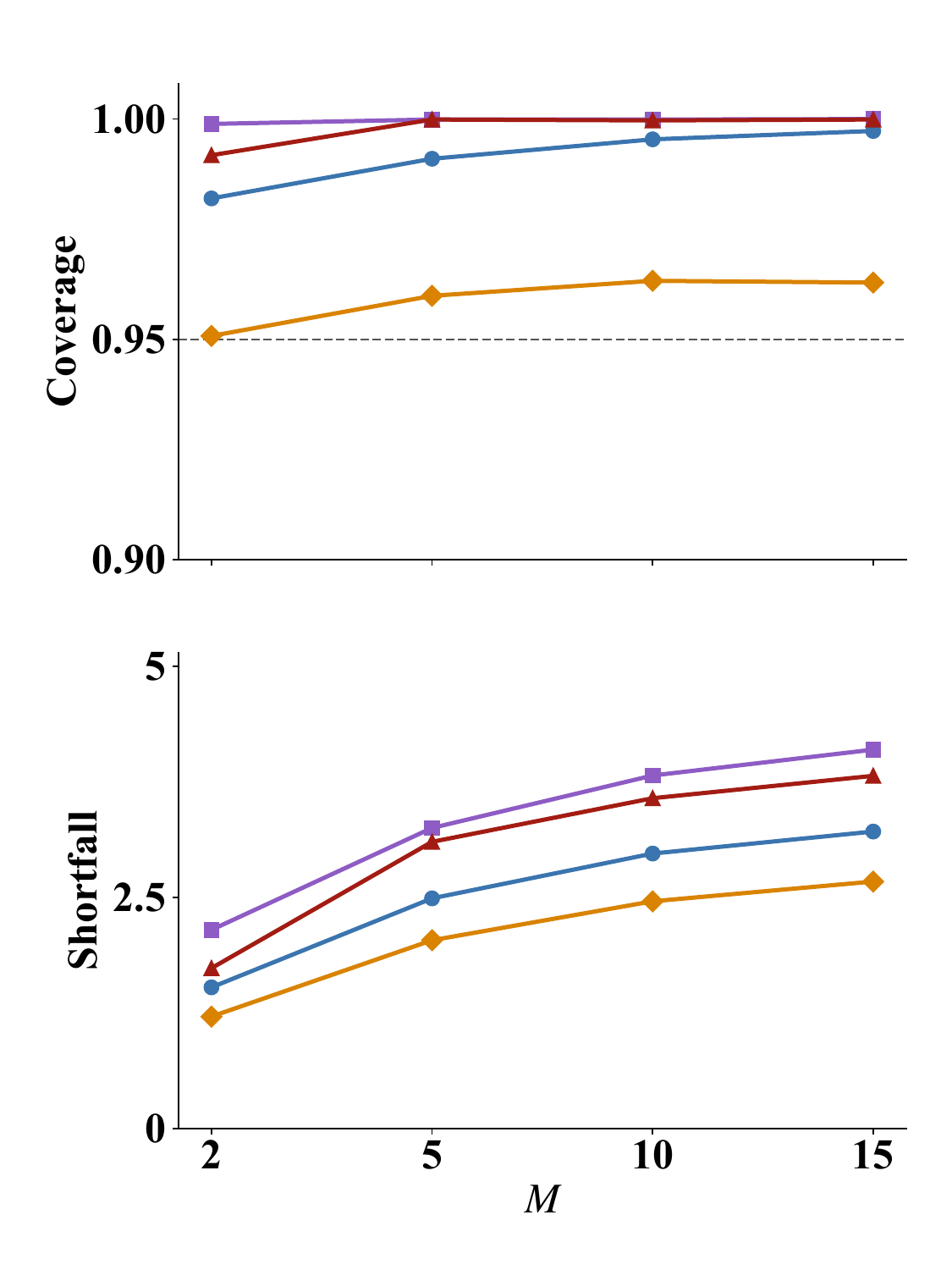}
    \caption{Number of models \(M\)}
\end{subfigure}
\hfill
\begin{subfigure}{0.23\textwidth}
    \includegraphics[width=\linewidth]{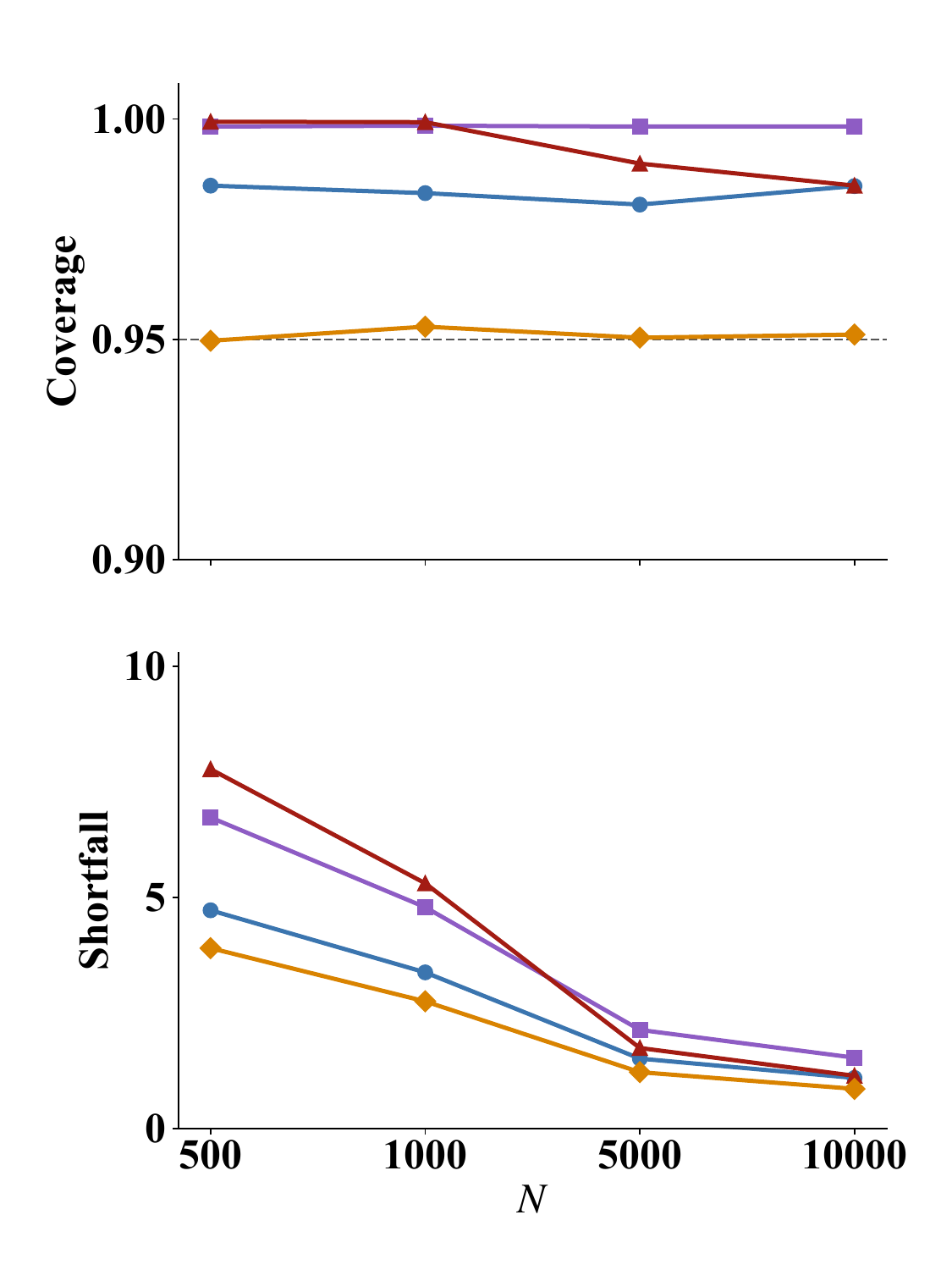}
    \caption{Benchmark size \(N\)}
\end{subfigure}
\caption{Ablations on Setting~2: (a) follow-up size \(T\), (b) evaluations per problem \(r\), (c) number of models \(M\), and (d) benchmark size \(N\).
Each panel shows coverage above shortfall, for one-sided bounds at the nominal \(95\%\) level.
Panels (a), (b) and (d) compare two models; (c) reports simultaneous bounds over all \(\binom{M}{2}\) pairs.}
\label{fig:ablation-setting2}
\end{figure*}

\begin{figure*}[htbp]
\centering
\includegraphics[width=0.7\textwidth]{Figure/a_ablation_legend.pdf}\\[2pt]
\begin{subfigure}{0.23\textwidth}
    \includegraphics[width=\linewidth]{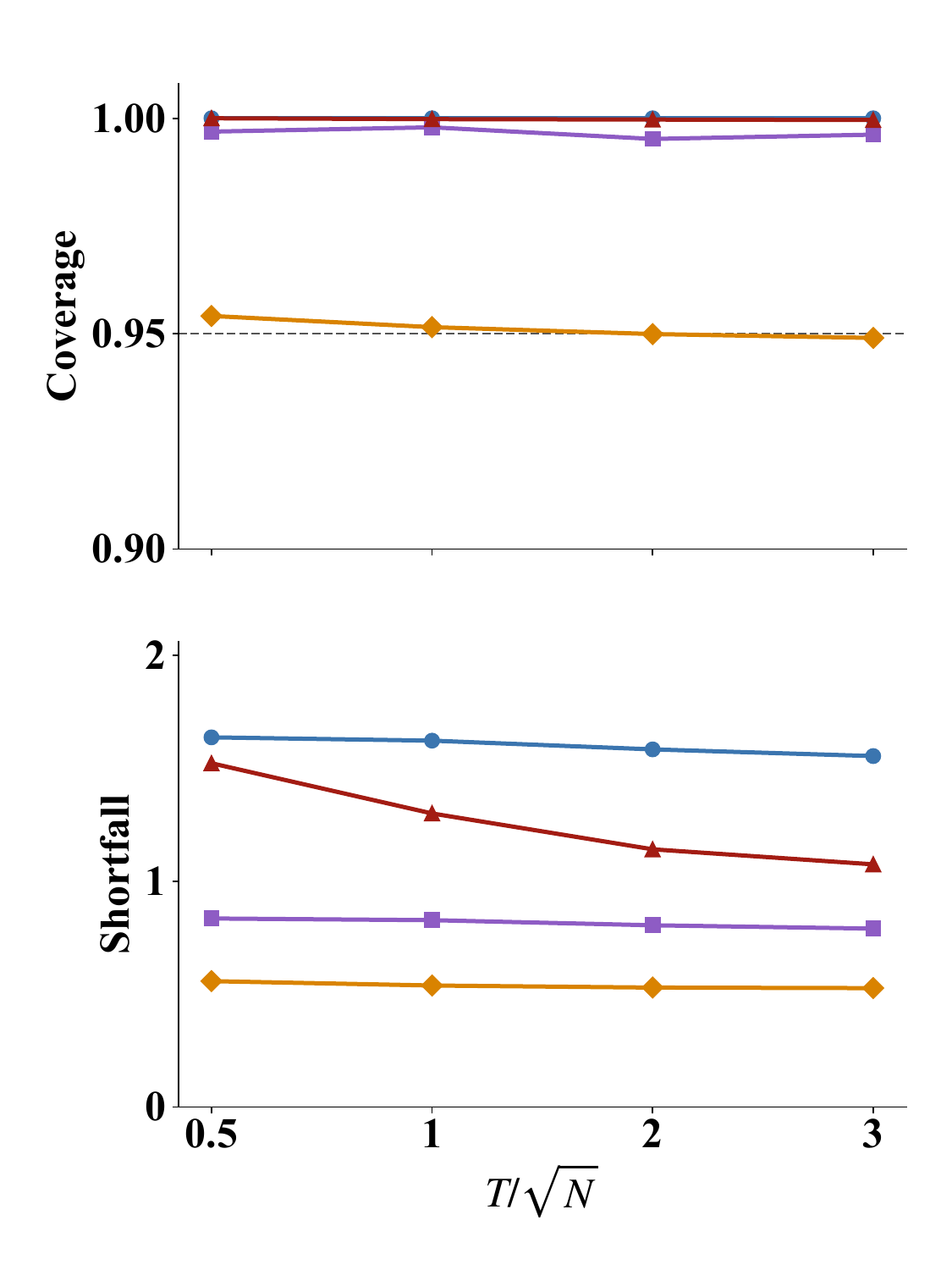}
    \caption{Follow-up size \(T\)}
\end{subfigure}
\hfill
\begin{subfigure}{0.23\textwidth}
    \includegraphics[width=\linewidth]{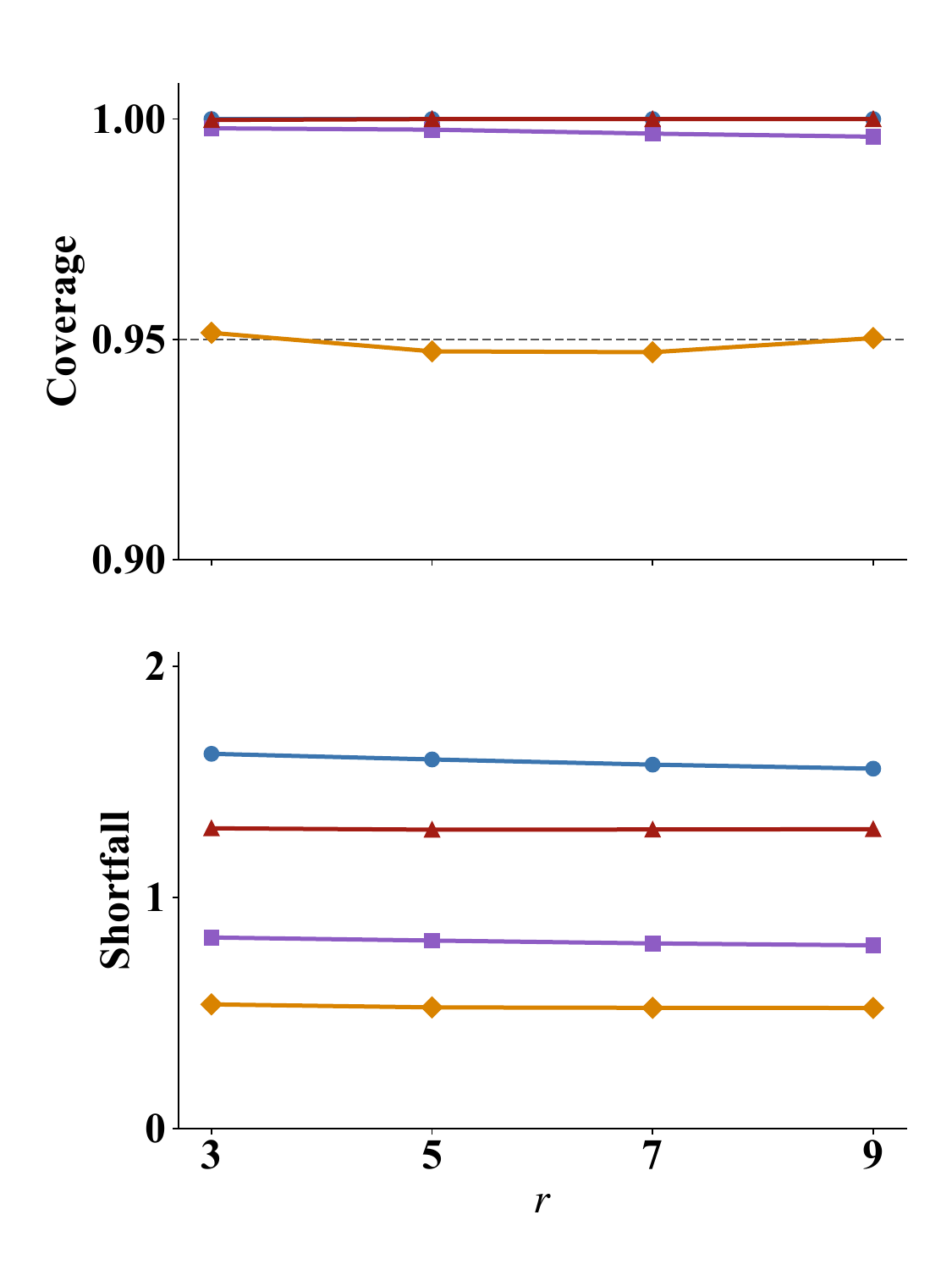}
    \caption{Evaluations per problem \(r\)}
\end{subfigure}
\hfill
\begin{subfigure}{0.23\textwidth}
    \includegraphics[width=\linewidth]{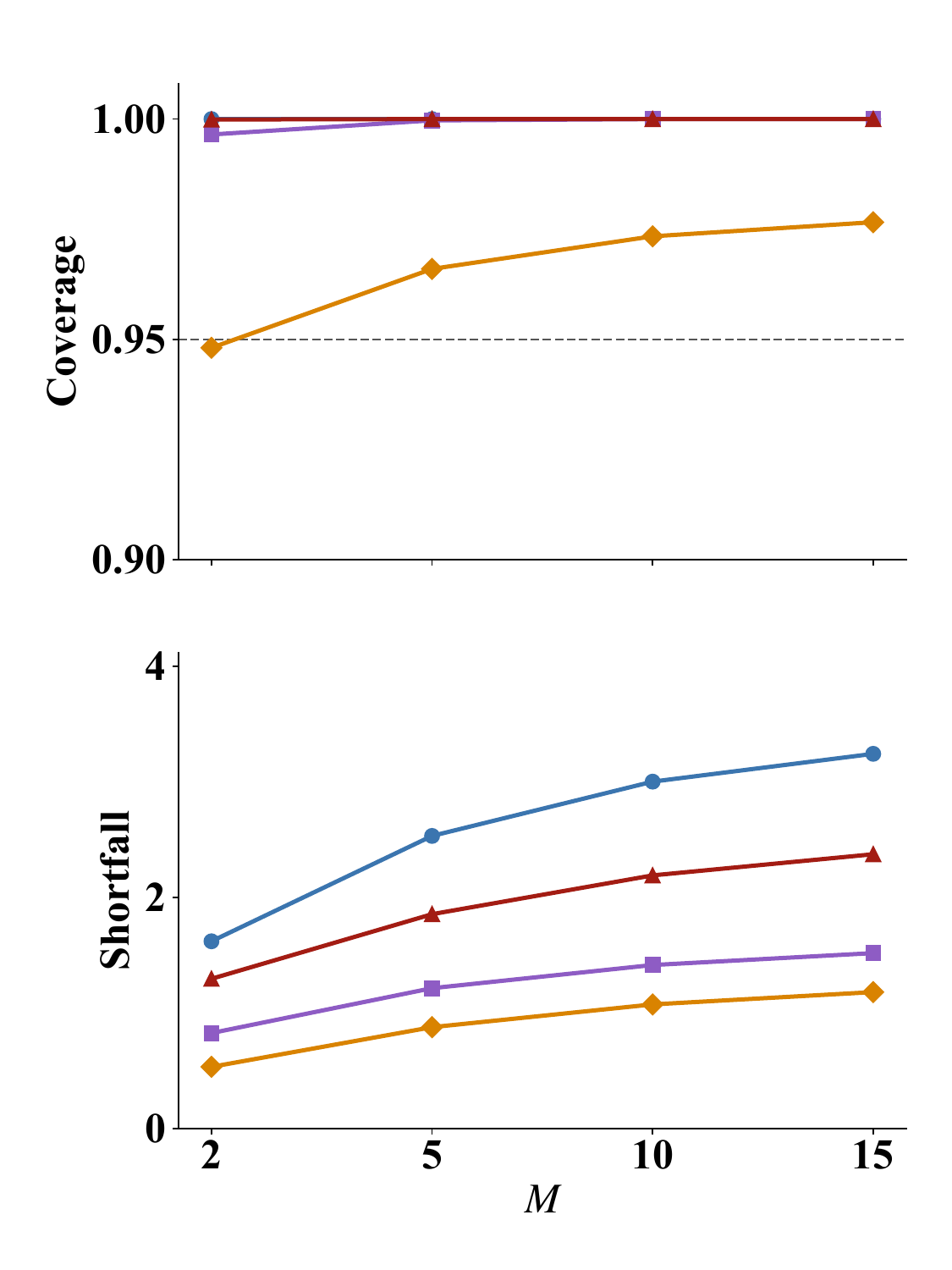}
    \caption{Number of models \(M\)}
\end{subfigure}
\hfill
\begin{subfigure}{0.23\textwidth}
    \includegraphics[width=\linewidth]{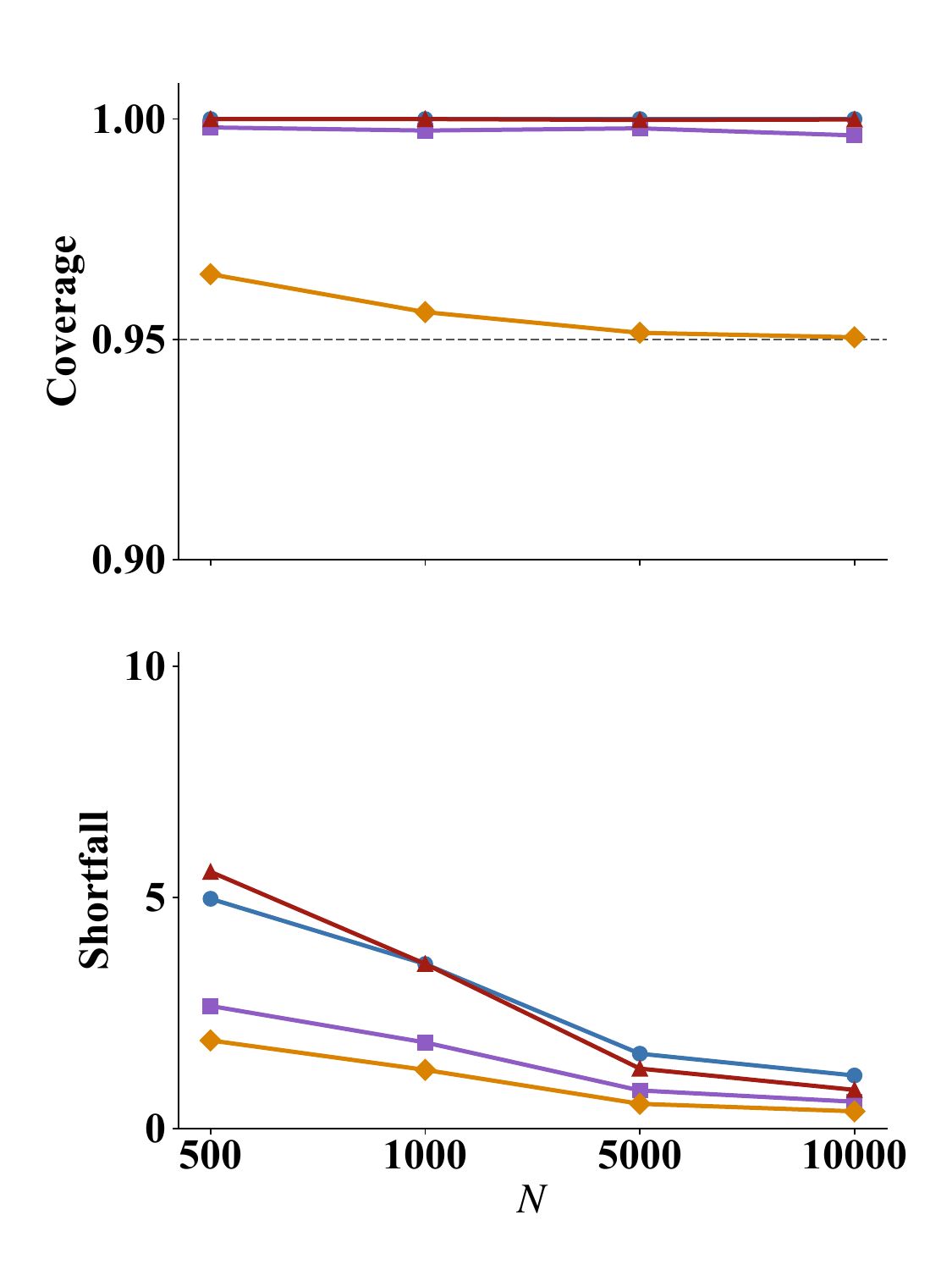}
    \caption{Benchmark size \(N\)}
\end{subfigure}
\caption{Ablations on Setting~3: (a) follow-up size \(T\), (b) evaluations per problem \(r\), (c) number of models \(M\), and (d) benchmark size \(N\).
Each panel shows coverage above shortfall, for one-sided bounds at the nominal \(95\%\) level.
Panels (a), (b) and (d) compare two models; (c) reports simultaneous bounds over all \(\binom{M}{2}\) pairs.}
\label{fig:ablation-setting3}
\end{figure*}

\begin{figure*}[htbp]
\centering
\includegraphics[width=0.7\textwidth]{Figure/a_ablation_legend.pdf}\\[2pt]
\begin{subfigure}{0.23\textwidth}
    \includegraphics[width=\linewidth]{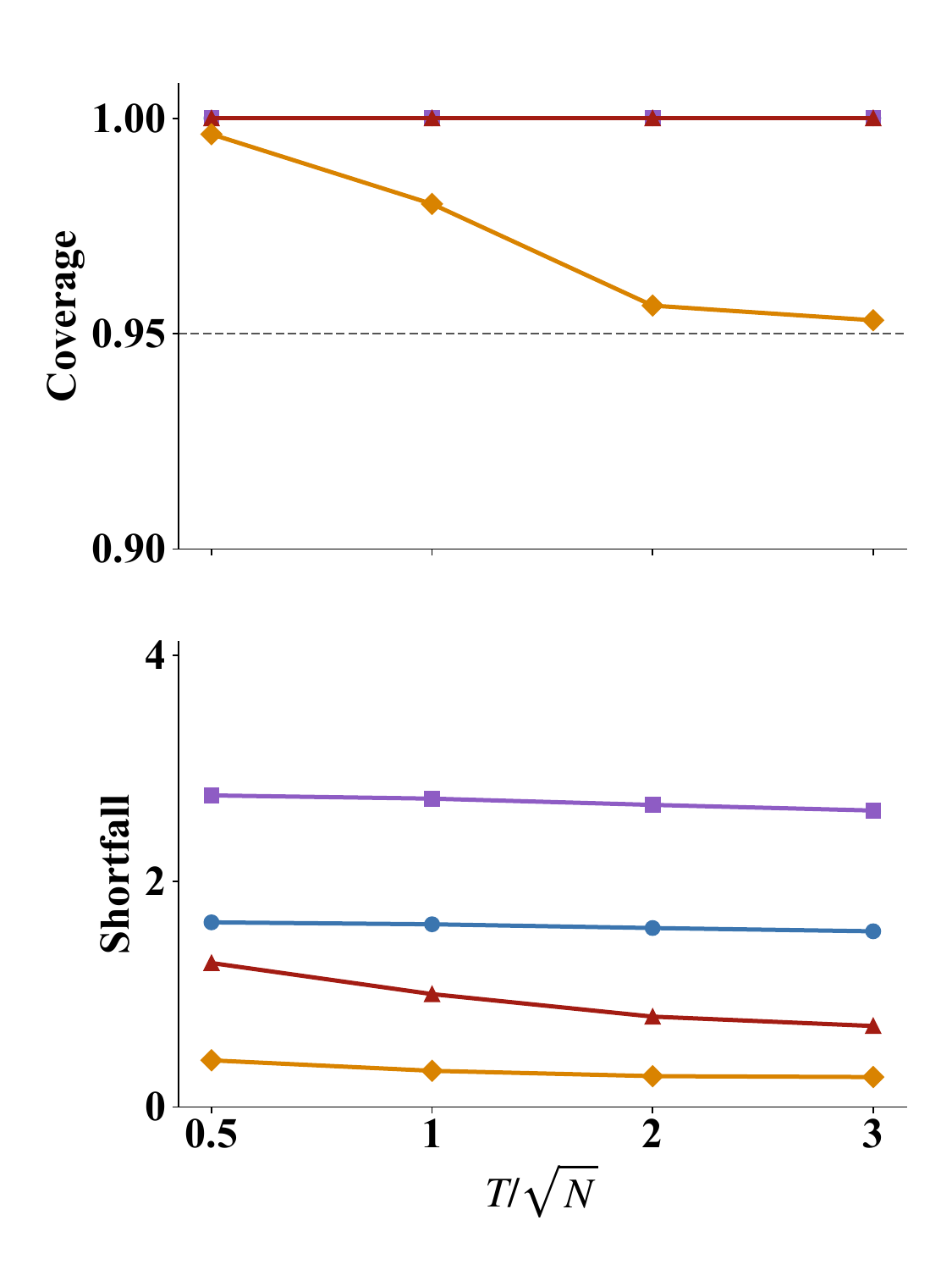}
    \caption{Follow-up size \(T\)}
\end{subfigure}
\hfill
\begin{subfigure}{0.23\textwidth}
    \includegraphics[width=\linewidth]{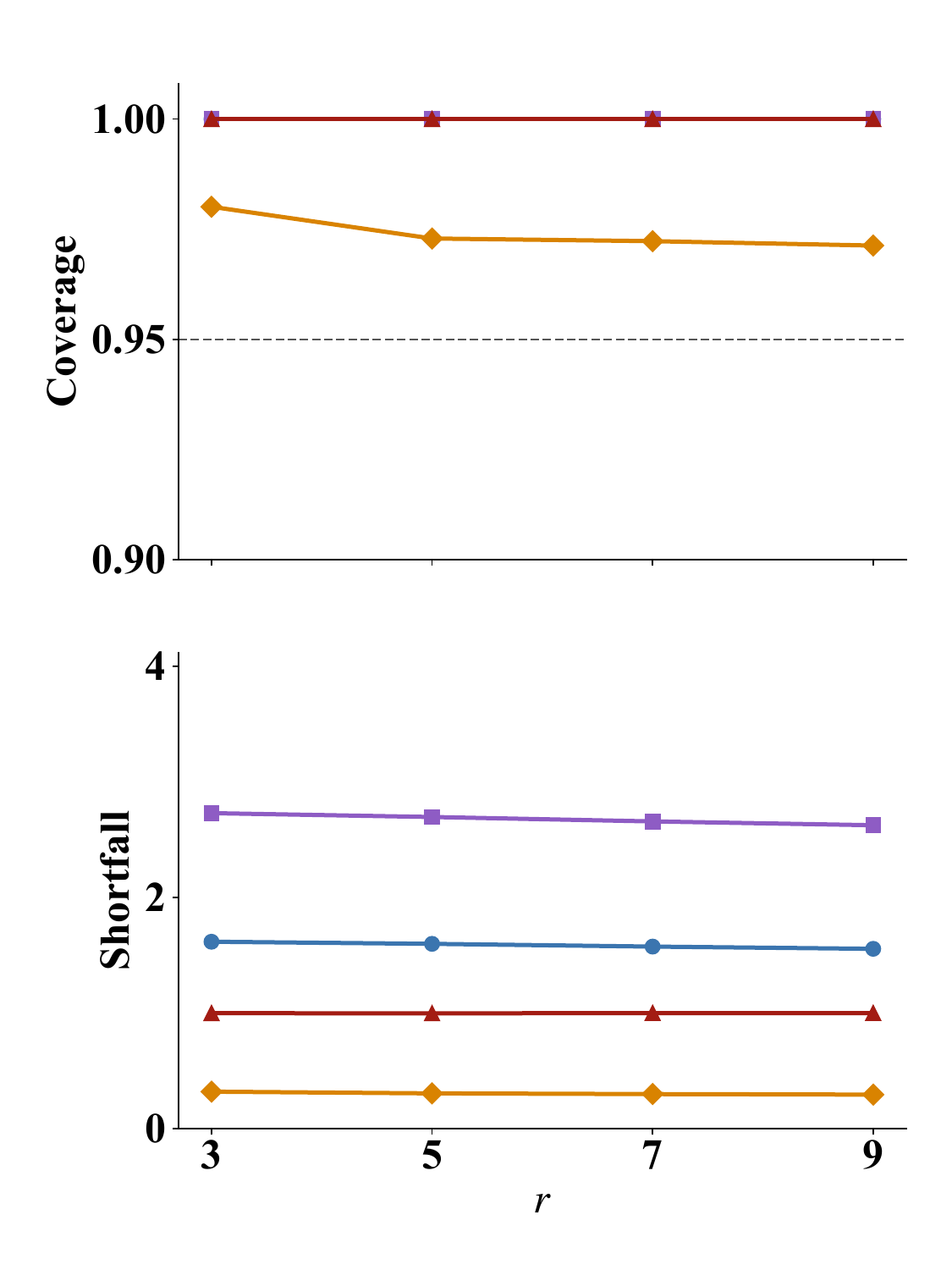}
    \caption{Evaluations per problem \(r\)}
\end{subfigure}
\hfill
\begin{subfigure}{0.23\textwidth}
    \includegraphics[width=\linewidth]{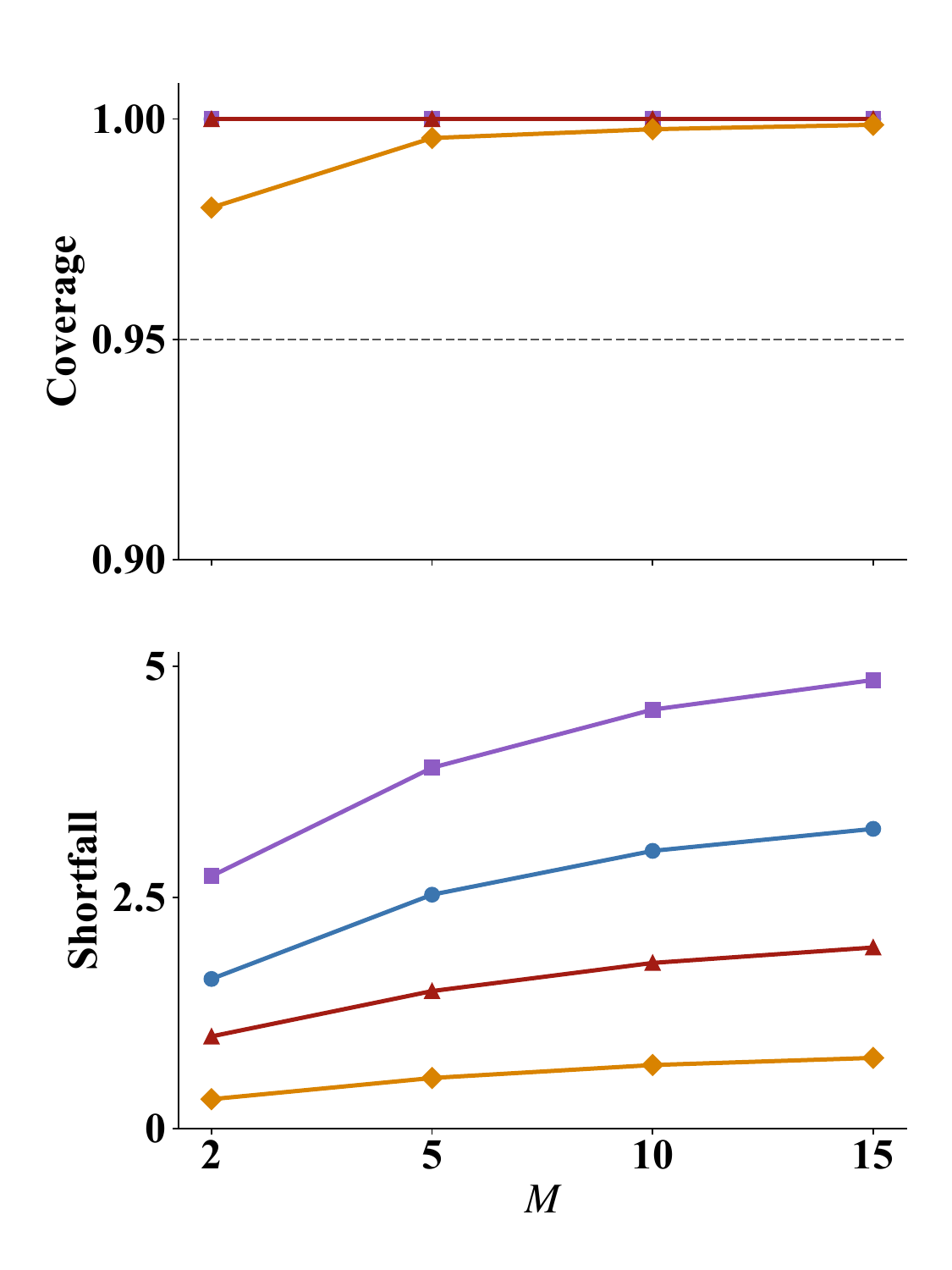}
    \caption{Number of models \(M\)}
\end{subfigure}
\hfill
\begin{subfigure}{0.23\textwidth}
    \includegraphics[width=\linewidth]{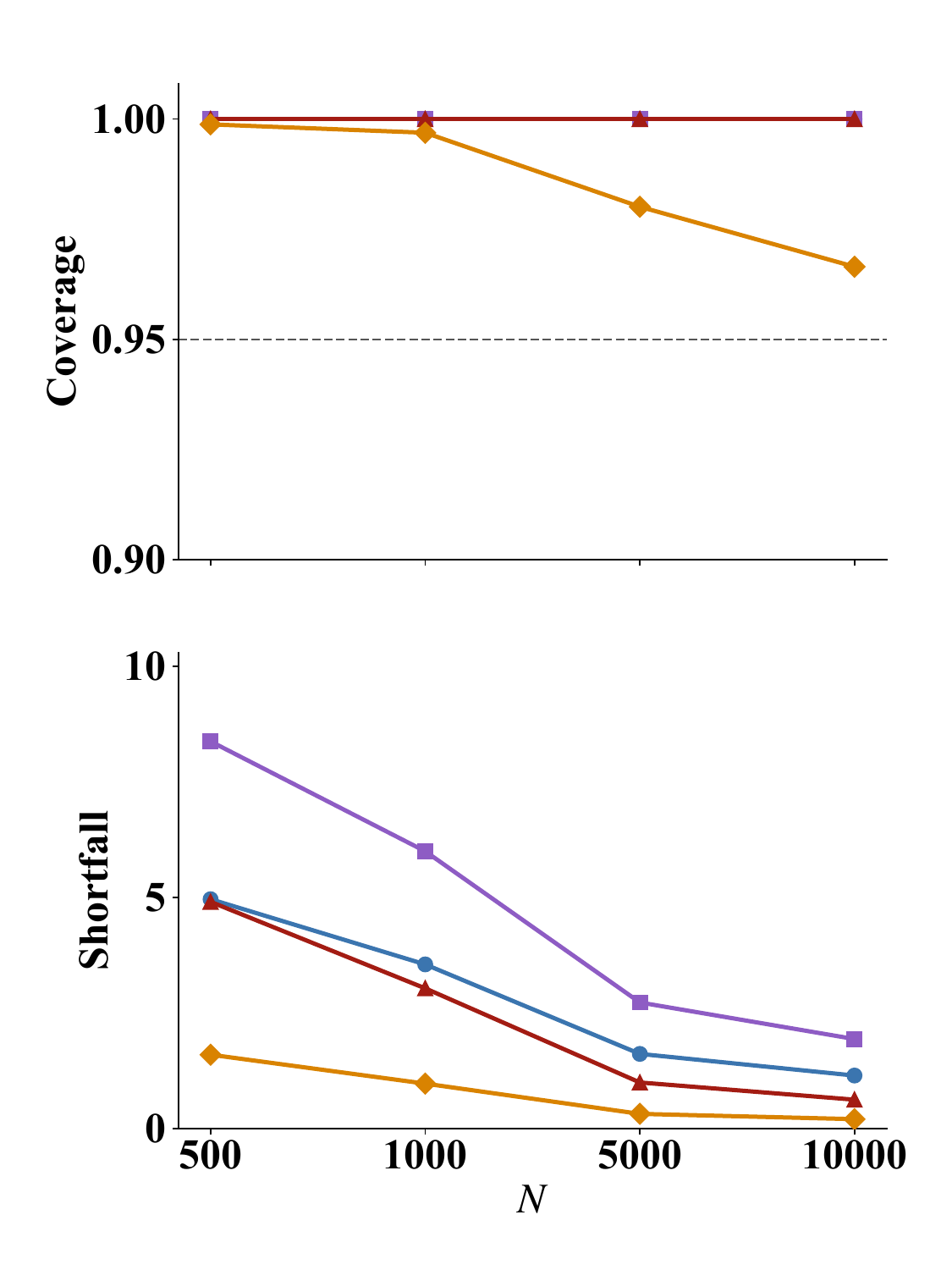}
    \caption{Benchmark size \(N\)}
\end{subfigure}
\caption{Ablations on Setting~4: (a) follow-up size \(T\), (b) evaluations per problem \(r\), (c) number of models \(M\), and (d) benchmark size \(N\).
Each panel shows coverage above shortfall, for one-sided bounds at the nominal \(95\%\) level.
Panels (a), (b) and (d) compare two models; (c) reports simultaneous bounds over all \(\binom{M}{2}\) pairs.}
\label{fig:ablation-setting4}
\end{figure*}

\begin{figure*}[htbp]
\centering
\includegraphics[width=0.7\textwidth]{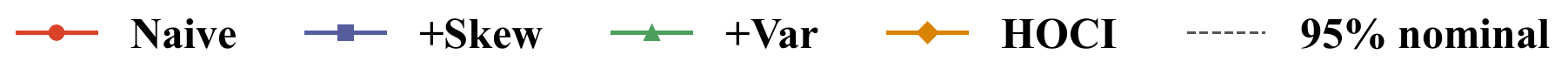}\\[4pt]
\begin{subfigure}[t]{0.46\textwidth}
    \includegraphics[width=\linewidth]{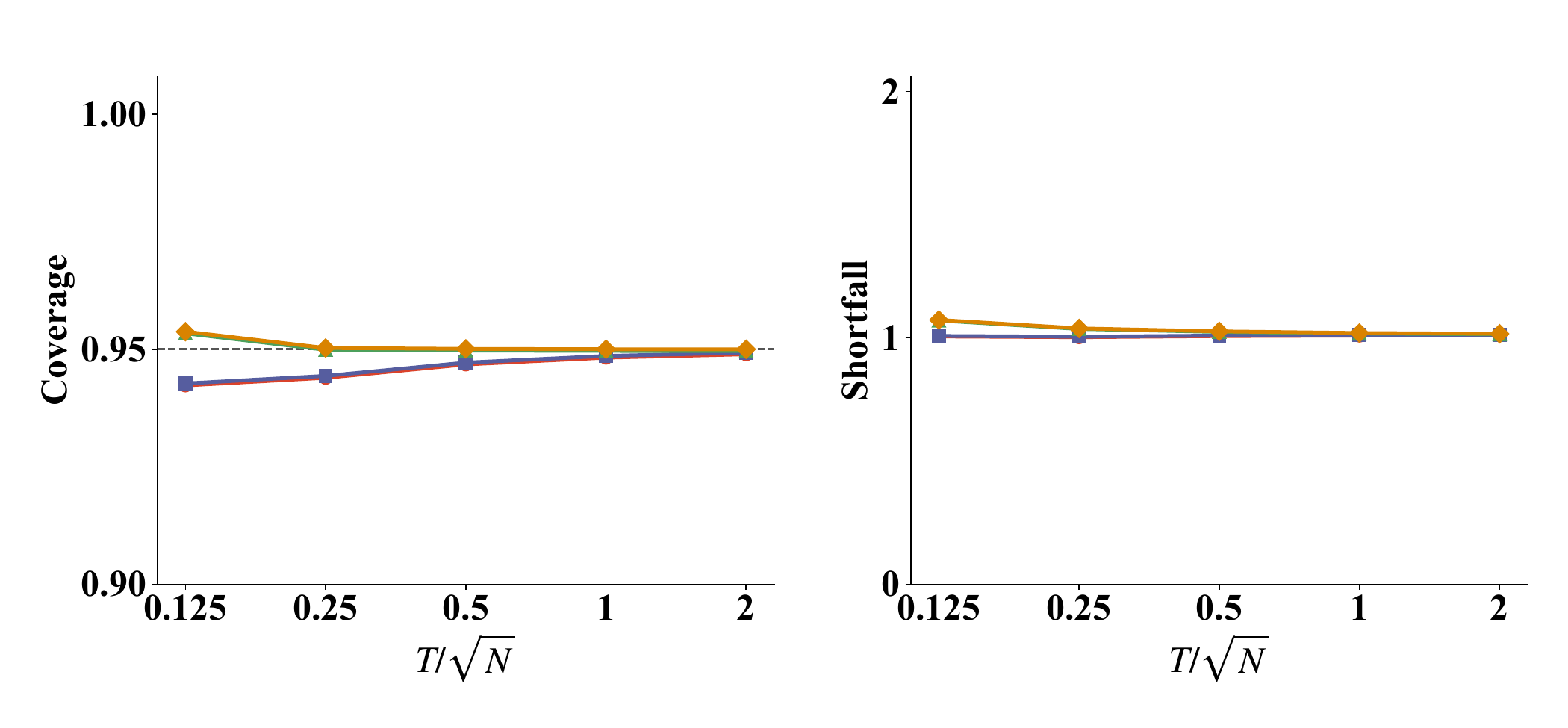}
    \caption{Homogeneous}
\end{subfigure}
\hfill
\begin{subfigure}[t]{0.46\textwidth}
    \includegraphics[width=\linewidth]{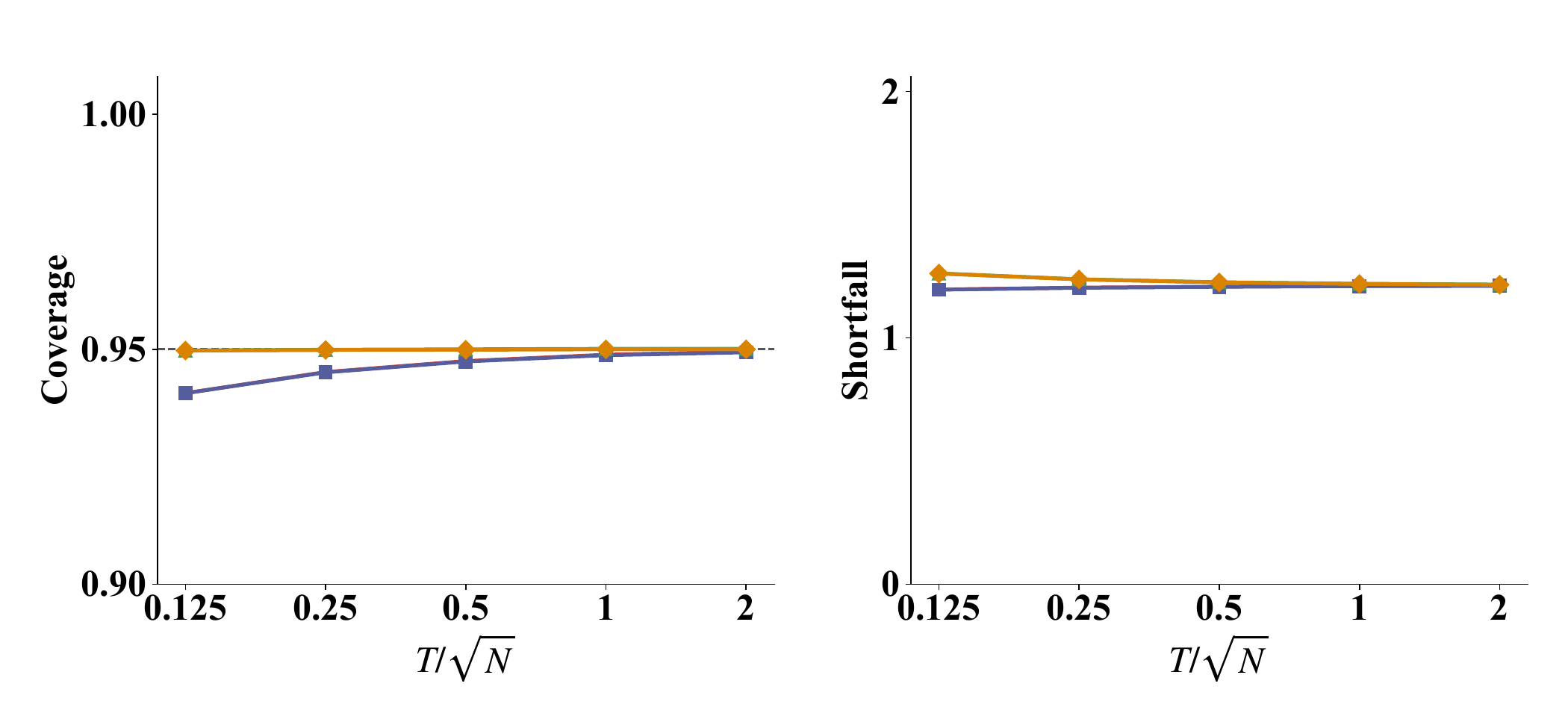}
    \caption{Dense Heterogeneous}
\end{subfigure}\\[4pt]
\begin{subfigure}[t]{0.46\textwidth}
    \includegraphics[width=\linewidth]{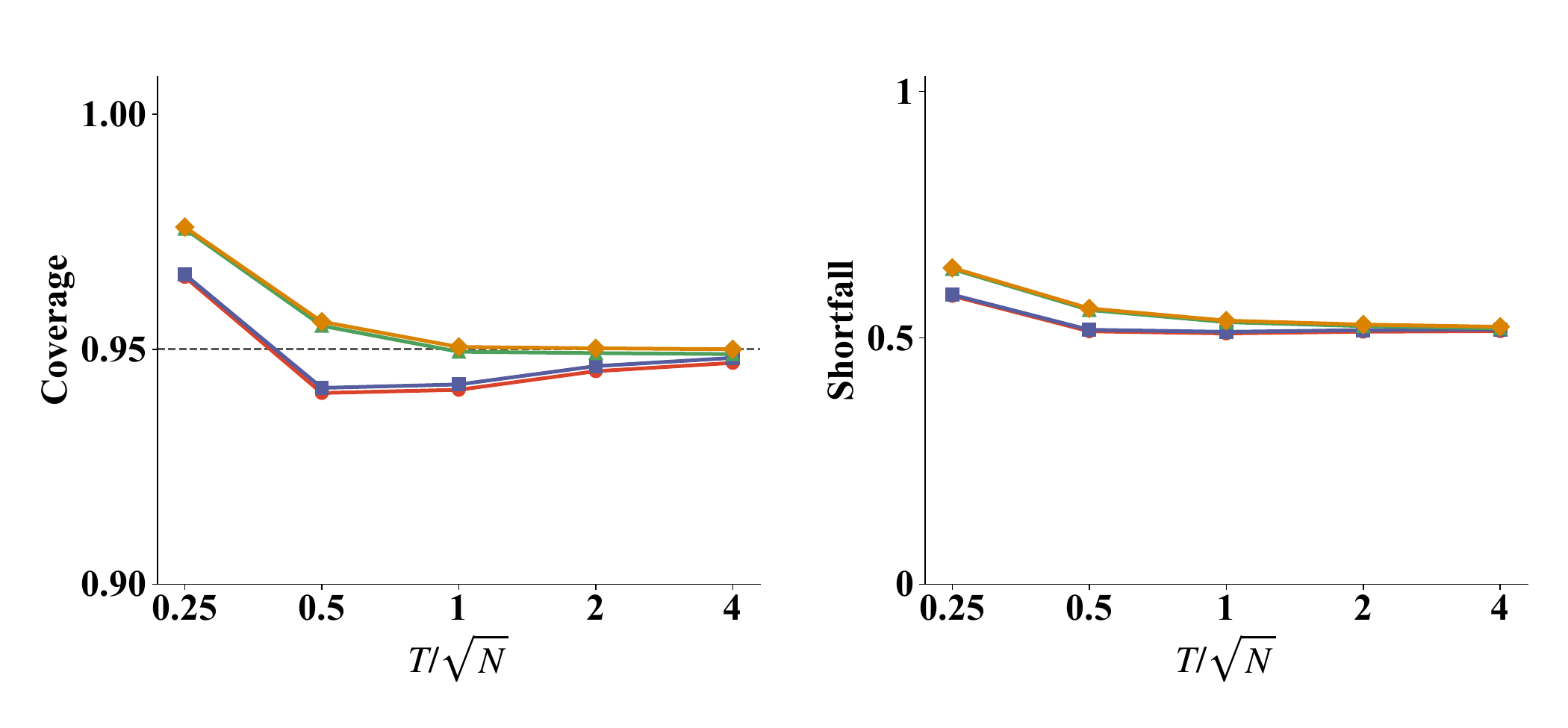}
    \caption{Rare Passes}
\end{subfigure}
\hfill
\begin{subfigure}[t]{0.46\textwidth}
    \includegraphics[width=\linewidth]{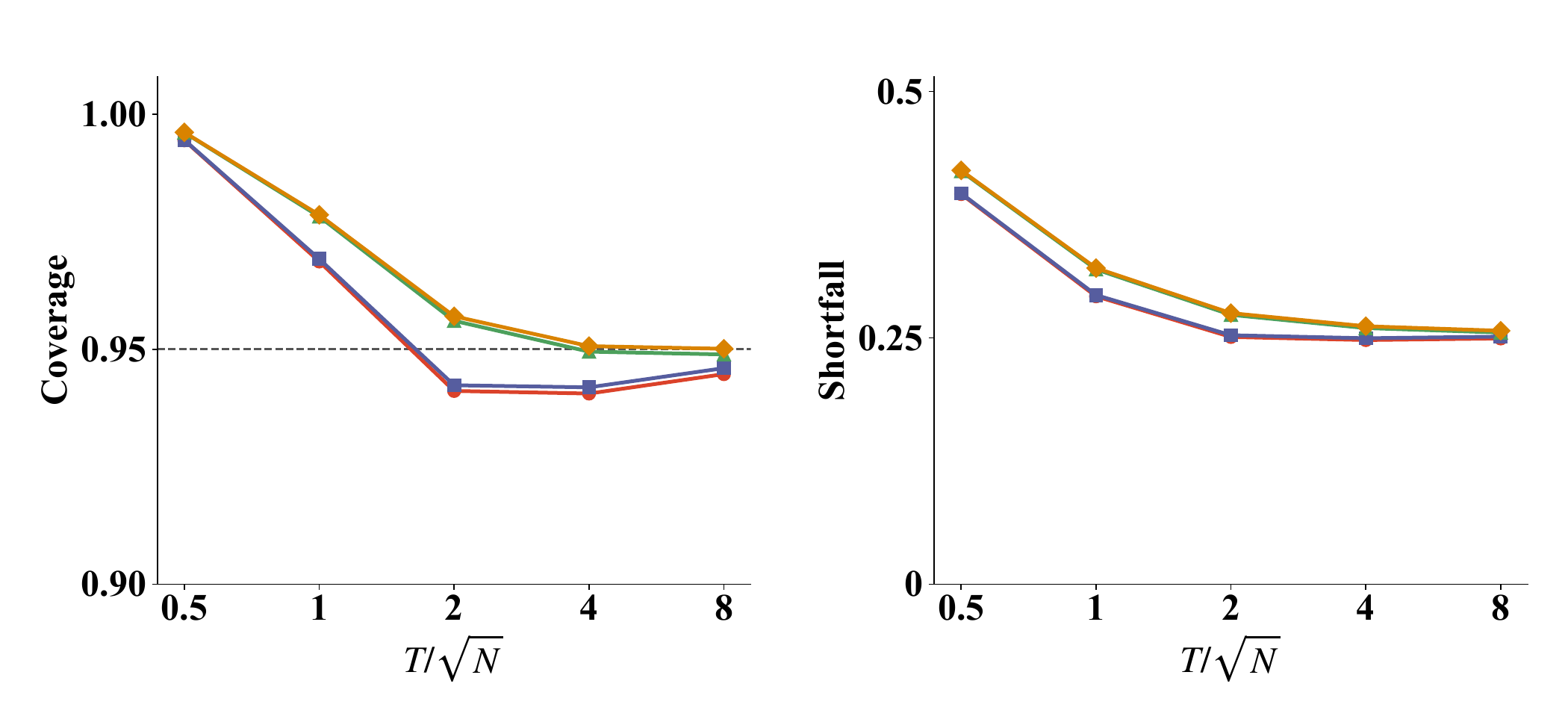}
    \caption{Nearly Deterministic}
\end{subfigure}\\[4pt]
\begin{subfigure}[t]{0.46\textwidth}
    \includegraphics[width=\linewidth]{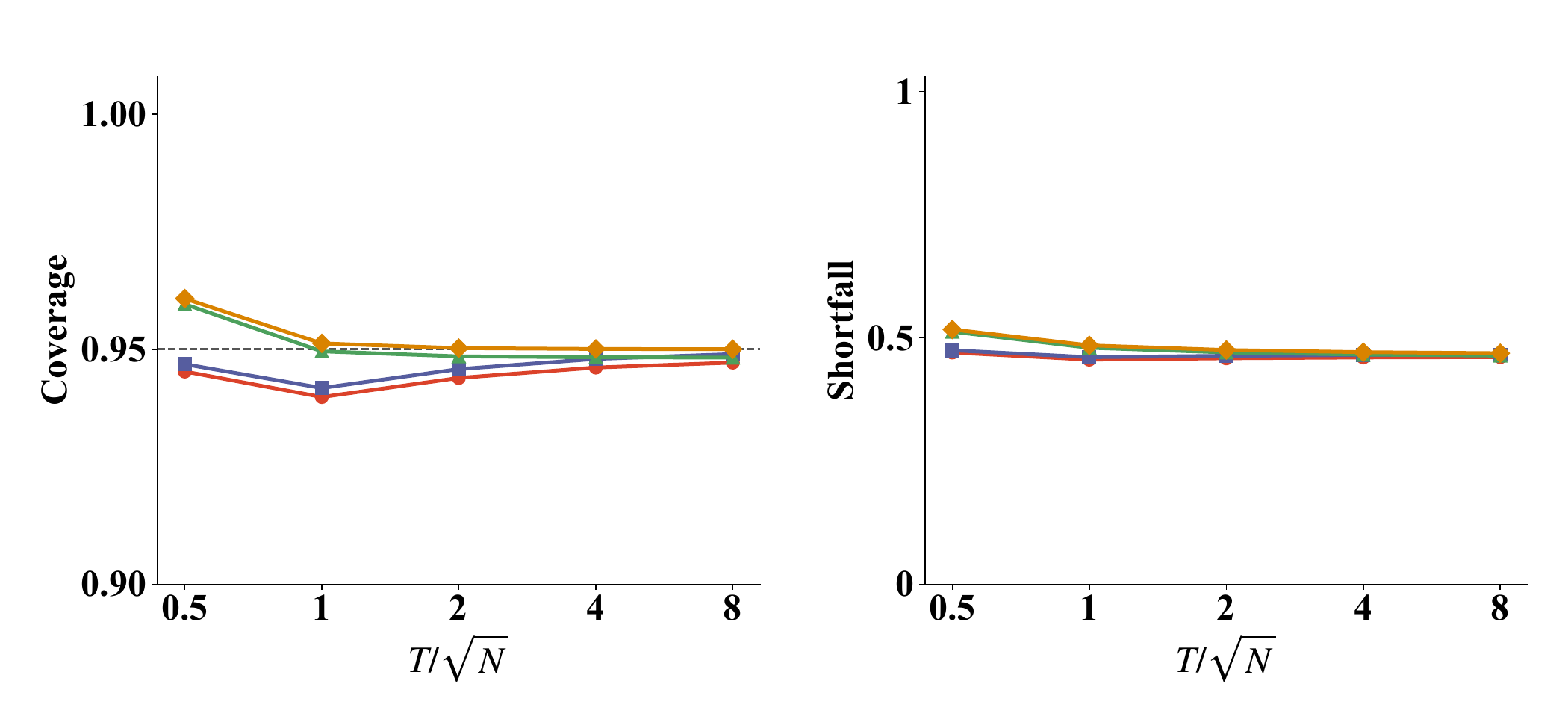}
    \caption{Near-floor, \(\kappa/v=+0.87\)}
\end{subfigure}
\hfill
\begin{subfigure}[t]{0.46\textwidth}
    \includegraphics[width=\linewidth]{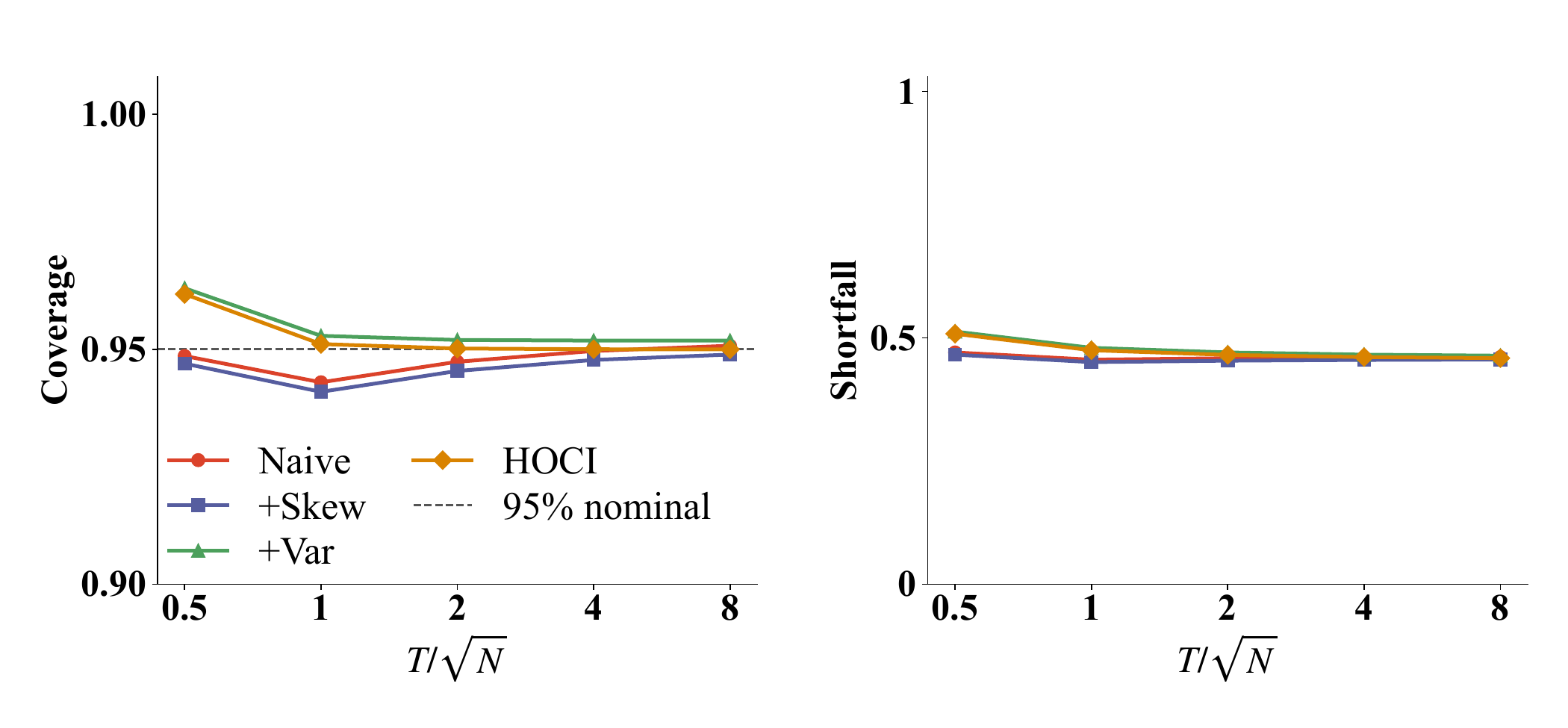}
    \caption{Near-ceiling, \(\kappa/v=-0.87\)}
\end{subfigure}\\[4pt]
\begin{subfigure}[t]{0.46\textwidth}
    \includegraphics[width=\linewidth]{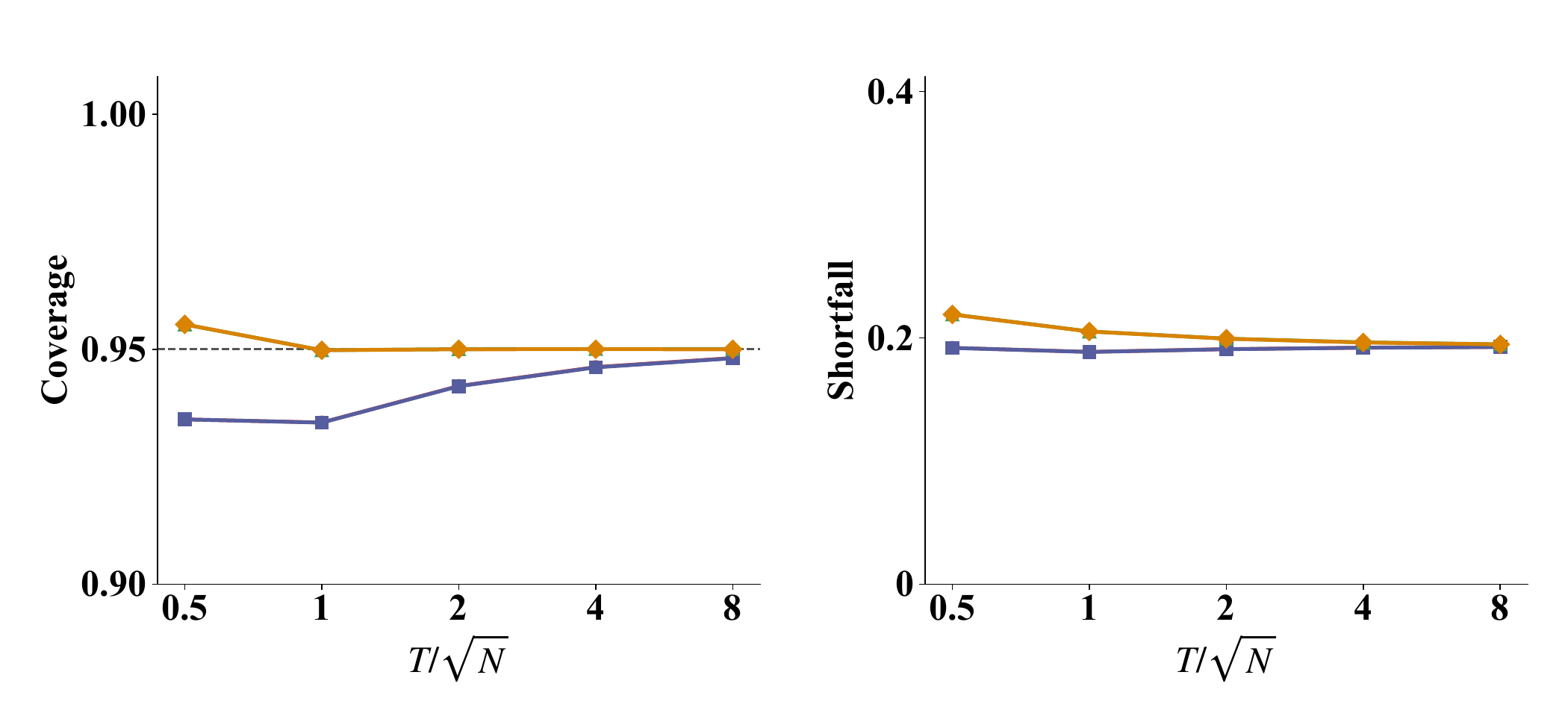}
    \caption{Heavy-tailed variance, \(\tau^2/v=0.75\)}
\end{subfigure}
\caption{
Contribution of each higher-order correction in \eqref{eq:critical} as the follow-up size varies.
Each panel shows coverage (top) and shortfall (bottom) as functions of \(T/\sqrt N\) for one-sided bounds on two models at the nominal \(95\%\) level.
\emph{Naive} takes \(c=z\).
\emph{+Skew} adds only the Edgeworth term.
\emph{+Var} adds only the Satterthwaite term.
\emph{HOCI} uses both corrections in \eqref{eq:critical}.
Panels (a)--(d) correspond to the four settings of Table~\ref{tab:settings}.
Panels (e) and (f) are the near-floor and near-ceiling benchmarks, related by \(Y\mapsto1-Y\), sharing \(N\), \(v\), and \(\tau^2\) but differing in the sign of \(\kappa\).
Panel (g) is the heavy-tailed variance benchmark with \(\kappa\approx0\) and \(\tau^2/v=0.75\).
}
\label{fig:ablation-correct}
\end{figure*}

\clearpage
\subsection{Additional Results on Real Data}

\begin{table}[htbp]
\centering
\caption{Accuracy of Qwen3.5-9B and its W4A16 quantized version on three benchmarks.
Accuracy is in units of \(10^{-2}\).
Results are means over 14 seeds with standard deviations as subscripts.}
\label{tab:quant-accuracy}
\begin{tabular}{cccc}
\toprule
Model & AGNews & MMLU-Pro & GSM8K \\
\midrule
Qwen3.5-9B & \(88.94_{0.35}\) & \(65.20_{0.32}\) & \(85.90_{0.86}\) \\
\quad + W4A16 & \(88.53_{0.33}\) & \(64.97_{0.29}\) & \(81.52_{0.68}\) \\
\bottomrule
\end{tabular}
\end{table}

\begin{table}[htbp]
\centering
\caption{Exact-match accuracy of the three GrepSeek checkpoints on two QA benchmarks.
Accuracy is in units of \(10^{-2}\).
Results are means over 14 seeds with standard deviations as subscripts.}
\label{tab:post-accuracy}
\begin{tabular}{ccc}
\toprule
Checkpoint & MuSiQue & TriviaQA\\
\midrule
Qwen3.5-9B & \(9.27_{0.44}\) & \(44.99_{0.30}\)\\
\quad + SFT & \(13.03_{0.48}\) & \(57.10_{0.27}\)\\
\quad + GRPO & \(21.65_{0.52}\) & \(69.46_{0.19}\)\\
\bottomrule
\end{tabular}
\end{table}

\begin{table}[htbp]
\centering
\caption{Accuracy of five language models on three benchmarks.
Accuracy is in units of \(10^{-2}\).
Results are means over 14 seeds with standard deviations as subscripts.}
\label{tab:lb-accuracy}
\begin{tabular}{cccc}
\toprule
Model & AGNews & MMLU-Pro & GSM8K \\
\midrule
Qwen3.5-9B & \(88.94_{0.35}\) & \(65.20_{0.32}\) & \(85.90_{0.86}\) \\
Granite-4.2-8B & \(78.44_{0.25}\) & \(56.60_{0.36}\) & \(92.57_{0.19}\) \\
Gemma-4-E4B & \(80.21_{0.35}\) & \(50.22_{0.34}\) & \(87.49_{0.65}\) \\
Llama-3.1-8B & \(87.81_{0.33}\) & \(41.61_{0.36}\) & \(82.04_{0.80}\) \\
MiMo-7B-RL & \(84.92_{0.37}\) & \(59.12_{0.27}\) & \(83.03_{0.71}\) \\
\bottomrule
\end{tabular}
\end{table}

\begin{table*}[htbp]
    \centering
    \small
\caption{
Observed coverage and shortfall of nominal \(97.5\%\) one-sided lower bounds on the exact-match gain for the two post-training stages of GrepSeek on TriviaQA.
Coverage is in percent.
Shortfall \(\theta_{jl}-\E L_{jl}\) and the true gain \(\theta_{jl}\) are in units of \(10^{-2}\).
Results are means over \(10{,}000\) resampled replications with Monte Carlo standard errors as subscripts.
Bold and underlined values mark the smallest and second smallest shortfalls.}
    \resizebox{\textwidth}{!}{%
    \begin{tabular}{cccccccccc}
        \toprule
         & \multicolumn{4}{c}{Coverage (\(97.5\%\))} & \multicolumn{4}{c}{Shortfall \(\downarrow\)} & \\
        \cmidrule(lr){2-5}\cmidrule(lr){6-9}
        Stage & Pooled & Armwise & VarAdapt & HOCI & Pooled & Armwise & VarAdapt & HOCI & True \(\theta\)\\
        \midrule
        Base\(\to\)SFT  & \(99.94_{0.02}\) & \(100.00_{0.00}\) & \(99.94_{0.02}\) & \(97.57_{0.15}\) & \(1.28_{0.00}\) & \(2.08_{0.00}\) & \(\underline{1.28}_{0.00}\) & \(\mathbf{0.75}_{0.00}\) & 12.11\\
        SFT\(\to\)GRPO  & \(99.99_{0.01}\) & \(100.00_{0.00}\) & \(99.98_{0.01}\) & \(97.53_{0.16}\) & \(1.28_{0.00}\) & \(2.00_{0.00}\) & \(\underline{1.19}_{0.00}\) & \(\mathbf{0.65}_{0.00}\) & 12.36\\
        \bottomrule
    \end{tabular}}
    \label{tab:post-triviaqa}
\end{table*}

\begin{table}[htbp]
    \centering
\caption{Observed coverage and width of nominal \(95\%\) simultaneous confidence intervals for all \(10\) pairs among five models on three benchmarks.
All methods use the same generation budget, with \(T=\lceil\sqrt N\rceil\) follow-up problems per benchmark.
Coverage is in percent.
The width \(\E(U-L)\) of the interval \([L,U]\) is in units of \(10^{-2}\).
Results are means over \(10{,}000\) resampled replications with Monte Carlo standard errors as subscripts.
Bold and underlined values mark the smallest and second smallest widths.}
    \resizebox{\textwidth}{!}{%
    \begin{tabular}{ccccccccc}
        \toprule
         & \multicolumn{4}{c}{Coverage} & \multicolumn{4}{c}{Width \(\downarrow\)} \\
        \cmidrule(lr){2-5}\cmidrule(lr){6-9}
        Benchmark & Pooled & Armwise & VarAdapt & HOCI & Pooled & Armwise & VarAdapt & HOCI\\
        \midrule
        AGNews & \(100.00_{0.00}\) & \(100.00_{0.00}\) & \(100.00_{0.00}\) & \(96.15_{0.19}\) & \(\underline{4.48}_{0.00}\) & \(4.96_{0.00}\) & \(5.90_{0.00}\) & \(\mathbf{2.51}_{0.00}\)\\
        MMLU-Pro & \(99.98_{0.01}\) & \(100.00_{0.00}\) & \(100.00_{0.00}\) & \(95.95_{0.20}\) & \(\underline{3.55}_{0.00}\) & \(5.36_{0.00}\) & \(6.14_{0.00}\) & \(\mathbf{2.33}_{0.00}\)\\
        GSM8K & \(100.00_{0.00}\) & \(100.00_{0.00}\) & \(100.00_{0.00}\) & \(96.17_{0.19}\) & \(\underline{10.54}_{0.00}\) & \(11.00_{0.00}\) & \(17.76_{0.01}\) & \(\mathbf{5.55}_{0.00}\)\\
        \bottomrule
    \end{tabular}}
    \label{tab:lb-intervals}
\end{table}

\begin{table*}[htbp]
\centering
\caption{Simultaneous \(95\%\) confidence intervals for the row model's gain over
the column model on MMLU-Pro, in units of \(10^{-2}\), from one evaluation run and a
follow-up on \(T=\lceil\sqrt N\rceil=110\) problems. Every entry excludes zero, so all
ten gains have a certified sign.}
\label{tab:lb-mmlu-matrix}
\begin{tabular}{lccccc}
\toprule
 & Qwen3.5-9B & MiMo-7B-RL & Granite-4.2-8B  & Gemma-4-E4B  & Llama-3.1-8B\\
\midrule
Qwen3.5-9B & \textemdash & \([4.39,\ 6.81]\) & \([7.67,\ 10.29]\) & \([13.41,\ 15.82]\) & \([21.75,\ 24.30]\)\\
\addlinespace[2pt]
MiMo-7B-RL &  & \textemdash & \([2.12,\ 4.64]\) & \([7.88,\ 10.14]\) & \([16.18,\ 18.67]\)\\
\addlinespace[2pt]
Granite-4.2-8B  &  &  & \textemdash & \([4.51,\ 6.75]\) & \([12.78,\ 15.31]\)\\
\addlinespace[2pt]
Gemma-4-E4B  &  &  &  & \textemdash & \([7.19,\ 9.64]\)\\
\addlinespace[2pt]
Llama-3.1-8B &  &  &  &  & \textemdash\\
\bottomrule
\end{tabular}
\end{table*}

\begin{table*}[htbp]
\centering
\caption{Simultaneous \(95\%\) confidence intervals for the row model's gain over
the column model on GSM8K, in units of \(10^{-2}\), from one evaluation run and a
follow-up on \(T=\lceil\sqrt N\rceil=37\) problems. Entries in grey contain zero; the
remaining entries certify the sign of the gain. Scoring uses the flexible-extract filter.}
\label{tab:lb-gsm8k-matrix}
\begin{tabular}{lccccc}
\toprule
 & Granite-4.2-8B  & Gemma-4-E4B  & Qwen3.5-9B & Llama-3.1-8B & MiMo-7B-RL\\
\midrule
Granite-4.2-8B  & \textemdash & \([4.19,\ 7.62]\) & \([5.24,\ 9.17]\) & \([7.23,\ 11.84]\) & \([7.22,\ 12.63]\)\\
\addlinespace[2pt]
Gemma-4-E4B  &  & \textemdash & \unc{\([-0.77,\ 3.39]\)} & \([0.96,\ 6.31]\) & \([1.16,\ 6.92]\)\\
\addlinespace[2pt]
Qwen3.5-9B &  &  & \textemdash & \unc{\([-0.42,\ 5.07]\)} & \unc{\([-0.45,\ 5.96]\)}\\
\addlinespace[2pt]
Llama-3.1-8B &  &  &  & \textemdash & \unc{\([-3.08,\ 3.88]\)}\\
\addlinespace[2pt]
MiMo-7B-RL &  &  &  &  & \textemdash\\
\bottomrule
\end{tabular}
\end{table*}

\end{document}